\documentclass[10pt,a4paper]{article}
\usepackage[margin=22mm,top=21mm,bottom=22mm,headheight=13pt,headsep=12pt,footskip=25pt]{geometry}
\usepackage{booktabs,graphicx,amsmath,xcolor,hyperref}
\definecolor{ink}{HTML}{17324B}
\definecolor{sea}{HTML}{00746C}
\definecolor{slate}{HTML}{44596D}
\hypersetup{pdftitle={Draft the Gap: Faster Diffusion Sampling by Predicting the Response to Noise},pdfauthor={Bowen Xiong, Chunyu Wu, Yujie Liu},colorlinks=true,linkcolor=sea,citecolor=sea,urlcolor=sea}
\renewcommand{\arraystretch}{1.13}
\newcommand{\hi}[1]{\textbf{\color{sea}#1}}
\newcommand{\lead}[1]{\textbf{\color{ink}#1}\enspace}
\newcommand{\topic}[1]{\par\vspace{4pt}{\large\bfseries\color{ink}#1\par}\nobreak}
\newcommand{\legend}[1]{\par\begingroup\small\color{slate}#1\par\endgroup}
\newcommand{\StartTab}{\par\begingroup\small\centering\setlength{\tabcolsep}{4pt}}
\newcommand{\EndTab}{\par\endgroup}
\newcommand{\given}{\,\vert\,}
\newcommand{\E}{\mathrm E}
\newcommand{\header}[1]{\markboth{#1}{#1}}
\makeatletter
\def\ps@draft{\def\@oddhead{\footnotesize\color{slate}DRAFT THE GAP\hfill\rightmark}\let\@evenhead\@oddhead
\def\@oddfoot{\hfill\small\color{slate}\thepage\hfill}\let\@evenfoot\@oddfoot}
\makeatother
\DeclareMathSizes{9}{9}{7}{7}\DeclareMathSizes{10}{10}{7}{7}
\DeclareFontShape{OMX}{cmex}{m}{n}{<->cmex10}{}
\newcommand{\appendixlink}[2]{#2}
\title{{\fontsize{25}{27}\selectfont\bfseries\color{ink}Draft the Gap}\\[4pt]
{\fontsize{15}{18}\selectfont\bfseries\color{ink}Faster Diffusion Sampling by Predicting the Response to Noise}}
\author{Bowen Xiong \and Chunyu Wu \and Yujie Liu}
\date{}
\makeatletter
\renewcommand{\maketitle}{%
  \thispagestyle{plain}%
  \begingroup
  \centering
  \@title\par
  \vspace{3pt}%
  \def\and{\hspace{2.2em}}%
  {\large\@author\par}%
  \endgroup
  \vspace{2pt}%
}
\makeatother
\begin{document}
\maketitle
\begin{abstract}
In a pixel DDPM, reusing the last clean estimate for three calls nearly halves the mean RGB distance between images generated from the same state, even though the sampler still injects every scheduled perturbation. We compute each draw's direct effect exactly and train a \textbf{Draft Head} to predict the missing denoiser response as a weighted sum of clean estimates. On DDPM, giving the head the sampler's own draws reduces conditional energy distance by \textbf{42.9\%} relative to independent draws. On DiT-XL/2, Draft achieves a lower distance than a head retrained without the draws on 122 of 128 unseen class prefixes. Paired errors alone cannot establish these gains. We construct two samplers with identical output distributions and different paired errors. The sampler update determines when a correction can take effect. MiniMax-H3 builds each state from a clean estimate and fresh noise. A 2,304-coefficient video head corrects the input before the backbone resumes. At six calls it improves frame MUSIQ over matched reuse on 28 of 32 held-out scenes. Compared with eight calls, Draft cuts mean generation time by \textbf{22.7\%} across four timed conditions. Three four-person panels viewed the same 25 video pairs with method labels hidden. The first panel reported \textbf{91.7\%} visual ties among judged pairs (22/24) and the two panels without project members reported \textbf{90.5\%} (38/42).
\end{abstract}
\par\smallskip{\centering\includegraphics[width=\linewidth]{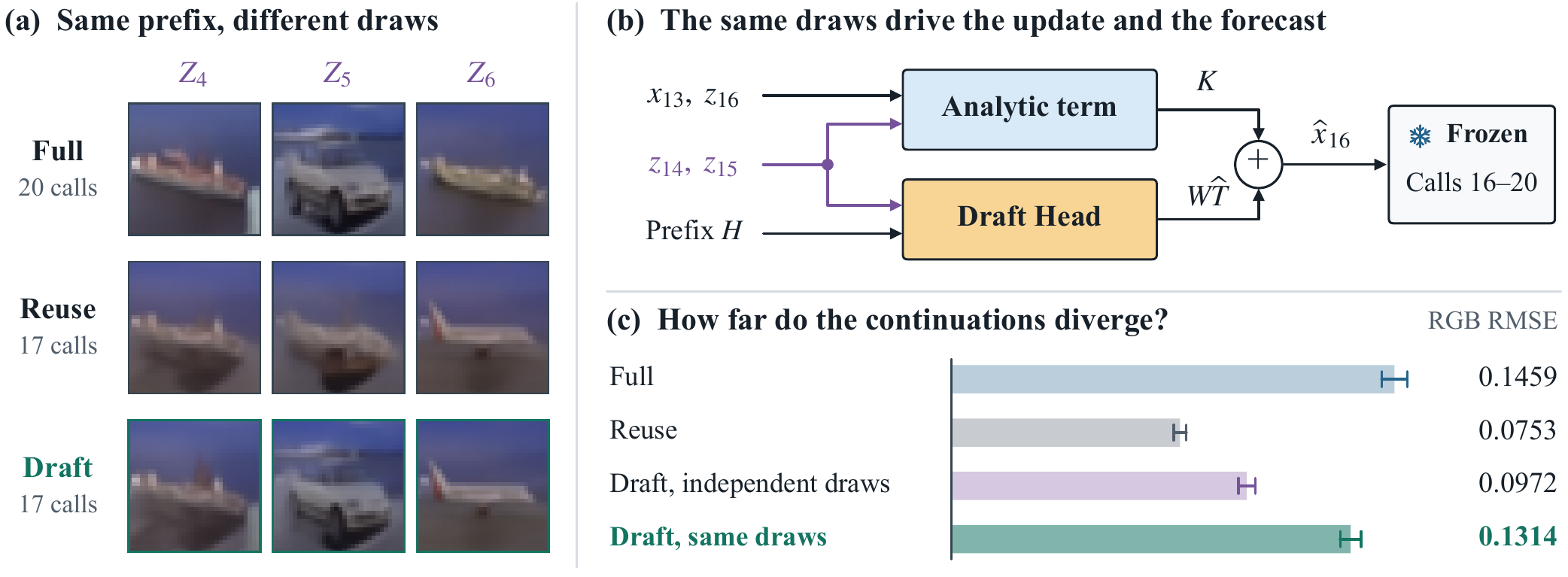}\par}\nobreak
\legend{\textbf{Figure 1. Keeping the noise, losing the response.} (a) The columns differ only in $Z_i=(z_{14}^{(i)},z_{15}^{(i)})$ after twelve DDPM calls. (b) The sampler computes $K$ exactly. The head uses the same draws to predict $W\widehat T$. (c) Mean pairwise RGB distance among eight continuations, with 95\% bootstrap intervals over 128 prefixes. Only the draws seen by the head change between the last two rows.\appendixlink{app:visual}{ Appendix~\ref{app:visual} shows all eight continuations.}}
\section{Introduction}
The three runs in Fig.~1a reach exactly the same state after twelve denoiser calls. Changing two Gaussian draws produces a car in the middle column and what look like boats on either side. Reuse injects the same draws, yet the middle image now resembles its neighbors.

Consider $z_{14}$. The sampler adds a known multiple of it to the state. At call 14 the denoiser sees that perturbation and revises its clean estimate. Skipping the call removes this second effect. Since we can draw $z_{14}$ in advance, how much of the missing response can we predict before the network runs again?

An error at call 13 can cancel one at call 15. The update coefficients tell us which errors cancel and give us one target for the whole interval. An oracle that sees all eight continuations of a prefix can choose the best common prediction. By adapting to each pair of draws, Draft achieves 35.5\% lower mean squared error at the next network input. On 1,792 new prefixes, 17 calls with Draft reduce conditional energy distance by 10.6\% relative to 18 calls with a fresh prediction halfway through the gap.

We test whether retraining can compensate for withholding the draws on DiT-XL/2. On MiniMax-H3, already distilled to eight calls, we ask how much picture quality one matrix can recover at six. Across 32 new scenes the fitted head gains 0.317 points of frame MUSIQ over reuse at the same positions and audio times, bringing Draft within 0.217 points of eight calls.
\clearpage
\header{Introduction and related work}
\topic{What survives a skipped call?}
In Fig.~1c, the mean distance between continuations falls from .1459 to .0753 under reuse. Draft brings it back to .1314. To see how much the choice of draws matters, we give the trained head fresh Gaussian draws and let the sampler inject the original ones. The head still sees noise of the right distribution, yet the distance falls to .0972. The change comes from breaking the dependence between the forecast and the explicit update.

A paired error can change even when the entire set of continuations stays fixed. Take the eight Draft images from one prefix. Instead of comparing each to the reference generated with the same draws, compare it to the other seven. Across 128 prefixes the mean RGB error rises from .04804 to .14223. The images themselves have not changed. Section~\ref{sec:pixel} gives an exact counterpart to this example. Two samplers use the same draws in different ways and produce identical output laws with different paired errors.

Midpoint replay uses the first prediction after a gap to revise the states that led to it. How much of that revision reaches the next call? Let $j$ be the position where the backbone resumes, with $c_j=D_\theta(x_j)$ and $x_{j+1}=a_j c_j+b_j x_j+s_j z_{j+1}$. With $z_{j+1}$ fixed, correcting $x_j$ by $\delta$ before call $j$ changes $x_{j+1}$ by
\[
 \underbrace{b_j\delta}_{\text{direct effect}}+
 \underbrace{a_j\big[D_\theta(x_j+\delta)-D_\theta(x_j)\big]}_{\text{response if the denoiser sees the revision}} .
\]
Replay caches $c_j$ and keeps only the first term. Draft lets the denoiser respond to $\delta$.
\legend{\textbf{Table 1. Where a correction can take effect.} The weights combine the missing estimates into a single prediction before call $j$. The last column gives the multiplier on the difference between the two endpoint estimates when midpoint replay keeps $c_j$ fixed.\appendixlink{app:replay}{ See Appendix~\ref{app:replay}.}}
\StartTab
\begin{tabular*}{\linewidth}{@{\extracolsep{\fill}}llcrrr@{}}
\toprule
Frozen model & Calls & Target weights & $j$ & $b_j$ & Replay coefficient\\
\midrule
Pixel DDPM & $20\to17$ & $(.1684,.2900,.5416)$ & 16 & .5694 & .2400\\
DiT-XL/2 ($\eta=.7$) & $20\to17$ & $(.2061,.3064,.4875)$ & 16 & .6904 & .2390\\
MiniMax-H3 video & $8\to6$ & $(0,1)$ & 7 & 0 & 0\\
\bottomrule
\end{tabular*}
\EndTab
For DDPM and DiT, part of a replay correction reaches the next state (Table~1). H3 re-noises the clean estimate from scratch. With $c_7$ cached, even a large revision to $x_7$ leaves $x_8$ unchanged. To affect call 8 through this update, we must give the denoiser the revised input at call 7.
\section{Related work}
\lead{Learning from a noise path.} Strong Stochastic Flow Maps~\cite{ssfm} learn the pathwise solution of an additive-noise SDE from a representation of Brownian motion. The improved formulation computes the stochastic integral in closed form for common schedules~\cite{ssfmtraining}. Our question concerns a fixed block of omitted calls in a frozen discrete sampler. Given the prefix and explicit noise increments, predicting the missing weighted contribution and predicting the endpoint of that block are algebraically equivalent. By separating the two terms, we can replace the draws seen by the head with independent copies while holding every injected perturbation fixed. This changes the spread of DDPM continuations (Fig.~1c). Under pure re-noising, as in H3, it preserves the conditional output law (Section~3).

Other uses of the noise path include drawing noise in advance for parallel iteration in ParaDiGMS~\cite{para} and encoding Brownian motion for recurrent generation in Sig-DEG~\cite{sigdeg}.

\lead{Forecasting and replay.} Spectrum~\cite{spec}, PrediT~\cite{predit} and L2P~\cite{l2p} predict features or outputs from history. FlowCast~\cite{flow} uses structure in the velocity field. HINT~\cite{hint} interpolates between two evaluations and replays the interval. We adapt its midpoint rule to clean estimates (Table~1). DisCa~\cite{disca} learns a cache for distilled video models. AVCache~\cite{avcache} keeps audio active when caching video.

\lead{Shorter trajectories and learned generators.} DDIM~\cite{ddim} and higher-order solvers~\cite{dpm,dpmpp} change the integration scheme. D-ODE~\cite{dode} learns solver coefficients. Progressive distillation~\cite{progressive} compresses deterministic updates. DMD, DMD2 and PDMD~\cite{dmd,dmdtwo,pdmd} train generators by distribution matching. Diffusion operators~\cite{dsno} predict trajectories, and TamedFlow~\cite{tamed} pairs a smaller model with a teacher.

\lead{Drafting.} EAGLE~\cite{eagle} uses a sampled token to resolve uncertainty about the next feature. Here the sampler supplies a whole block of draws in advance. Speculative diffusion methods~\cite{bortoli,blockverify} verify proposals to preserve the target law. Draft resumes the frozen model at fixed positions with a fixed call budget.
\clearpage
\header{Method}
\section{Predicting the response to scheduled noise}
Let $c_i=D_\theta(x_i,t_i,u)$ denote the denoiser's clean estimate at grid position $i$ under a fixed condition $u$. We convert noise or velocity predictions to clean estimates as needed. With fixed scalar coefficients the sampler takes the form
\begin{equation}
  x_{i+1}=a_i c_i+b_i x_i+s_i z_{i+1},\qquad z_{i+1}\sim\mathcal N(0,I).
  \label{eq:update}
\end{equation}
The noise draws are independent. Starting from $x_{k+1}$ after call $k$, we skip calls $k+1,\ldots,r$ and next evaluate the network at $r+1$. The state $x_{k+1}$ already includes the draw $z_{k+1}$.
\topic{Which prediction errors cancel?}
Let $q_i=\prod_{j=i+1}^r b_j$, $w_i=a_iq_i$ and $W=\sum_{i=k+1}^r w_i$. For $W\ne0$, expanding Eq.~\eqref{eq:update} gives
\begin{equation}
 x_{r+1}=\underbrace{\Big(\prod_{j=k+1}^r b_j\Big)x_{k+1}+
             \sum_{i=k+1}^r q_i s_i z_{i+1}}_{K\ \text{computed exactly}}
      +W\,\underbrace{\frac{1}{W}\sum_{i=k+1}^r w_i c_i}_{T\ \text{to predict}} .
 \label{eq:target}
\end{equation}
If we insert one estimate $v$ at every skipped position, its contribution is $Wv$. Thus $T$ is the unique shared replacement that gives the correct next input. More generally, two sequences with the same prefix and draws give the same next input if and only if $\sum_i w_i(c_i-c'_i)=0$.\appendixlink{app:algorithm}{ Appendix~\ref{app:algorithm} gives the rank argument.} When $W=0$ we predict the unnormalized sum directly.

\topic{How the head uses the draws}
Let $H$ contain the prefix features available at $x_{k+1}$. We can sample $Z=(z_{k+2},\ldots,z_r)$ before running the denoiser again. These draws enter both the states seen by the missing calls and, when their coefficients survive, the explicit term $K$. The final draw $z_{r+1}$ enters $K$ after the last missing call and cannot affect $T$. A single skipped call has no internal draws.

For $W\ne0$ we train $f_\phi(H,Z)$ to predict $T-c_k$ on full trajectories. At inference, we use the sampler's own draws to correct the state that reuse would produce
\begin{equation}
 \widehat x_{r+1}=\underbrace{K(Z)+Wc_k}_{\text{reuse}}+
                 \underbrace{W f_\phi(H,Z)}_{\text{learned correction}} .
 \label{eq:draft}
\end{equation}
The frozen denoiser resumes at $\widehat x_{r+1}$. The error in its input is exactly $W(\widehat T-T)$, where $\widehat T=c_k+f_\phi(H,Z)$.

\lead{Learning different targets.} We fit three linear heads of 1,350 coefficients each on the same 1,536 DDPM trajectories. On 256 new prefixes, predicting $T$, the arithmetic mean or $c_{15}$ yields input RMSEs of .04810, .04873 and .05063 at call 16. Final RGB errors follow the same order (.06333, .06379 and .06682). Predicting $c_{15}$ gives the smallest conditional energy distance.\appendixlink{app:local}{ See Table~\ref{tab:targets}.}

\topic{How much can a forecast from history recover?}
Fix a prefix with $W\ne0$ and let $T_1,\ldots,T_m$ be the targets for $m$ choices of $Z$. If a predictor contributes the same weighted average $v$ to every branch, its mean squared input error is
\begin{equation}
 \frac{W^2}{m}\sum_{j=1}^m\|T_j-v\|^2
 =\underbrace{\frac{W^2}{m}\sum_{j=1}^m\|T_j-\bar T\|^2}_{\text{minimum over all common forecasts}}+W^2\|v-\bar T\|^2,\qquad
 \bar T=\frac1m\sum_j T_j .
 \label{eq:bound}
\end{equation}
The cross term vanishes because the deviations sum to zero. A predictor may issue different estimates at each step and still face this bound if their weighted contribution is fixed across continuations. Each branch retains its own $K(Z)$ throughout the comparison. Section~\ref{sec:pixel} measures how often Draft falls below this minimum.

\lead{Two uses of the same draw.} Fix the prefix and every draw outside the gap. Let $F(Z)=\widehat T$. Replacing $F(Z)$ by $F(Z')$ for independent $Z'$ preserves the distribution of each term in $K(Z)+WF(Z)$ but removes their cross covariance. The sum can change in distribution. Under pure re-noising, $K$ is constant, so the sum retains its law even when the paired error changes.\appendixlink{app:coupling}{ Appendix~\ref{app:coupling} gives both identities.}
\clearpage
\header{Pixel diffusion}
\section{One forecast for three DDPM calls}\label{sec:ddpm}
We skip calls 13--15 of a frozen CIFAR-10 DDPM~\cite{ddpm}. The network has five calls left to turn the predicted state into an image. For the 20-step sampler with fixed-small variance, Eq.~\eqref{eq:target} gives
\[
 T=0.1684\,c_{13}+0.2900\,c_{14}+0.5416\,c_{15}.
\]
The first estimate $c_{13}$ is identical across the columns of Fig.~1a. The remaining two carry 83.16\% of the weight. The draw $z_{14}$ can affect both estimates, while $z_{15}$ can affect only the last.

We train on 1,536 trajectories and use 128 more for development. A local CNN predicts $T-c_{12}$. A second CNN refines the prediction using feature maps that the U-Net computes at resolutions $16^2$ and $32^2$ during call 12. Relative to the same architecture trained with those maps masked, the head reduces paired RGB error by 2.40\% $[1.81,2.99]$ on 512 prefixes.

We also fit heads for shorter gaps. At 19, 18 and 17 calls, the heads reduce mean RGB error relative to direct reuse by 48.43\%, 48.15\% and 48.52\%, respectively. On \textbf{1,000 of 1,024} seeds, the head gives the closer image at all three budgets.\appendixlink{app:budgets}{ Appendix~\ref{app:budgets} reports the paired results.}

\topic{An extra denoiser call inside the gap}
We let a control spend one extra call wherever it helps most on development data. At the other two positions it reuses the most recent clean estimate. On 256 development seeds, retaining call 13, 14 or 15 gives a final RGB error of .05880, .04677 or .06424, respectively. We choose call 14 for the independent comparison. This \textbf{midpoint refresh} evaluates the denoiser on the state the control itself reaches.

\par\smallskip{\centering\includegraphics[width=\linewidth]{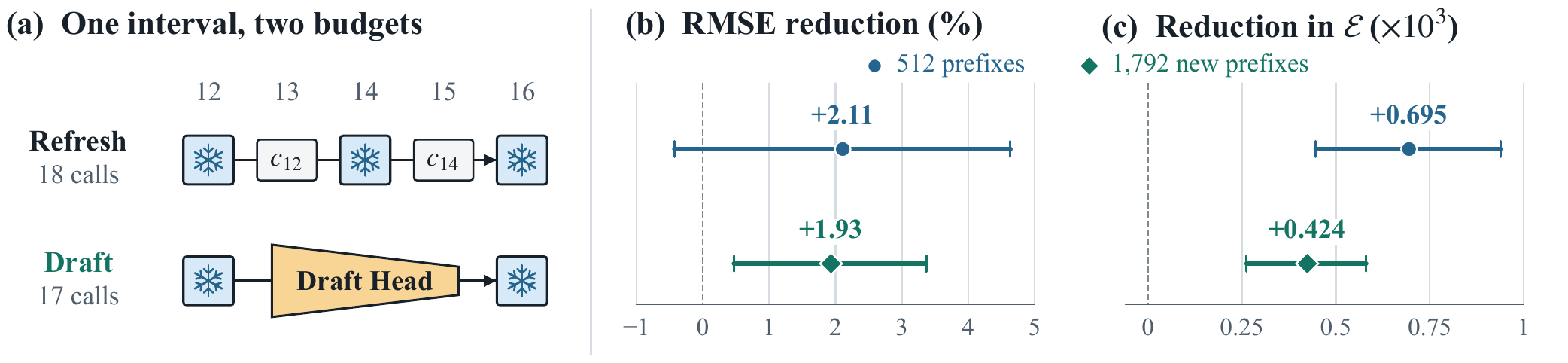}\par}\nobreak
\legend{\textbf{Figure 2. Draft versus midpoint refresh.} (a) Snowflakes denote frozen denoiser calls. The refresh control reuses $c_{12}$ at call 13 and $c_{14}$ at call 15. (b,c) Positive values favor Draft. We used the first 512 prefixes to size the independent replication on 1,792 new prefixes. Bars show paired 95\% intervals.}

For each prefix we vary $z_{14},z_{15}$ twice, keeping the prefix and all later draws fixed. RGB RMSE compares each continuation to the full run with the same draws. Half the energy distance $\mathcal E$ compares the two conditional image distributions using distinct draws (Sec.~\ref{sec:pixel}). We bootstrap whole prefixes 20,000 times.

\legend{\textbf{Table 2. Independent replication on 1,792 prefixes.} Spread is the mean RGB distance between continuations of a prefix. Timings cover noise generation through RGB output on 32 separate seeds, with batch size one and four CPU threads.}
\StartTab
\begin{tabular*}{\linewidth}{@{\extracolsep{\fill}}lrrrrr@{}}
\toprule
Method & Calls & RGB RMSE $\downarrow$ & $\mathcal E\times10^3\downarrow$ & Spread & Time (ms)\\
\midrule
Full grid & 20 & 0 & 0 & .14040 & 730.2\\
Midpoint refresh & 18 & .04729 & 4.002 & .11833 & 648.9\\
\hi{Draft Head} & 17 & \hi{.04510} & \hi{3.578} & .12670 & \hi{620.5}\\
\bottomrule
\end{tabular*}
\EndTab
The mean of the branchwise RMSE reductions, $1-d_{\rm Draft}/d_{\rm refresh}$, is $1.93\%$ $[0.47,3.37]$. Taking the ratio of the two mean errors in Table~2 instead gives $4.6\%$. Mean $\mathcal E$ falls by $10.6\%$, an absolute reduction of $0.000424$ $[0.000263,0.000581]$. Draft saves $4.33\%$ $[2.95,5.57]$ in time per seed relative to refresh. The ratio of mean generation times for the full chain and Draft is $1.18\times$.

\lead{Comparisons at 17 calls.} Midpoint replay uses the prediction at call 16 to revise the state after the gap without an extra evaluation. On 256 archived prefixes, Draft reduces paired RGB error by 45.32\% $[43.67,46.95]$ relative to midpoint replay and 23.85\% $[19.70,27.74]$ relative to a respaced grid.\appendixlink{app:controls}{ See Appendix~\ref{app:controls}.} On 4,096 separate seeds, Draft gives the closer image in 3,158 pairs. Mean quantized RGB RMSE is .04543 for Draft and .06381 for the shorter grid. Against 4,096 real images, FID favors Draft (50.45 vs.\ 51.19) and KID favors the shorter grid (.03973 vs.\ .04136).\appendixlink{app:real}{ Appendix~\ref{app:real} evaluates calibration.}
\clearpage
\header{Mechanism in pixel space}
\section{Separating path fidelity from distributional agreement}\label{sec:pixel}
For each of 128 DDPM prefixes we generate eight continuations by varying $z_{14},z_{15}$. Every method receives each branch's own draws in $K$. An oracle that sees all eight targets uses their mean, the best common forecast in Eq.~\eqref{eq:bound}.

\lead{Input to call 16.} Per-coordinate MSE averages .001922 for the oracle and .001239 for Draft. Draft reduces mean error by \textbf{35.5\%} (paired 95\% interval $[31.2,39.7]\%$). Draft improves on the common forecast for 118/128 prefixes. Giving the same head independent draws raises its error to .004584.

Let $Y,D$ be the full and drafted images for the same draws. RGB root mean square error $d(Y,D)$ measures fidelity to that path. To compare the two conditional distributions we use half the energy distance~\cite{energy},
\begin{equation}
 \mathcal E=\E d(Y,D')-\tfrac12\E d(Y,Y')-\tfrac12\E d(D,D').
\end{equation}
Primes denote independent continuations of the same prefix. We average over all 56 ordered pairs of distinct branches per prefix.\appendixlink{app:replay}{ Appendix~\ref{app:replay} bounds the population distance in terms of path error.}
\par\smallskip{\centering\includegraphics[width=\linewidth]{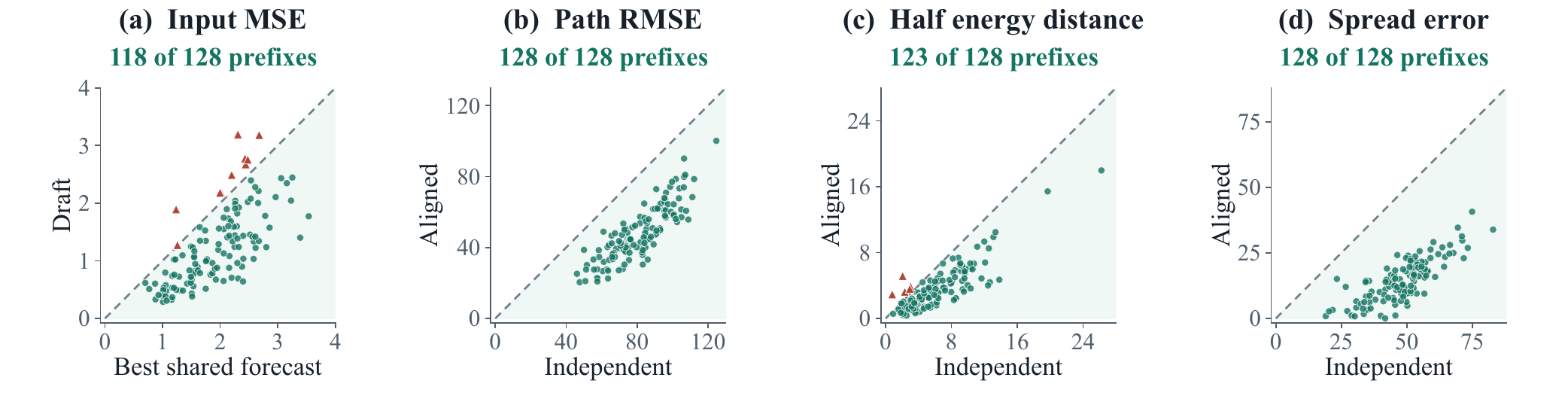}\par}\nobreak
\legend{\textbf{Figure 3. What the prefix cannot predict.} Each point is one prefix. (a) Mean squared input error at call 16 versus the minimum in Eq.~\eqref{eq:bound}. (b--d) Aligned versus independent draws in the same head. Spread error is the absolute difference in spread from the full sampler. All axes show thousandths.}
\legend{\textbf{Table 3. Eight continuations per prefix.} RGB values lie in $[-1,1]$. Entries are in thousandths. Full spread is 145.85. Differences subtract the aligned head's error, with paired 95\% intervals over prefixes (20,000 resamples, seed 20261214). The two L2P rows use our U-Net adaptations.\appendixlink{app:controls}{ See Appendix~\ref{app:controls}.}}
\StartTab
\begin{tabular*}{\linewidth}{@{\extracolsep{\fill}}lrrrrrr@{}}
\toprule
Method & Calls & Path $\downarrow$ & $\mathcal E\downarrow$ & Spread & Path difference & $\mathcal E$ difference\\
\midrule
\hi{Aligned head} & 17 & 48.04 & 3.60 & 131.41 & --- & ---\\
Independent draws & 17 & 81.00 & 6.30 & 97.23 & $32.97\ [31.47,34.47]$ & $2.70\ [2.36,3.05]$\\
Reuse & 17 & 92.30 & 22.34 & 75.27 & $44.26\ [42.29,46.26]$ & $18.74\ [17.62,19.89]$\\
Keep call 14 & 18 & 50.24 & 4.27 & 122.78 & $2.21\ [0.66,3.75]$ & $0.67\ [0.33,1.01]$\\
\midrule
L2P on $c$ & 17 & 92.49 & 22.48 & 74.92 & $44.45\ [42.44,46.47]$ & $18.88\ [17.75,20.04]$\\
L2P on $\epsilon$ & 17 & 336.73 & 143.65 & 295.83 & $288.70\ [283.76,293.68]$ & $140.05\ [136.21,144.09]$\\
\bottomrule
\end{tabular*}
\EndTab
When the head sees independent noise, its input distribution stays the same. What changes is how the forecast and $K$ vary together. Restoring their dependence reduces paired RGB error by 40.7\% and mean $\mathcal E$ by 42.9\% relative to independent draws. The aligned head gives lower path error on 128/128 prefixes and lower $\mathcal E$ on 123/128.

\lead{Forecasting individual outputs.} We fit L2P's temporal regression~\cite{l2p} to clean estimates or to raw denoiser outputs using the complete history. Forecasting clean estimates gives .09249 RGB error, close to reuse at .09230. Forecasting noise and converting it back to a clean estimate at each new state gives .33673. Draft reaches .04804.

\topic{Changing the path while keeping the output law fixed}
Consider two samplers that use different linear combinations of the two Gaussian draws at each pixel. We constrain both combinations to have the same covariance as reuse. They then give exactly the same conditional distribution at call 16 and after decoding. Yet on 256 seeds the fitted map gives paired RGB error .08699 and its negative gives .15585. Reuse gives .08714. A large difference in paired error can coexist with identical output laws.\appendixlink{app:rotation}{ Appendix~\ref{app:rotation} derives the optimal rotation.}
\clearpage
\header{Transfer to a latent transformer}
\section{Does the noise help a retrained predictor on DiT-XL/2?}\label{sec:dit}
To test whether training can compensate for missing draws, we fit two heads on a frozen DiT-XL/2 at $256\times256$~\cite{dit}. Both skip calls 13--15 on a 20-step DDIM grid with guidance scale 4. Draft sees the two internal draws. Its control receives zeros in those channels throughout training and evaluation. Both samplers inject the same noise and batch the two guidance predictions in one call.

We train on 256 classes and select the model on 32 more. Each head combines patchwise ridge regression with a CNN that uses prefix features and projections from blocks 14 and 27 at two resolutions. At $\eta=.7$ we evaluate two continuations per class on 128 unseen classes. We then freeze both heads and recompute the sampler coefficients for $\eta=1$ on 40 further classes.
\par\smallskip{\centering\includegraphics[width=\linewidth]{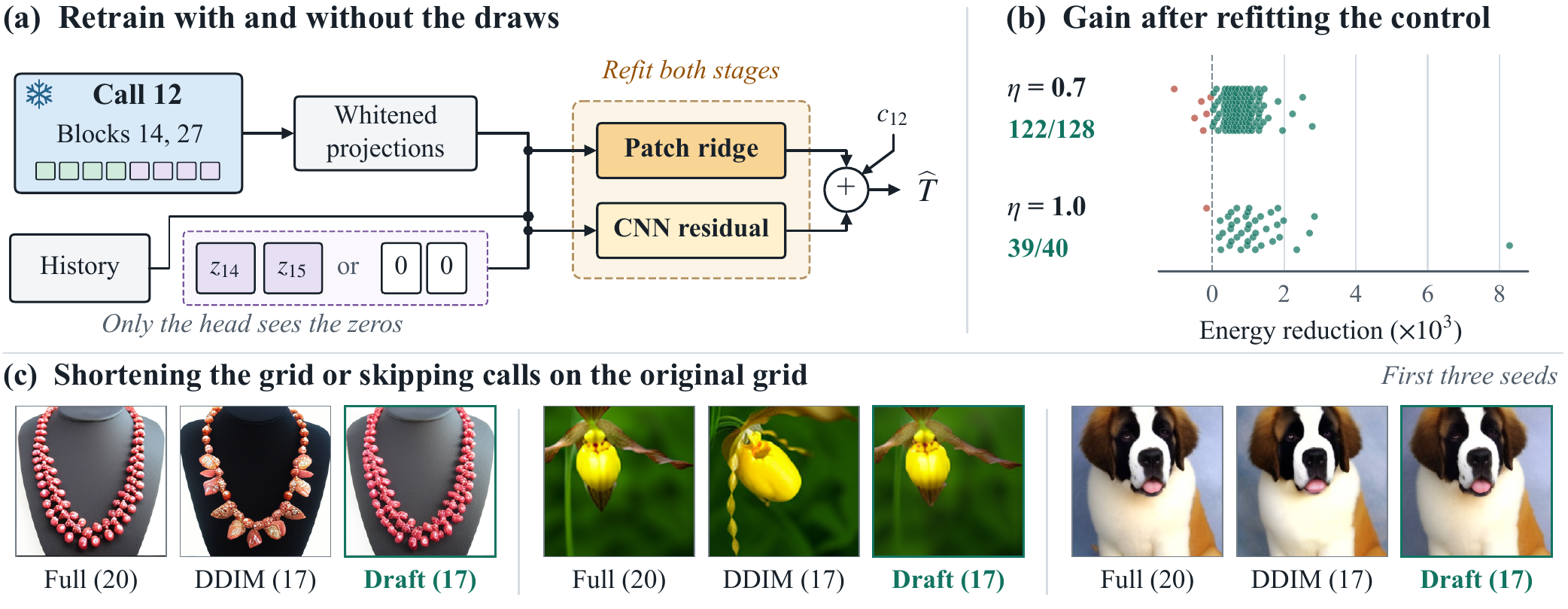}\par}\nobreak
\legend{\textbf{Figure 4. Transferring the test to a latent transformer.} (a) We refit both stages of each head. (b) Each point is one class. Counts give classes with lower $\mathcal E$ when the head sees the draws. (c) The first three seeds of a separate grid comparison. Each triplet shares the initial latent.\appendixlink{app:ditgallery}{ Appendix~\ref{app:ditgallery} includes replay and the other four controls.}}
\legend{\textbf{Table 4. Conditional distance in decoded RGB.} Energy gain is the control mean minus the Draft mean. Both means and gains use thousandths. Path gain averages relative reductions in RMSE. Positive gains favor Draft. Intervals resample classes.}
\StartTab
\begin{tabular*}{\linewidth}{@{\extracolsep{\fill}}llrrrr@{}}
\toprule
$\eta$ & Control (17 calls) & Control $\mathcal E$ & Draft $\mathcal E$ & Energy gain & Path gain (\%)\\
\midrule
$.7$ & Refit without draws & 10.834 & 10.091 & $0.74\ [0.65,0.84]$ & $0.94\ [0.67,1.22]$\\
 & Reuse & 13.064 & 10.091 & $2.97\ [2.57,3.39]$ & $5.60\ [4.65,6.53]$\\
 & Midpoint replay & 9.696 & 10.091 & $-0.39\ [-0.73,-0.06]$ & $-0.20\ [-1.32,0.88]$\\
\midrule
$1$ & Refit without draws & 14.861 & 13.603 & $1.26\ [0.92,1.72]$ & $1.29\ [0.85,1.75]$\\
 & Reuse & 18.660 & 13.603 & $5.06\ [3.66,6.70]$ & $6.68\ [5.00,8.49]$\\
 & Midpoint replay & 15.351 & 13.603 & $1.75\ [0.60,3.07]$ & $4.07\ [2.31,5.90]$\\
\bottomrule
\end{tabular*}
\EndTab
Access to the draws reduces $\mathcal E$ relative to the retrained control on 122/128 class prefixes at $\eta=.7$. With both heads frozen, this advantage persists on 39/40 new prefixes at $\eta=1$.

Midpoint replay reuses $c_{12}$ until call 16 and interpolates between $c_{12}$ and $c_{16}$ to repeat the updates with the original draws. Even with $c_{16}$ cached, the input to call 17 differs from reuse by approximately $.2390(c_{16}-c_{12})$ at $\eta=.7$ (Table~1). Replay gives the lowest mean $\mathcal E$ on the first set and Draft on the second. The two sets differ in both classes and noise level.

\lead{Five samplers at 17 calls.} On 128 further classes (two seeds each), ResNet-50 cosine distances to the stochastic 20-call reference are .02539 for midpoint replay, .02779 for Draft, .03036 for reuse, .06716 for short DDIM and .13729 for deterministic DPM-Solver++. Matching DDIM noise by interval overlap gives .06711, so Draft reduces distance by .03932 $[.03264,.04644]$. A deterministic sampler shares the initial latent but cannot follow the subsequent random draws.

Top-1 accuracy against the requested class is 98.05\% for Draft and full DDIM, 97.66\% for replay and 96.88\% for short DDIM and DPM-Solver++. Mean times for Draft and replay are 5.149 and 5.188\,s on 20 timing classes.\appendixlink{app:grid}{ See Appendix~\ref{app:grid}.} In a separate M1 Pro timing run through VAE decoding, Draft takes 4.888\,s versus 5.709\,s for 20 calls, a saving of 14.38\% $[13.45,15.04]$.

Development RMSE falls from .30430 for reuse to .26702 for ridge regression and .26637 with the CNN. The linear map accounts for 98.3\% of the reduction.
\clearpage
\header{A six-call audiovisual sampler}
\section{Skipping two of eight calls on MiniMax-H3}\label{sec:video}
MiniMax-H3 with its LightX2V v1.1 student adapter~\cite{h3} generates video and audio from a first frame and a prompt in eight joint calls. We freeze it and keep calls $1,2,3,4,7,8$. H3 re-noises each clean estimate from scratch. Call 5 affects call 6, but only $c_6$ enters the next state directly. The weights in Eq.~\eqref{eq:target} are $(0,1)$.
\par\smallskip{\centering\includegraphics[width=\linewidth]{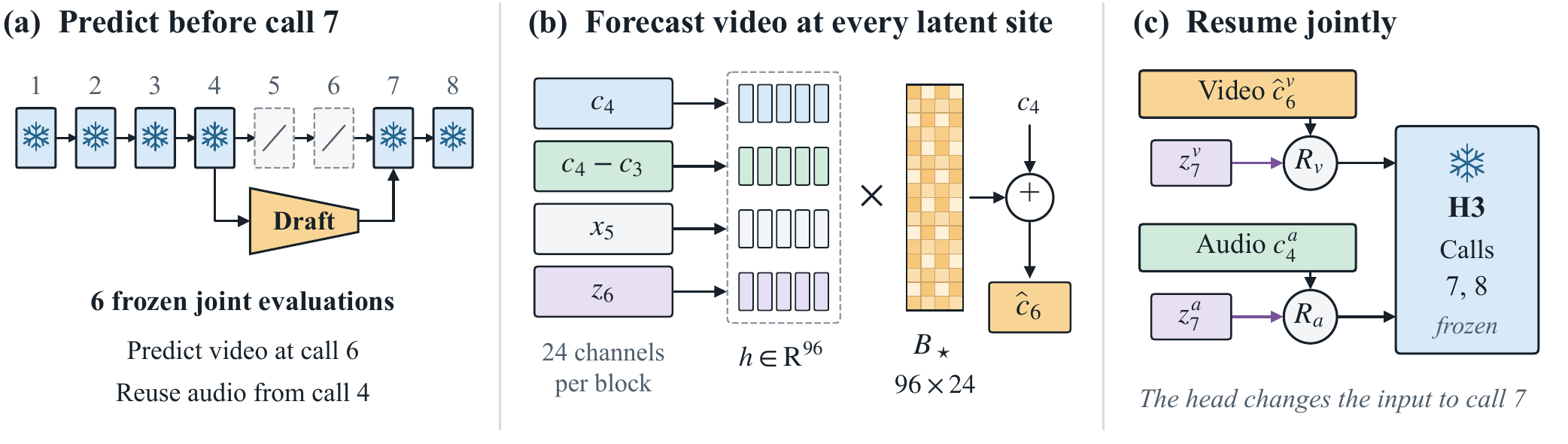}\par}\nobreak
\legend{\textbf{Figure 5. Changing the input to call 7.} A linear head predicts the clean video estimate at call 6 using $z_6$. The sampler re-noises it with $z_7$. Audio reuses the estimate from call 4. Both streams return to the frozen backbone.}
\lead{Why the head acts before call 7.} Suppose replay revises $x_7$ by $\delta$ after computing $c_7$. With $c_7$ and the next draw fixed, Eq.~\eqref{eq:update} gives $\Delta x_8=b_7\delta=0$ for both streams. Draft changes the state that the backbone actually sees, so $c_7$ itself can change.\appendixlink{app:replay}{ Appendix~\ref{app:replay} specifies the caching convention.}
\topic{One linear map across space and time}
At each video latent site we concatenate four 24-channel vectors, $h=[c_4,\ c_4-c_3,\ x_5,\ z_6]$. Let $X$ stack these rows, $Y$ stack the targets $c_6$ and $XA$ select $c_4$. With $G=X^\top X$, ridge regression on the residual gives
\begin{equation}
 B=(G+10^{-3}\operatorname{diag}(G))^{-1}X^\top(Y-XA),\qquad M=A+B .
 \label{eq:fit}
\end{equation}
Here $\operatorname{diag}(G)$ is the diagonal matrix formed from $G$. We fit one $96\times24$ matrix in double precision on 32 trajectories and share it across sites and durations.
\topic{Calibrating the clean estimate}
We calibrate $XM$, including its skip connection, to recover variation lost in regression. Write $P=M^\top G M$ and $Q=Y^\top Y$ for the predicted and target channel second moments, omitting a common normalization. We use the symmetric transport map~\cite{bures}
\begin{equation}
 C=P^{-1/2}(P^{1/2}QP^{1/2})^{1/2}P^{-1/2},
 \qquad B_\star=\tfrac12(M+MC)-A .
 \label{eq:cal}
\end{equation}
Of all predictions with second moment $Q$, $XMC$ is closest to $XM$ in Frobenius norm.\appendixlink{app:matrix}{ See Appendix~\ref{app:matrix}.} The midpoint improves the channel moments and raises development MUSIQ by 0.140 points at a small cost in target RMSE.\appendixlink{app:oracle}{ Appendices~\ref{app:oracle} and~\ref{app:dev} report both measurements.} Folding the adjustment into $B_\star$ leaves one matrix multiplication, $\widehat c_6=c_4+hB_\star$.
\topic{Resuming the joint model}
For modality $m$, let $R_m(c,t,z)=(1-\sigma_m(t))c+\sigma_m(t)z$, with $\sigma_m(t)=s_mt/(1+(s_m-1)t)$, $s_v=6$ and $s_a=3$. Both streams use times $1,7/8,3/4,5/8$ through call 4. We form the inputs to call 7 as
\[
 x_7^v=R_v(\widehat c_6^v,1/4,z_7^v),\qquad
 x_7^a=R_a(c_4^a,5/12,z_7^a).
\]
Call 8 uses video time $1/8$ and audio time $5/24$. Audio times govern both conditioning and conversion to clean estimates. Substituting $c_4^v$ for $\widehat c_6^v$ gives the \textbf{matched reuse} control. All six call positions and both audio times stay fixed.

\lead{What does $z_6$ predict?} We refit and calibrate the head with and without $z_6$. Including $z_6$ lowers RMSE for $c_6$ on 16/16 and 48/48 archived trajectories, by 2.45\% and 2.47\% on average. At fixed weights, replacing $z_6$ with an independent copy preserves the output law because only the head reads it. Removing that input eliminates its contribution to the conditional covariance at call 7.\appendixlink{app:oracle}{ See Appendix~\ref{app:oracle}.}

On 16 development scenes, refitting the uncalibrated joint predictor with $z_6$ improved luma PSNR by .0246\,dB and changed frame MUSIQ by $+.009$ (95\% interval $[-.019,.037]$).\appendixlink{app:dev}{ See Appendix~\ref{app:dev}.} The 0.317-point gain over reuse on 32 new scenes (Table~5) measures fitting and calibration together.
\clearpage
\header{Video quality and attribution}
\section{What the video head adds at six calls}
We used 16 development scenes with two seeds each to choose the head, calibration, call positions and audio schedule. Adding neighboring sites increased the size of the head fivefold for a change of 0.002 MUSIQ points. We fixed the smaller head with 2,304 coefficients and tested the sampler on 32 new scenes. For each scene, all eight methods share the first frame, prompt and seed. Each clip contains 362 frames at $1344\times768$ and 24 fps. Our primary visual measure averages MUSIQ~\cite{musiq} over 31 equally spaced frames. Paired 95\% intervals use 20,000 bootstrap resamples of whole scenes.
\legend{\textbf{Table 5. Frame MUSIQ for eight samplers on the same 32 test scenes.} Each difference is Draft minus the listed method. Wins count scenes on which Draft scores higher. Uniform six tests the complete configuration. Matched reuse isolates the effect of the trained video head.}
\StartTab
\begin{tabular*}{\linewidth}{@{\extracolsep{\fill}}lcrrrr@{}}
\toprule
Sampler & Calls & MUSIQ $\uparrow$ & Difference & 95\% interval & Wins\\
\midrule
Full grid & 8 & 69.534 & $-0.217$ & $[-0.549,0.076]$ & 14/32\\
\midrule
Uniform six & 6 & 68.116 & $+1.202$ & $[0.717,1.696]$ & 26/32\\
Matched reuse & 6 & 69.001 & $+0.317$ & $[0.225,0.420]$ & 28/32\\
\midrule
Reuse at 5, 6 with original audio times & 6 & 69.028 & $+0.289$ & $[0.204,0.383]$ & 29/32\\
Reuse at 4, 5 selected on development & 6 & 69.034 & $+0.284$ & $[0.026,0.556]$ & 22/32\\
Joint predictor & 6 & 69.223 & $+0.095$ & $[0.048,0.144]$ & 24/32\\
Ridge without calibration & 6 & 69.217 & $+0.101$ & $[0.047,0.156]$ & 23/32\\
\hi{Draft Head} & 6 & \hi{69.318} & --- & --- & ---\\
\bottomrule
\end{tabular*}
\EndTab
\lead{Training at fixed call positions and audio times.} Replacing reuse with the trained map raises frame MUSIQ from 69.001 to 69.318. This recovers 0.317 points of the 0.533-point gap to eight calls (69.534), leaving 0.217. Against uniform six (68.116), the complete sampler gains 1.202 points and recovers 84.7\% of the gap to eight. We compute differences before rounding.
\par\smallskip{\centering\includegraphics[width=\linewidth]{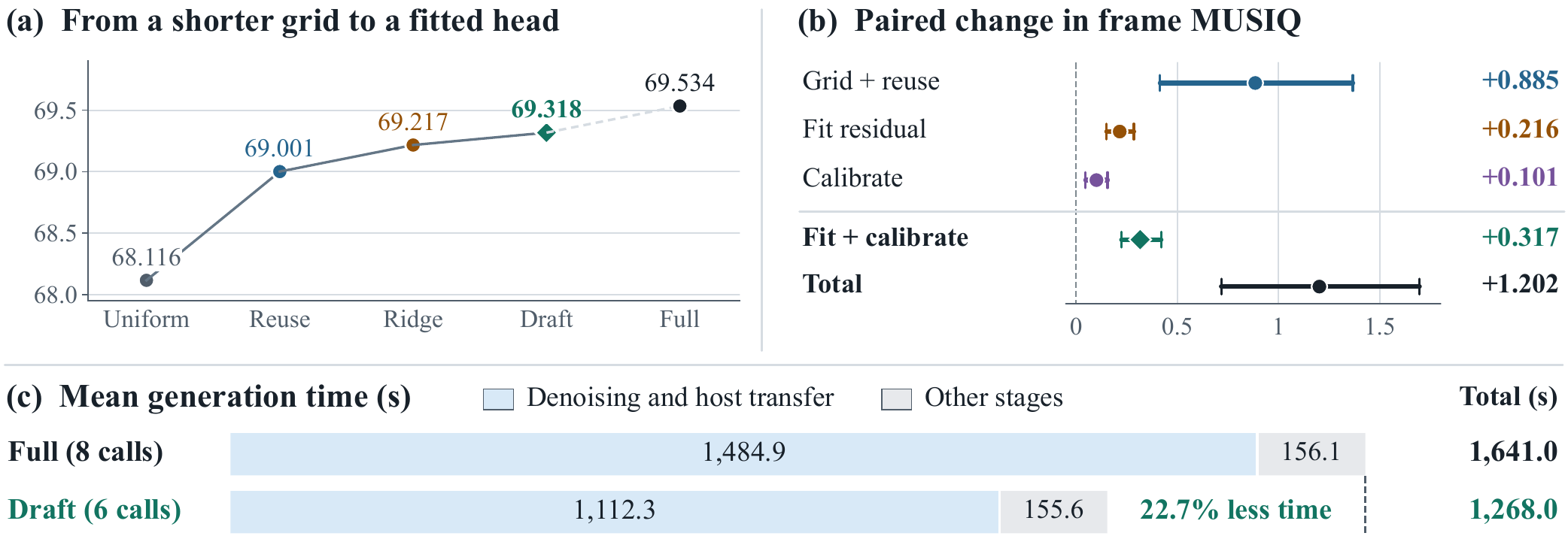}\par}\nobreak
\legend{\textbf{Figure 6. Video quality at six calls and time saved over eight.} (a) Frame MUSIQ as we change the sampler, fit the residual and calibrate the head. The vertical axis starts above zero. (b) Paired differences and 95\% intervals on the 32 scenes. (c) Eight calls versus six with Draft, timed from prepared inputs to MP4 output on four paired conditions. Both bars start at zero.}
The change from uniform six to matched reuse accounts for 0.885 points and combines grid choice, updates and noise alignment. Holding these fixed, ridge regression adds 0.216 points and calibration adds 0.101 at the same matrix size. The combined gain of \textbf{0.317 points} ranges from 0.293 to 0.329 when we omit any one scene. It is 0.345 and 0.288 in the two halves of the test set.

Of the six reuse schedules, skipping calls 4 and 5 gives the highest mean MUSIQ on the development scenes. Draft scores 0.284 points higher than that schedule on the new scenes. Its gain over the joint video and audio predictor is 0.087 on the historical set of 32 scenes and 0.095 on the new set.\appendixlink{app:history}{ See Appendix~\ref{app:history}.}
\par \lead{Measured generation time.} With the model resident on eight Ascend 910B2 devices, we time four conditions from prepared inputs to the completed MP4. Replacing two of the eight joint calls with Draft reduces mean generation time from 1,641 to 1,268 seconds ($1.294\times$). Denoising and transfer to the host account for 372.5 of the 373.0 seconds saved. The speedup ranges from $1.291\times$ to $1.298\times$ across conditions.\appendixlink{app:clock}{ Appendix~\ref{app:clock} reports all four samplers.}
\clearpage
\header{Visual preference and audio}
\section{From frame scores to full video pairs}
At six calls, the fitted head improves frame MUSIQ over matched reuse on all 16 development scenes and 28 of the 32 new scenes. The viewing panels compared Draft with the full eight-call video generated from the same first frame, prompt and seed.
\par\smallskip{\centering\includegraphics[width=\linewidth]{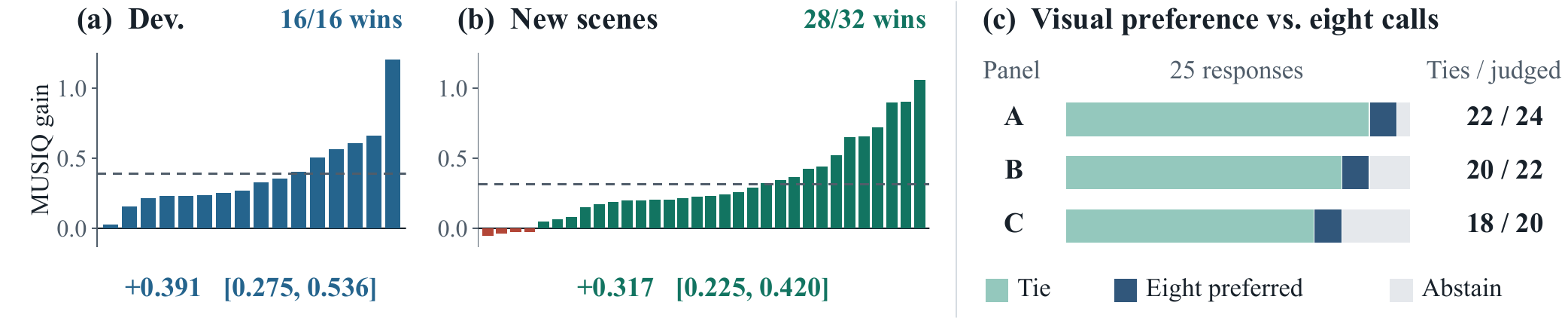}\par}\nobreak
\legend{\textbf{Figure 7. Two comparisons with different controls.} (a,b) Draft minus matched reuse. Bars show scenes, averaging two seeds per development scene. Dashed lines give means with paired 95\% intervals below. (c) Draft versus eight calls. Each panel judged the same 25 complete video pairs. Fractions exclude abstentions.}

We average $(m_8-m)_+$ for scores $m_8$ at eight calls and $m$ at six. Gains on one scene cannot offset shortfalls on another. Draft has the smallest mean shortfall of the seven six-call methods.\appendixlink{app:shortfall}{ See Appendix~\ref{app:shortfall}.}
\legend{\textbf{Table 6. Shortfall in frame MUSIQ on 32 new scenes.} The mean includes zeros. The final column gives the reduction with Draft and its paired 95\% interval, computed from unrounded scores.}
\StartTab
\begin{tabular*}{\linewidth}{@{\extracolsep{\fill}}lrrr@{}}
\toprule
Six-call sampler & Below eight & Mean shortfall $\downarrow$ & Reduction with Draft\\
\midrule
Uniform six & 27/32 & 1.506 & $1.088\ [0.663,1.536]$\\
Matched reuse & 22/32 & 0.662 & $0.245\ [0.146,0.356]$\\
Ridge & 18/32 & 0.513 & $0.095\ [0.047,0.149]$\\
\hi{Draft} & 18/32 & \hi{0.418} & ---\\
\bottomrule
\end{tabular*}
\EndTab
\lead{Visual preference.} Three groups of four viewers watched the same 25 pairs of muted videos (5, 10 or 15 seconds) with method labels hidden. Each panel discussed each pair and submitted one joint choice. Panel A, which included one project member, reported no preference on 22/24 judged pairs (\textbf{91.7\%}). Panels B and C had no project members and reported 20/22 and 18/20 ties, respectively (\textbf{90.5\%} together). Of all 75 responses, 60 (80.0\%) were ties, six favored eight calls, none favored Draft and nine were abstentions.\appendixlink{app:viewing}{ See Appendices~\ref{app:viewing}--\ref{app:examples}.}

\lead{Reference fidelity.} Against eight calls, Draft improves on uniform six in DINO, CLIP and motion on all 32 scenes. Relative to Draft, matched reuse reduces DINO and CLIP distances by 0.00049 and 0.00010 and motion error by 0.0002 pixels. Its aesthetic score is 0.013 higher.\appendixlink{app:videoeval}{ See Appendix~\ref{app:videoeval}.}

\lead{Sound alone.} Panel A preferred eight calls on nine pairs and Draft on four, with 11 ties and one abstention. For RMS-matched Audiobox Aesthetics~\cite{box} production quality, Draft differs by $-0.004$ $[-0.022,0.013]$ from matched reuse, $-0.159$ $[-0.287,-0.039]$ from uniform six and $-0.173$ $[-0.321,-0.024]$ from eight calls.\appendixlink{app:early}{ Appendix~\ref{app:early} tests alternative audio schedules.}

\legend{\textbf{Table 7. What the noise input contributes.} DDPM and DiT measure $\mathcal E$ in RGB. H3 measures prediction of $c_6$ on two archived sets. Table~5 compares the complete calibrated head with reuse on generated frames.}
\StartTab
\begin{tabular*}{\linewidth}{@{\extracolsep{\fill}}lll@{}}
\toprule
Generator & Control & Effect of seeing the scheduled draws\\
\midrule
Pixel DDPM & Independent draws, same weights & $42.9\%$ lower mean $\mathcal E$\\
DiT-XL/2 & Retrained without draws & Lower $\mathcal E$ in 122/128 and 39/40 classes\\
MiniMax-H3 & Retrained without $z_6$ & Target RMSE lower by $2.45\%$ and $2.47\%$\\
\bottomrule
\end{tabular*}
\EndTab
\section{Conclusion}
A sampler can inject every noise draw and still miss how the denoiser would have responded. Draft predicts that response. On DDPM, matching the draws improves the distribution of continuations, a gain that paired errors alone cannot establish. On H3 the correction must reach the denoiser before it commits to a clean estimate. Acting at that point lets one matrix replace two of eight calls. Generation took 22.7\% less time, with no visual preference in 60 of 66 judged comparisons (90.9\%).
\clearpage
\header{References}
\begingroup\small
\raggedright

\endgroup
\clearpage
\appendix
\newcommand{\study}[3]{\clearpage\header{#1}\section{#2}\label{app:#3}}
\setcounter{table}{0}\setcounter{figure}{0}
\renewcommand{\thetable}{S\arabic{table}}
\renewcommand{\thefigure}{S\arabic{figure}}
\newcommand{\stbl}[3]{\refstepcounter{table}\label{tab:#1}\legend{\textbf{Table \thetable. #2} #3}}
\newcommand{\sfig}[3]{\refstepcounter{figure}\label{fig:#1}\legend{\textbf{Figure \thefigure. #2} #3}}
\newcommand{\Jump}[2]{\ref{app:#1} & \hyperref[app:#1]{#2} & \pageref{app:#1}}
\header{Supplementary material}
\section{The state at the end of a gap}\label{app:algorithm}
\lead{Guide to the supplement.} Appendices A--D give the derivations. The experiments follow in the order of the paper, with separate training and evaluation protocols for the DDPM, DiT and H3.
\StartTab
\renewcommand{\arraystretch}{1.00}
\begin{tabular*}{\linewidth}{@{\extracolsep{\fill}}llr@{\hskip 17pt}llr@{}}
\toprule
Sec. & Topic & Page & Sec. & Topic & Page\\
\midrule
\Jump{coupling}{Path error and conditional variance} & \Jump{oracle}{Noise and linear prediction of the target}\\
\Jump{rotation}{A coupling with a fixed output law} & \Jump{dev}{Development controls for H3}\\
\Jump{replay}{Midpoint replay and re-noising} & \Jump{history}{Retesting on the original scenes}\\
\Jump{pixel}{Training the pixel DDPM head} & \Jump{protocol}{Scene selection and matched controls}\\
\Jump{local}{Training targets and noise inputs} & \Jump{paired}{Sensitivity to individual scenes}\\
\Jump{controls}{Temporal forecasts and grid controls} & \Jump{shortfall}{Shortfalls from eight calls}\\
\Jump{replication}{Independent replication design} & \Jump{videoeval}{Frame quality and motion}\\
\Jump{visual}{Eight continuations of one prefix} & \Jump{sound}{Stereo audio at two signal levels}\\
\Jump{real}{Comparison with real images} & \Jump{audiopath}{Audio controls at six calls}\\
\Jump{budgets}{Paired seeds at three call budgets} & \Jump{early}{Audio timing in the prefix}\\
\Jump{ditfit}{DiT training and class splits} & \Jump{bands}{Timing of high-frequency energy}\\
\Jump{decomp}{Components of energy distance} & \Jump{clock}{Timing protocols and measurements}\\
\Jump{grid}{DiT on alternative time grids} & \Jump{viewing}{Three panels on 25 video pairs}\\
\Jump{replaydev}{Corrections at the first resumed call} & \Jump{examples}{Matched frames from visual ties}\\
\Jump{ditgallery}{DiT samples and class recognition} & \Jump{remaining}{Visual preferences and abstention}\\
\Jump{matrix}{Fitting and calibrating the H3 head} &  & & \\
\bottomrule
\end{tabular*}
\EndTab

\topic{The interval identity}
Let $j=r+1$ be the first call after the gap and $p_{u:v}=\prod_{m=u}^{v} b_m$, with empty products equal to one. We track the known term $K$ in Eq.~\eqref{eq:target} and the contribution $S$ of the missing estimates separately. On a full training trajectory, initialize $K_{k+1}=x_{k+1}$ and $S_{k+1}=0$, then apply
\[
 K_{i+1}=b_iK_i+s_i z_{i+1}, \qquad
 S_{i+1}=b_i S_i+a_i c_i,\qquad k<i\le r.
\]
By induction, $x_j=K_j+S_j$ with $S_j=\sum_{i=k+1}^r a_i p_{i+1:r}c_i$. Subtracting the two expansions gives the cancellation condition in Section~3. For $W\ne0$ the shared target is $T=S_j/W$. If $W=0$, every shared prediction contributes zero. In this case we predict $S_j$ directly and set $\widehat x_j=K_j+\widehat S_j$. If all weights vanish, $K_j$ alone determines $x_j$.

\lead{Dimension of the discarded information.} Consider $h=r-k$ arbitrary output vectors in $d$ dimensions. If any $w_i\ne0$, varying $c_i$ alone spans the range of $C\mapsto S_j$. The map has rank $d$ and its kernel has dimension $(h-1)d$. For nonzero $w_i,w_\ell$, adding $v$ to $c_i$ and subtracting $(w_i/w_\ell)v$ from $c_\ell$ leaves $x_j$ unchanged. With the same subsequent inputs, the two paths agree from $j$ onward. This argument concerns the affine update and allows tuples that the frozen denoiser may never produce. For example, add $v$ to $c_{13}$ and subtract it from $c_{14}$. This leaves both the arithmetic mean and $c_{15}$ unchanged. Table~1 gives a change of $-0.1216v$ in the DDPM target and $-0.1003v$ in the DiT target, up to rounding.

\topic{A fixed-budget sampler}
\stbl{procedure}{One gap with $W\ne0$ in an $N$-call schedule.}{For image models $k=12,r=15,N=20$. For H3 video, $k=4,r=6,N=8$. Section~\ref{sec:video} gives the audio rule.}
\StartTab
\begin{tabular*}{\linewidth}{@{\extracolsep{\fill}}lp{.78\linewidth}@{}}
\toprule
Phase & Operation\\
\midrule
Collect & Run the frozen model with the original noise stream. Store the prefix features $H$, internal draws $Z$ and target $T$ from the same trajectory.\\
Fit & Regress $T-c_k$ on $(H,Z)$. Select the head on development trajectories and freeze it before evaluation.\\
Prefix & Evaluate calls $1,\ldots,k$, advance to $x_{k+1}$ and retain the features used in training.\\
Forecast & Draw $z_{k+2},\ldots,z_r$ and form $\widehat T=c_k+f_\phi(H,Z)$. Draw $z_{r+1}$ for the transition to the resumed call.\\
Advance & Compute $K_j$ using the same draws. Set $\widehat x_j=K_j+W\widehat T$. Equivalently, use $\widehat T$ at each missing update.\\
Resume & Evaluate $D_\theta$ at $\widehat x_j$ and complete the trajectory. The backbone runs $N-(r-k)$ times.\\
\bottomrule
\end{tabular*}
\EndTab
The derivation assumes first-order updates with known scalar coefficients. If a solver carries additional state across the gap, the next call may also need those variables. We count savings relative to the specified working grid.

\study{Supplementary material / Theory}{Scheduled noise, path error and output distributions}{coupling}
\topic{How much can a predictor gain from the draws?}
For a square-integrable target $T$, let $m_0=\E[T\given H]$ and $m_1=\E[T\given H,Z]$. The difference $m_1-m_0$ is measurable with respect to $(H,Z)$, and $T-m_1$ is orthogonal to every such square-integrable vector. Expanding the squared norm yields
\[
 \E\|T-m_0\|^2=\E\|T-m_1\|^2+\E\|m_1-m_0\|^2 .
\]
The same argument gives $\E\|T-f(H,Z)\|^2=\E\|T-m_1\|^2+\E\|m_1-f\|^2$. Retraining the head with and without $Z$ measures how much of the available reduction the chosen architecture and training procedure realize. Replacing $Z$ at fixed weights measures how much the fitted head relies on the draws.

\topic{Replacing the head's noise with an independent draw}
Condition on the full prefix and all draws outside the missing interval, including $z_{r+1}$. Write $F=c_k+f_\phi(H,Z)$ and $F'=c_k+f_\phi(H,Z')$ for an independent copy $Z'$ of $Z$. The sampler uses $Z$ in both cases. The full, aligned and independent-input states at the next call are
\[
 X=K(Z)+WT(Z),\qquad X_A=K(Z)+WF,\qquad X_I=K(Z)+WF'.
\]
For $\langle U,V\rangle_c=\E[(U-\E U)^\top(V-\E V)]$ we obtain
\begin{align}
 \E\|X_I-X\|^2-\E\|X_A-X\|^2 &=2W^2\langle F,T\rangle_c,\label{eq:case}\\
 \mathrm{tr}\,\mathrm{Cov}(X_A)-\mathrm{tr}\,\mathrm{Cov}(X_I)&=2W\langle K,F\rangle_c.\label{eq:law}
\end{align}
In Eq.~\eqref{eq:case}, $K$ cancels, $F$ and $F'$ have identical second moments and $\E[{F'}^\top T]=(\E F')^\top\E T$. In Eq.~\eqref{eq:law}, the two variance terms agree across constructions. The cross term vanishes for $F'$ because it is independent of $K$. The first identity measures fidelity to a particular target. The second describes the spread of the input to the next denoiser call.

\par\smallskip{\centering\includegraphics[width=\linewidth]{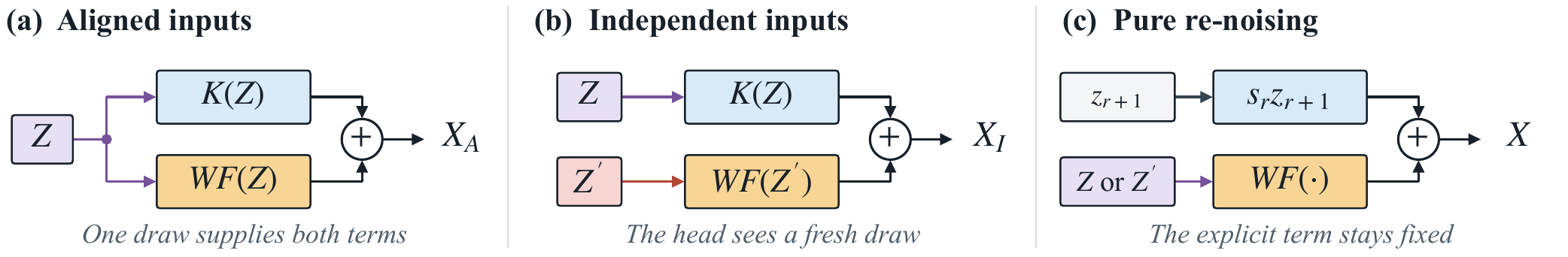}\par}\nobreak\sfig{noise-paths}{Two routes from a noise draw to the next network input.}{Blue denotes the known term and gold the learned contribution. An independent draw breaks the dependence shown in (a). In (c), the known term depends on the fixed draw entering the next retained call.}

For pure re-noising, $K$ is fixed. Since $F\overset{d}=F'$, an independent draw at fixed weights preserves the entire conditional law of the next input, and hence that of every output from a fixed suffix. Paired error can still change. In contrast, when the sampler carries part of the state forward, $K$ also contains internal draws (Fig.~3). Retraining without the draw or substituting reuse changes the predictor itself, so the fixed-weight identity no longer applies.

\topic{An unbiased conditional comparison}
Let $(Y_i,D_i)$ be the full and drafted continuations for branch $i$, and let $d$ be Euclidean distance divided by the square root of the dimension. For $m$ independent branches, the conditional half energy distance~\cite{energy} has estimator
\[
 \widehat{\mathcal E}=\frac{1}{m(m-1)}\sum_{i\ne j}
 \left[d(Y_i,D_j)-\tfrac12d(Y_i,Y_j)-\tfrac12d(D_i,D_j)\right].
\]
Each off-diagonal pair uses independent streams and estimates a product expectation. Diagonal distances $d(Y_i,D_i)$ estimate paired path error. We keep negative estimates of $\widehat{\mathcal E}$ and bootstrap whole prefixes. Two branches give two cross distances and one distance within each method. Eight branches give 56 ordered pairs. The expectation averages over the internal draws conditional on the remaining randomness.

\study{Supplementary material / Theory}{An optimal linear coupling at a fixed output distribution}{rotation}
Two samplers can generate the same distribution of images and still have different errors on paired draws. We construct such a pair on the 20-step pixel DDPM by transforming the Gaussian draws inside the gap at calls 13--15. Both samplers use the original nonlinear denoiser for the remaining calls.

\topic{Preserving the output law}
At one spatial position let $z=[z_{14},z_{15}]\in\mathrm{R}^{6}$. Condition on the full prefix and all external draws. Reusing $c_{12}$ yields a three-channel input to call 16 of the form $\mu+Lz$, where
\[
 L=[s_{13}b_{14}b_{15}I_3,\;s_{14}b_{15}I_3],\qquad LL^\top=\tau^2 I_3.
\]
The term $\mu$ contains the incoming state, the reused prediction and the draw entering call 16. The full state is $X=\mu+Lz+W(T-c_{12})$. Consider a prediction $c_{12}+(M-L)z/W$. Its boundary state is $\mu+Mz$. If $MM^\top=LL^\top$, the new Gaussian vector has exactly the same conditional distribution as the reuse vector. Each spatial position uses its own independent pair of RGB draws. The full field therefore retains its joint law. Applying the same deterministic suffix, even one that couples pixels, preserves this equality.

\topic{Minimizing the error at call 16}
We use a single $M$ across all pixels and trajectories. Define $C=\E[(X-\mu)z^\top]$ over training trajectories and sites. The squared-loss fit is
\[
 \min_{MM^\top=\tau^2 I_3}\E\|X-\mu-Mz\|^2 .
\]
Using $\E zz^\top=I_6$, the quadratic term in $M$ is the constant $3\tau^2$. It remains to maximize $\mathrm{tr}(MC^\top)$. For a thin singular value decomposition $C=U\Lambda V^\top$, each diagonal entry of $U^\top M V$ is at most $\tau$ because $M$ has operator norm $\tau$. Taking $M_\star=\tau U V^\top$ attains the bound $\tau\,\mathrm{tr}(\Lambda)$ and satisfies the constraint. We estimate $C=L+W\E[(T-c_{12})z^\top]$, using the known Gaussian covariance and averaging the second term over $1,536\times32\times32$ training sites.

\stbl{rotation}{Three maps with identical conditional output laws.}{The 256 evaluation seeds start at 480000. State error is mean squared error per coordinate at call 16. Wins count seeds where the fitted map improves over the row.}
\StartTab
\begin{tabular*}{\linewidth}{@{\extracolsep{\fill}}lrrrr@{}}
\toprule
Map & State MSE & Final RGB RMSE & State wins & RGB wins\\
\midrule
$M_\star$ & .00461905 & .086987 & --- & ---\\
$L$ (reuse) & .00463676 & .087138 & 208 & 188\\
$-M_\star$ & .51761756 & .155850 & 256 & 256\\
\bottomrule
\end{tabular*}
\EndTab
The fitted coupling reduces state MSE by $1.771\times10^{-5}$ $[1.519,2.033]\times10^{-5}$ relative to reuse. Final RGB RMSE falls by $1.508\times10^{-4}$ $[1.167,1.856]\times10^{-4}$. Negating the fitted map preserves its covariance but increases paired error. The equality in distribution holds for any sample size.

\par\smallskip{\centering\includegraphics[width=\linewidth]{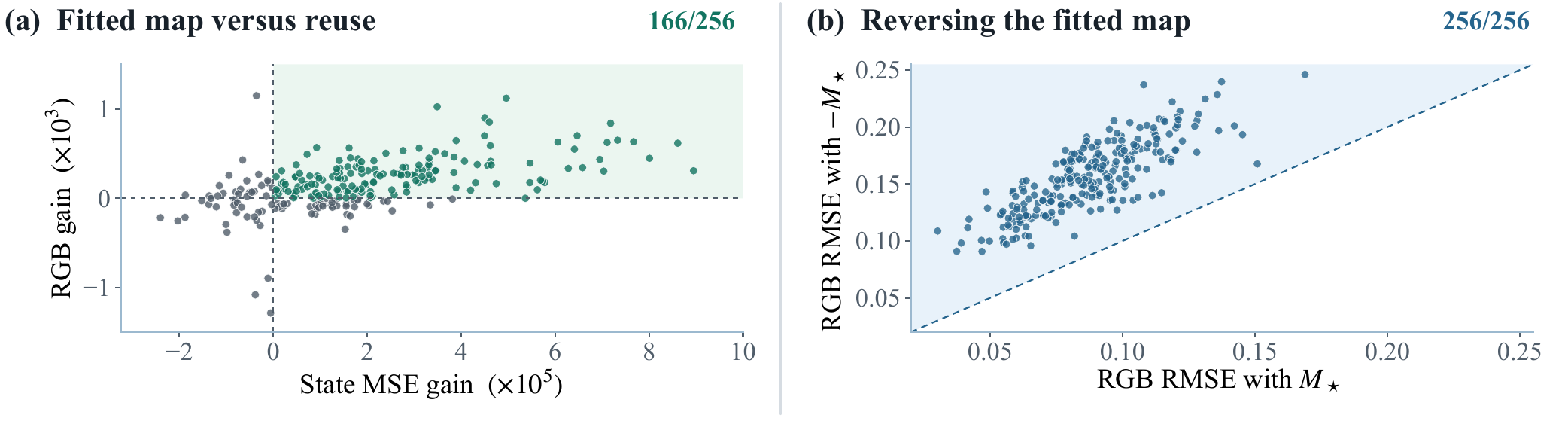}\par}\nobreak\sfig{exact-law}{Path fidelity at a fixed output distribution.}{Each point represents one seed. (a) Reuse error minus fitted-map error. The fitted map reduces both errors on 166 seeds. (b) Negating the fitted map increases paired RGB error on every seed. The diagonal marks equal errors.}

Every statistic of the generated distribution is invariant to the choice of coupling above. This is why the midpoint refresh comparison reports both paired RGB error and the distributional estimate based on off-diagonal pairs.

\study{Supplementary material / Theory}{When replay can change the next state}{replay}
Once the denoiser has run on both sides of a gap, we can interpolate between its two predictions. We adapt the midpoint rule of HINT~\cite{hint} to the clean estimates in Eq.~\eqref{eq:update}. If we cache the estimate at the right endpoint, the coefficient on the incoming state determines how much of the correction survives.

\topic{An exact expression for midpoint replay}
Let $k$ be the last prefix call, $j=r+1$ the resumed call and $c_L=c_k$. Reuse $c_L$ across the gap to reach a provisional input $x_j^-$. Evaluate the frozen denoiser there to obtain $c_R=D_\theta(x_j^-,t_j,u)$. Return to $x_k$ and replay updates $i=k,\ldots,j-1$ with their original draws, using
\[
 \widetilde c_i=c_L+\lambda_i(c_R-c_L),\qquad
 \lambda_i=\frac{(\sigma_i+\sigma_{i+1})/2-\sigma_k}{\sigma_j-\sigma_k}.
\]
Here $\sigma_i$ is the marginal forward noise standard deviation for the image schedules. Keep $c_R$ fixed at $j$. Denote the input difference between replay and reuse at position $i$ by $\delta_i$. Then $\delta_k=0$, and before $j$ we have
\[
 \delta_{i+1}=b_i\delta_i+a_i\lambda_i(c_R-c_L).
\]
At $j$ the two updates have the same prediction and draw. Hence $\delta_{j+1}=b_j\delta_j$, giving
\[
 \delta_{j+1}=L_{\rm rep}(c_R-c_L),\qquad
 L_{\rm rep}=\sum_{i=k}^{j-1}a_i\lambda_i\prod_{m=i+1}^j b_m.
\]
On both image grids, replay can change the next state. For H3, $b_7=0$ in both modalities. Since each term of $L_{\rm rep}$ contains this factor, the entire correction vanishes.

\stbl{carry}{Propagation of a replay correction.}{The image rows use the 20-point schedules with $\sigma_i=\sqrt{1-\bar\alpha_i}$. The H3 result holds for any interpolation coefficients provided the clean estimate at the resumed call stays fixed.}
\StartTab
\begin{tabular*}{\linewidth}{@{\extracolsep{\fill}}lrrrr@{}}
\toprule
Sampler & Last prefix $k$ & Resumed call $j$ & State carry $b_j$ & $L_{\rm rep}$\\
\midrule
Pixel DDPM & 12 & 16 & .5694 & .2400\\
DiT, DDIM $\eta=.7$ & 12 & 16 & .6904 & .2390\\
H3 video and audio & 4 & 7 & 0 & 0\\
\bottomrule
\end{tabular*}
\EndTab
\topic{A prediction made before the resumed call}
Draft changes the input to call 7 itself. With common times and noise, the next state difference becomes
\[
 x_8^{\rm draft}-x_8^{\rm reuse}
 =a_7\left[D_\theta(x_7^{\rm draft},t_7,u)-D_\theta(x_7^{\rm reuse},t_7,u)\right].
\]
For joint audio and video prediction the denoiser reads both inputs and $a_7$ acts per modality. A changed video input can therefore affect the soundtrack even when both methods use the same audio schedule and the same incoming audio state.

\lead{Caching a velocity prediction.} The derivation assumes that the clean estimate stays fixed and the solver carries no other state. If we cache a velocity and reconstruct the clean estimate from a revised input, the clean estimate itself changes. Appendix~\ref{app:replaydev} compares replay in clean and noise coordinates on DiT.

\topic{From input error to a bound on the final conditional distribution}
Fix the prefix and the draws outside the gap. Write $S_Y=\E d(Y,Y')$ and $S_D=\E d(D,D')$ for the two spreads, and $G$ for the remaining denoising and decoding steps. Use root mean square distance in both spaces. If $G$ is $L$-Lipschitz on the relevant pairs of inputs, then
\[
 \mathcal E+\tfrac12|S_Y-S_D|\ \le\ \E d(Y,D)\
 \le\ L|W|\sqrt{\E d(T,\widehat T)^2}.
\]
For the first inequality, insert $Y'$ or $D$ between $Y$ and $D'$ in the triangle inequality. The two bounds give $\E d(Y,D')\le\E d(Y,D)+\min(S_Y,S_D)$. Subtract the mean spread. This step holds for any suffix. The second inequality uses Eq.~\eqref{eq:target} and Cauchy--Schwarz. The bound controls the population distance. It does not order predictors by that distance, as Table~\ref{tab:targets} illustrates.
\study{Supplementary material / Pixel DDPM}{Training the two-stage pixel predictor}{pixel}
\lead{Frozen model and grid.} We use the $\epsilon$-prediction U-Net from the public \href{https://huggingface.co/google/ddpm-cifar10-32/tree/267b167dc01f0e4e61923ea244e8b988f84deb80}{CIFAR-10 DDPM}. Our grid contains 20 training indices, from 950 to 0 in steps of 50. Write $u_i$ and $v_i$ for the cumulative signal power at the current and next positions, respectively, and let $\rho_i=u_i/v_i$. At the clean endpoint $v_i=1$. We clip the clean estimate to $[-1,1]$ and use the fixed-small variance update with
\[
 a_i=\frac{\sqrt{v_i}(1-\rho_i)}{1-u_i},\qquad
 b_i=\frac{\sqrt{\rho_i}(1-v_i)}{1-u_i},\qquad
 s_i^2=\frac{(1-v_i)(1-\rho_i)}{1-u_i}.
\]
Training uses seeds 394000--395535 and development uses seeds 396000--396127. We measure savings relative to the 20-call grid. Appendix~\ref{app:real} also reports results for the original 1,000-call sampler.

\topic{Predicting the residual and refining it with U-Net features}
We concatenate six RGB tensors, $c_{12}$, $4(c_{12}-c_{11})$, $x_{12}$, $x_{13}$, $z_{14}$ and $z_{15}$, and use the resulting 18 channels to predict $10(T-c_{12})$. A $5\times5$ convolution initialized by ridge regression runs in parallel with a CNN. The CNN has four 40-channel residual blocks between its input and output convolutions. Each block applies two $3\times3$ convolutions separated by SiLU and adds one quarter of the result to its input. The local predictor has 124,473 parameters.

We minimize mean squared error for 3,500 AdamW updates with 50 warm-up steps, a peak learning rate of .001, cosine decay and batches of 16. For augmentation we apply the same flips and transpositions to inputs and targets.

\lead{Features from call 12.} After freezing the local predictor, we extract two U-Net feature maps. The last residual block of the penultimate upsampling stage gives a $16\times16\times256$ tensor and the final normalization layer gives a $32\times32\times128$ tensor. We round both maps to half precision. A pointwise projection to 12 channels followed by pixel unshuffle turns the larger map into 48 channels at half resolution. We project the smaller map to 28 channels. Packing the original inputs and the local RGB prediction adds 84 channels. The correction network fuses these 160 channels at half resolution and uses a residual branch at quarter resolution to predict an RGB correction.

\lead{Training and model selection.} We train the 866,516-parameter correction network for 4,000 AdamW updates with batches of 16 and a peak learning rate of .0007. Every 250 steps, we fit a scalar gain in $[0,1]$ by least squares on development trajectories. We select the checkpoint with the lowest development MSE. With both feature maps, this selects step 3,750 with gain .9071. With both maps set to zero throughout training and inference, it selects step 4,000 with gain .8695. Both heads see the same noise draws.

\stbl{features}{Contribution of the U-Net feature maps at fixed capacity.}{Each of 512 prefixes has two continuations. Here we mask the two decoder maps in the correction network. Appendix~\ref{app:local} separately masks the internal noise draws in the local predictor.}
\StartTab
\begin{tabular*}{\linewidth}{@{\extracolsep{\fill}}lrrrrr@{}}
\toprule
Predictor & Calls & RGB RMSE & PSNR (dB) & $\mathcal E\times10^3$ & Spread\\
\midrule
Correction with decoder maps & 17 & .04533 & 33.81 & 3.445 & .12744\\
Same correction with maps masked & 17 & .04635 & 33.57 & 3.642 & .12662\\
Multiscale correction & 17 & .04631 & 33.58 & 3.648 & .12661\\
Midpoint refresh & 18 & .04753 & 33.04 & 4.140 & .11980\\
\bottomrule
\end{tabular*}
\EndTab
The decoder maps reduce relative RGB RMSE by $2.40\%$ $[1.81,2.99]$ and $\mathcal E$ by $0.000197$ $[0.000145,0.000251]$ compared with the masked control. Both maps come from a call that the two 17-call schedules already retain.

\topic{Changing the supervision at fixed capacity}
For Sec.~3 we keep all 18 channels and fit one $5\times5$ convolution per target without a bias. The design includes all $32^2$ sites in 1,536 trajectories with two pixels of zero padding. We regress each target minus $c_{12}$ on these patches in double precision. The design has full rank with 450 inputs per channel.

Let $\mathcal V$ be the space of linear patch predictions and $p$ the projection of $T-c_{12}$ onto $\mathcal V$. For a prediction $q\in\mathcal V$ from any other supervision, write $R(q)=W^2\E\|T-c_{12}-q\|^2$. Orthogonality gives
\[
 R(q)-R(p)=W^2\E\|p-q\|^2 .
\]
For the empirical fit this is an identity on the training sites. Table~\ref{tab:targets} tests the ordering on new prefixes and follows each prediction through the remaining five network calls.

\study{Supplementary material / Pixel DDPM}{Training targets and access to internal draws}{local}
Figure~3 changes which Gaussian draws the trained head sees. Here we let the network adapt to missing information during training. We use the 124,473-parameter local predictor before the decoder correction. Its masked counterpart receives zeros for $z_{14}$ and $z_{15}$ during both training and inference. The sampler uses its original Gaussian draws in both cases.

\stbl{local}{Propagation of prediction error from the gap to the final image.}{The 256 seeds start at 397000. The first three error columns report RMSE for $T$, $x_{16}$ and final RGB. DCT denotes a linear channel map fitted separately by frequency. The last three rows each retain one additional call.}
\StartTab
\begin{tabular*}{\linewidth}{@{\extracolsep{\fill}}lrrrrr@{}}
\toprule
Method & Calls & Target & Resumed input & RGB & PSNR (dB)\\
\midrule
Reuse & 17 & .10654 & .06846 & .09161 & 27.13\\
DCT without draws & 17 & .08651 & .05559 & .07381 & 29.11\\
DCT with draws & 17 & .06531 & .04197 & .05912 & 31.26\\
Local CNN without draws & 17 & .08319 & .05346 & .07129 & 29.36\\
Local CNN with draws & 17 & .05565 & .03576 & .05124 & 32.54\\
\midrule
Keep call 13 & 18 & .07120 & .04575 & .06143 & 30.59\\
Keep call 14 & 18 & .05329 & .03424 & .04908 & 32.76\\
Keep call 15 & 18 & .07261 & .04666 & .06754 & 29.99\\
\bottomrule
\end{tabular*}
\EndTab
Relative to its masked counterpart, the local CNN reduces paired RGB error by $28.25\%$ $[25.76,30.64]$ and improves on 241 of 256 seeds. The reduction relative to reuse is $44.08\%$ $[41.97,46.12]$. As Eq.~\eqref{eq:target} predicts, the first two error columns are proportional up to rounding. The last five denoiser calls then transform the input differences nonlinearly.

\topic{Variation between continuations of the same prefix}
We use a separate set of 256 prefixes starting at seed 399000. For the second continuation of each prefix, we draw $z_{14}$ and $z_{15}$ with the seed increased by 1,000 and hold all other draws fixed. A head that sees the prefix alone gives the same forecast for both branches. The explicit noise terms in the sampler can still produce two different images. When the head also sees the draws, the forecast itself can vary between branches.

\stbl{local-law}{Paired and cross-branch errors for two continuations.}{Matched RMSE pairs each output with its own full continuation. Crossed RMSE pairs it with the other full continuation. The reference spread is .13991.}
\StartTab
\begin{tabular*}{\linewidth}{@{\extracolsep{\fill}}lrrrr@{}}
\toprule
Method & Matched RMSE & Crossed RMSE & Spread & $\mathcal E\times10^3$\\
\midrule
Reuse & .08682 & .12667 & .07211 & 20.663\\
Local CNN without draws & .06758 & .11706 & .07477 & 9.719\\
Local CNN with draws & .04929 & .13542 & .12250 & 4.215\\
Keep call 13 & .05852 & .11275 & .07439 & 5.604\\
Keep call 14 & .04670 & .13230 & .11694 & 3.879\\
Keep call 15 & .06422 & .13577 & .11243 & 9.605\\
\bottomrule
\end{tabular*}
\EndTab
With access to the draws, the local head reduces $\mathcal E$ by .00550 $[.00501,.00602]$ relative to the masked fit. Its within-prefix spread rises from .07477 to .12250. The effect of the internal draws on both path error and the distribution of continuations is still visible after five more denoiser calls.

\topic{Which clean estimate should a linear head predict?}
Each linear head sees the same draws and inserts one forecast at calls 13--15. We use seeds 6123000--6123255, replacing $z_{14},z_{15}$ on the second branch with draws from 6124000--6124255. The primary outcome is RMSE at call 16.

\stbl{targets}{Identical 1,350-coefficient heads trained on different targets.}{All entries are in thousandths. Each difference subtracts the sampler fit from the corresponding alternative. We average the two branch errors before resampling whole prefixes (20,000 draws, seed 26121613). Brackets give paired 95\% intervals.}
\StartTab
\setlength{\tabcolsep}{2pt}
\begin{tabular*}{\linewidth}{@{\extracolsep{\fill}}lrrrrrr@{}}
\toprule
Target & Input & Difference & RGB & Difference & $\mathcal E$ & Difference\\
\midrule
Sampler $T$ & 48.10 & --- & 63.33 & --- & 8.29 & ---\\
Arithmetic mean & 48.73 & $+0.63\ [0.48,0.78]$ & 63.79 & $+0.47\ [0.12,0.81]$ & 8.93 & $+0.64\ [0.54,0.74]$\\
Last $c_{15}$ & 50.63 & $+2.53\ [2.29,2.77]$ & 66.82 & $+3.50\ [2.88,4.15]$ & 8.04 & $-0.25\ [-0.45,-0.04]$\\
\bottomrule
\end{tabular*}
\EndTab
The sampler weights minimize both paired errors. The last estimate yields the smallest $\mathcal E$.

\study{Supplementary material / Pixel DDPM}{Comparing the feature head with 17- and 18-call controls}{controls}
We evaluate the frozen feature head on 256 archived prefixes starting at seed 405000. These prefixes originally served to compare a multiscale predictor with several sampling rules. The alternate branches use seeds 406000--406255. We retain the feature maps, weights and gain from Appendix~\ref{app:pixel} and regenerate both full continuations for each prefix. The distance between them matches the archived value exactly for all 256 prefixes. This retrospective comparison uses a separate seed range from the independent replication.

\topic{Controls on the original and respaced grids}
\lead{Reuse and extrapolation.} Reuse holds $c_{12}$ fixed. At offset $j=1,2,3$ in the gap, linear extrapolation uses $\operatorname{clip}_{[-1,1]}(c_{12}+j(c_{12}-c_{11}))$. Both rules retain the explicit noise terms. The multiscale predictor refines the local forecast over a wider spatial neighborhood. The final head also reads the internal U-Net maps.

\lead{Replay and refresh.} Midpoint replay uses weights .08237, .27410, .52243 and .83070 for updates 12--15 (Appendix~\ref{app:replay}). A guarded variant accepts the correction when its $\ell_1$ norm is at most 10\% of the provisional state's norm. It accepts all 512 continuations here. Midpoint refresh spends one more call to evaluate the denoiser inside the gap.

\lead{Shorter grids.} For $n$ calls, we select zero-based indices $\operatorname{round}(19i/(n-1))$ for $i=0,\ldots,n-1$. Each jump uses the posterior coefficients for its endpoints. We weight each intervening Gaussian increment by the product of subsequent state coefficients. For a jump from $p$ to $q$, this gives variance $\sum_{i=p}^{q-1} s_i^2\prod_{m=i+1}^{q-1} b_m^2$, the fixed-small variance of the direct jump. The initial noise, branch draws and suffix draws match the full trajectory.

\stbl{frontier}{The feature head on 256 archived prefixes.}{RMSE gain is the mean relative reduction per branch, in percent. Energy gain subtracts the head's $\mathcal E$ from the control's, in thousandths. Brackets give paired 95\% intervals.}
\StartTab
\begin{tabular*}{\linewidth}{@{\extracolsep{\fill}}lrrrrr@{}}
\toprule
Method & Calls & RMSE & $\mathcal E\times10^3$ & RMSE gain (\%) & Energy gain\\
\midrule
Feature head & 17 & .04503 & 3.322 & --- & ---\\
Multiscale head & 17 & .04603 & 3.551 & $+2.27\,[1.54,3.01]$ & $+0.23\,[0.15,0.31]$\\
Reuse & 17 & .08895 & 21.430 & $+49.87\,[48.29,51.43]$ & $+18.11\,[17.13,19.11]$\\
Linear forecast & 17 & .17405 & 84.287 & $+73.96\,[72.87,75.02]$ & $+80.96\,[77.77,84.23]$\\
Midpoint replay & 17 & .08174 & 16.616 & $+45.32\,[43.67,46.95]$ & $+13.29\,[12.46,14.16]$\\
Guarded replay & 17 & .08174 & 16.616 & $+45.32\,[43.67,46.95]$ & $+13.29\,[12.46,14.16]$\\
Short grid & 17 & .06540 & 12.562 & $+23.85\,[19.70,27.74]$ & $+9.24\,[7.80,10.86]$\\
Short grid & 18 & .05529 & 8.348 & $+6.12\,[0.32,11.67]$ & $+5.03\,[3.84,6.31]$\\
Midpoint refresh & 18 & .04853 & 4.302 & $+3.14\,[-0.88,6.97]$ & $+0.98\,[0.58,1.38]$\\
\bottomrule
\end{tabular*}
\EndTab
At 17 calls the feature head gives an RGB RMSE of .04503, compared with .06540 for direct respacing and .08174 for midpoint replay. It also reduces error by 2.27\% $[1.54,3.01]$ relative to the multiscale predictor. Among the 18-call controls, midpoint refresh comes closest to the full trajectory. We use the 512-prefix comparison in Table~\ref{tab:features} to estimate the variance for the independent replication.

These replay results concern our adaptation to stochastic updates in clean-estimate coordinates. Shorter grids use their own state transitions. Table~2 times each method from the initial noise on 32 separate seeds. We use PyTorch 2.14.1 and Diffusers 0.40.0 for both image models.

\topic{Learned temporal forecasts on the eight-branch panel}
We adapt the temporal regression of L2P~\cite{l2p} (Eqs.~14--15) to the DDPM U-Net. For each $i=13,14,15$, regress $f_i$ on $f_1,\ldots,f_{i-1}$ using one scalar per lag shared across channels and sites. We fit all 39 coefficients by least squares on the 1,536 full training paths in Appendix~\ref{app:pixel}. At inference we feed predictions back into the history. Both variants use calls 1--12 and 16--20 and keep all original random increments.

For $f_i=c_i$ we use the predicted clean estimate directly. Its weighted contribution is fixed across branches. For $f_i=\epsilon_i$ we convert the predicted noise to a clean estimate using the current $x_i$ and clip it to $[-1,1]$. This conversion can read the internal draws through $x_i$ and therefore lies outside the restriction in Eq.~\eqref{eq:bound}. These are adaptations to our grid and prediction coordinates. The original method fits transformer features.

We use all 128 prefixes from Fig.~3. Prefix $i$ starts at seed $450000+i$, with $i=0,\ldots,127$. The eight branch seeds start at $460000+8i$. All 1,024 recomputed Draft RGB errors match the archive. For Eq.~\eqref{eq:bound}, we center targets within each prefix, divide by eight and average over coordinates. We bootstrap the relative reduction in mean input MSE over whole prefixes (20,000 draws, seed 26121614).

\study{Supplementary material / Pixel DDPM}{Independent replication against midpoint refresh}{replication}
We used 256 seeds beginning at 401000 to choose which call to retain. For each choice we evaluated the denoiser at the retained position and reused the latest available clean estimate at the other two positions. Retaining call 14 lets the control use the new estimate at call 15 as well. The state entering call 14 comes from the control's own trajectory.

\stbl{placement}{Placement on the 20-step pixel grid.}{The three 18-call rows differ only in the position of the extra evaluation. The first and last observed positions outside the gap remain 12 and 16.}
\StartTab
\begin{tabular*}{.96\linewidth}{@{\extracolsep{\fill}}lrrrr@{}}
\toprule
Method & Calls & Target RMSE & State RMSE & RGB RMSE\\
\midrule
Reuse & 17 & .10504 & .06750 & .08792\\
Keep 13 & 18 & .06935 & .04456 & .05880\\
Keep 14 & 18 & .05154 & .03312 & .04677\\
Keep 15 & 18 & .07088 & .04554 & .06424\\
\bottomrule
\end{tabular*}
\EndTab
\topic{Paired outcomes and sample size}
For prefix $i$ and branch $j\in\{1,2\}$, let $d_{ij}$ and $r_{ij}$ denote the RGB errors of Draft and refresh relative to the same full output. The percentage gain on prefix $i$ is $G_i=50\sum_{j=1}^2 (1-d_{ij}/r_{ij})$. The second outcome is $\widehat{\mathcal E}_{i,{\rm refresh}}-\widehat{\mathcal E}_{i,{\rm draft}}$. We claim an improvement on both outcomes when the lower bounds of both two-sided 95\% intervals exceed zero.

The first 512 prefixes start at seed 410000, with alternate draws from 411000 onward. The standard deviation of $G_i$ is 29.46 percentage points. Under a normal approximation, detecting a two-point change with 80\% power at a two-sided 5\% level requires $(2.80\times29.46/2)^2\simeq1,701$ prefixes. We fixed the replication size at 1,792 new prefixes, with initial seeds 420000--421791. For each second branch we increased the seed by 10,000 for the draws entering calls 14 and 15 and kept all earlier and later draws fixed.

\stbl{replicate}{Paired gains over midpoint refresh.}{We resample whole prefixes, keeping both branches together. Percentile intervals use 20,000 resamples with seed 20261214. Energy and absolute RGB gains are in thousandths.}
\StartTab
\begin{tabular*}{\linewidth}{@{\extracolsep{\fill}}rlrrr@{}}
\toprule
Prefixes & Quantity & Gain & 95\% interval & Wins\\
\midrule
512 & Relative RMSE (\%) & 2.11 & $[-0.43,4.64]$ & 296\\
& Half energy & .695 & $[.447,.938]$ & 345\\
& Absolute RMSE & 2.204 & $[1.100,3.303]$ & 309\\
\midrule
1,792 & Relative RMSE (\%) & 1.93 & $[0.47,3.37]$ & 1,075\\
& Half energy & .424 & $[.263,.581]$ & 1,193\\
& Absolute RMSE & 2.193 & $[1.560,2.818]$ & 1,115\\
\bottomrule
\end{tabular*}
\EndTab
The first 512 prefixes inform the sample size. The replication uses the 1,792 new prefixes alone. The relative RMSE gain averages branchwise reductions, which explains why it differs from the reduction computed from the two means in Table~2. The 10.6\% reduction in $\mathcal E$ uses the ratio of the aggregate means. On the replication set, Draft also reduces the absolute error in spread by .00759 $[.00708,.00811]$.

\study{Supplementary material / Pixel DDPM}{Predictions and continuations with matched noise}{visual}
\begingroup
\par\smallskip{\centering\includegraphics[width=.925\linewidth]{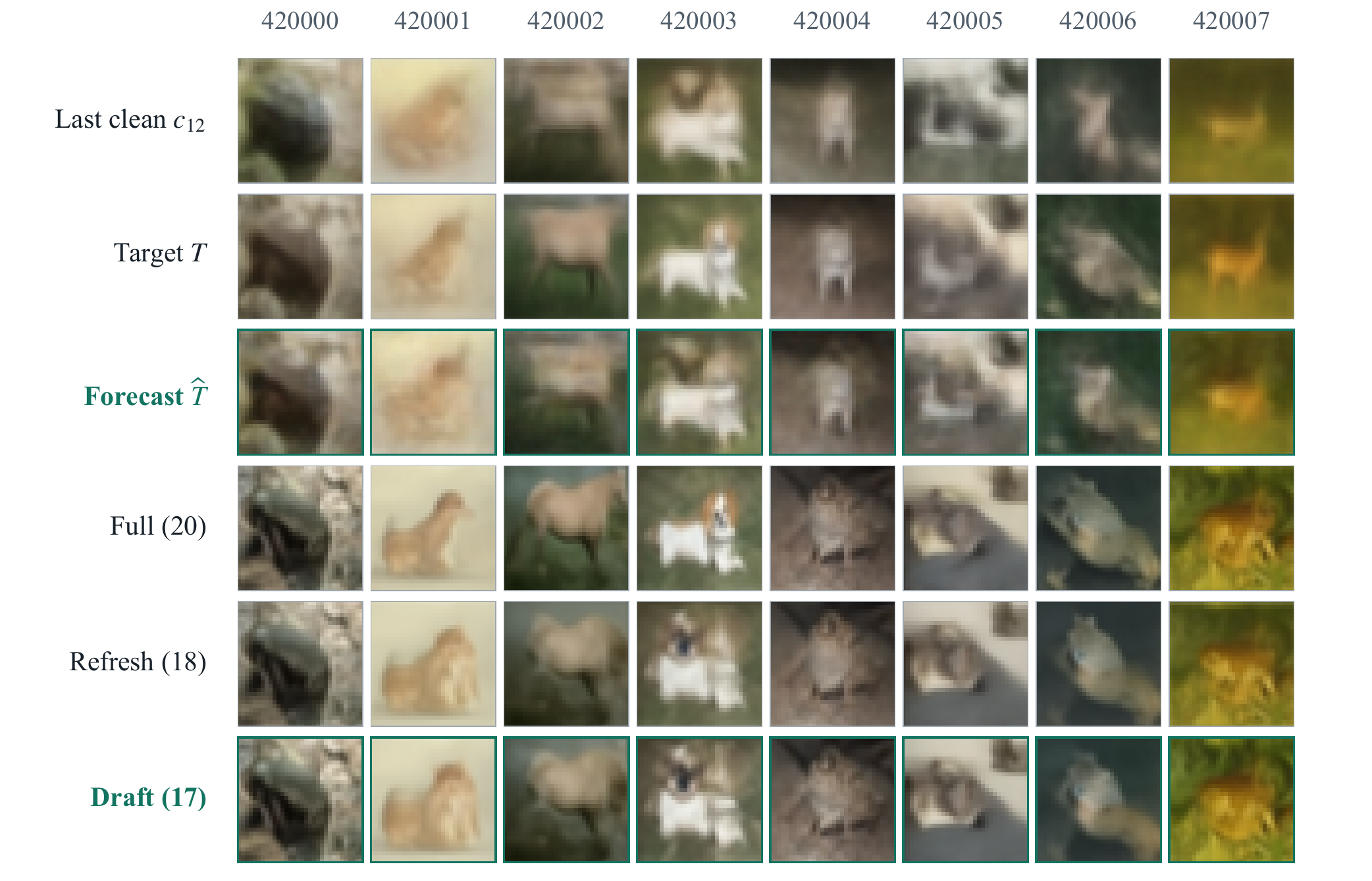}\par}\nobreak\sfig{prefixes}{From the last observation to the final image.}{Columns show the first eight seeds of the independent replication, in order. Each column contains the last retained estimate, the target, its forecast and three outputs for the same branch. The original $32\times32$ arrays share a display scale.}

\par\smallskip{\centering\includegraphics[width=.925\linewidth]{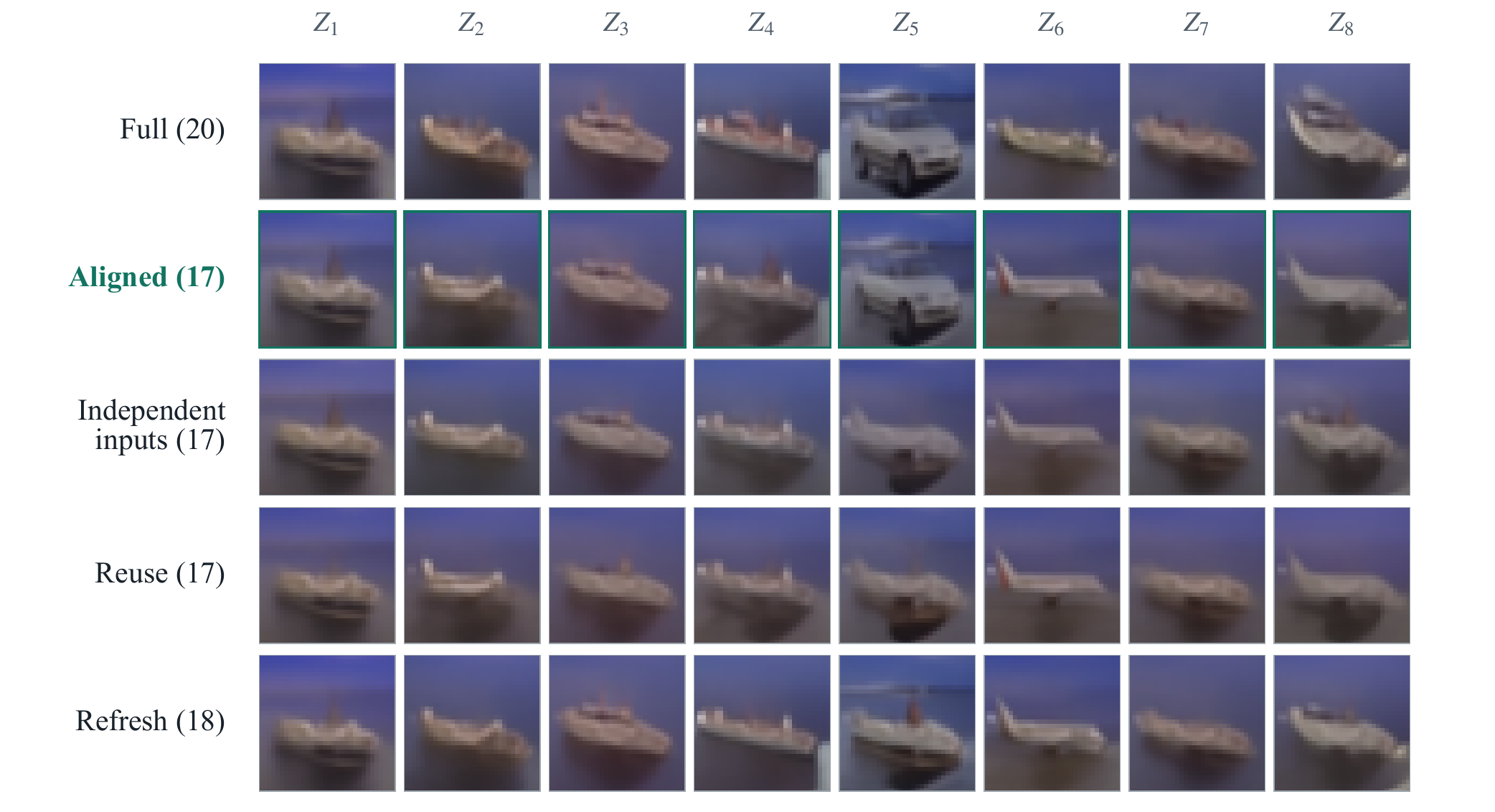}\par}\nobreak\sfig{branches}{Eight continuations of the first prefix in Fig.~3.}{The prefix uses seed 450000. Columns vary the two internal draws using seeds 460000--460007. In the independent-input row, the head sees draws from 470000--470007 while the sampler uses the same stream as in the other rows. Figure~1a shows columns 4--6 for the full, reuse and aligned methods.}

\endgroup
\lead{Checking the weights in Sec.~3.} We replay the three updates on the first eight DDPM seeds above with the original draws. Repeating the recorded $c_{15}$ gives an input RMSE of .02029 at call 16. The arithmetic mean gives .01131, the DiT weights give .00279 and the DDPM weights give $1.21\times10^{-7}$. We pool all squared errors before taking the square root. Table~\ref{tab:targets} replaces the recorded tensors with learned predictions.

\study{Supplementary material / Pixel DDPM}{Path fidelity and comparison with real images}{real}
Paired RGB error measures agreement with a full trajectory. FID~\cite{fid}, KID~\cite{kid}, precision and recall~\cite{pr} compare the generated images with a common set of real test images. We use 2,048-dimensional Inception features and third-nearest-neighbor radii for precision and recall. Each method generates 4,096 images from seeds 831000--835095. We permute the CIFAR-10 test set with seed 7731, reserving the first 1,024 images for an exploratory comparison and the next 4,096 for this evaluation.

\topic{Calibrating the pixel residual by frequency}
To calibrate the residual, we separate the variation predictable from the prefix in each frequency band. Let $P$ stack the latest estimate, its change and the inputs to calls 12 and 13. Let $U$ and $V$ denote the predicted and true residuals relative to $c_{12}$. We apply a two-dimensional discrete cosine transform to each channel and group frequencies $(i,j)$ by rounding $\sqrt{i^2+j^2}/3$. Within each band we fit $U=PB_U+R_U$ and $V=PB_V+R_V$ by regularized regression. We then replace $U$ with $PB_V+R_U A$, where
\[
 A=\arg\min_A\|R_U A-R_V\|_F^2
 \quad\text{subject to}\quad A^\top R_U^\top R_U A=R_V^\top R_V .
\]
The transform whitens the residuals, aligns them by orthogonal Procrustes and rescales them. On development data, we select the full map by edge error subject to a 2\% relative RMSE budget. This frequency calibration applies to the real-image comparison. The H3 head calibrates the channel moments of the clean estimate.

\stbl{real}{Comparison with real CIFAR-10 images.}{Paired RMSE measures 8-bit quantized outputs scaled to $[-1,1]$ against the corresponding full 20-step sample. The other columns use the same 4,096 real images for every method.}
\StartTab
\begin{tabular*}{\linewidth}{@{\extracolsep{\fill}}lrrrrrr@{}}
\toprule
Method & Calls & RMSE & FID & KID $\times10^3$ & Precision & Recall\\
\midrule
Full grid & 20 & 0 & 44.35 & 32.50 & .558 & .467\\
Short grid & 18 & .05561 & 47.17 & 35.69 & .545 & .449\\
Short grid & 17 & .06381 & 51.19 & 39.73 & .535 & .436\\
Feature head & 17 & .04543 & 50.45 & 41.36 & .557 & .455\\
Calibrated feature head & 17 & .04609 & 48.68 & 39.45 & .571 & .470\\
\bottomrule
\end{tabular*}
\EndTab
Relative to the 17-call grid, the feature head reduces paired RGB error by .01839 $[.01743,.01936]$. Calibration reduces KID by 1.91 $[1.52,2.30]$ in table units relative to the feature head. The prespecified KID contrast between the calibrated head and the short grid is $-.28$ $[-1.64,1.08]$. The jackknife pairs deletions of generated seeds across methods and accounts separately for the shared real images. We report FID differences descriptively.

\topic{The reference grid for computing savings}
The original checkpoint uses 1,000 calls starting at index 999 with fixed-large variance. The 20-step grid starts at 950 with fixed-small variance. On the separate 1,024-image set, these schedules give FIDs of 55.51 and 74.40, respectively. The 17-call feature head scores 80.27 on that set. Since FID varies with sample size, we compare methods within each set. All savings attributed to the head start from the 20-call grid.

\clearpage\header{Supplementary material / Pixel DDPM}
\subsection{Performance across call budgets on the same seeds}\label{app:budgets}
We fit a separate two-stage head for each gap length $h\in\{1,2,3\}$ using the 1,536 training and 128 development paths from Appendix~\ref{app:pixel}. All gaps begin after call 12. For a single omission the target is $T_1=c_{13}$ and there are no internal draws. With two omissions, $T_2$ combines $c_{13}$ and $c_{14}$ and the head sees $z_{14}$. For three omissions we use the head in Table~2. We keep the architecture fixed and zero unused noise channels.

\par\smallskip{\centering\includegraphics[width=\linewidth]{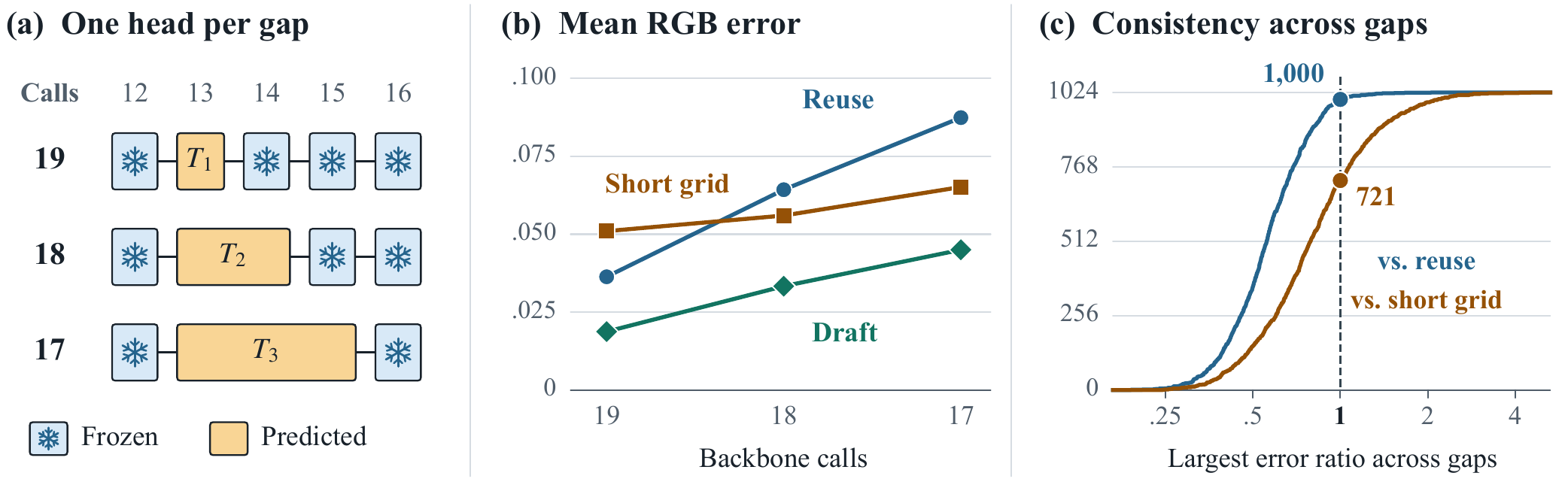}\par}\nobreak\sfig{budget-sweep}{Gap length and paired error on 1,024 common seeds.}{(a) Gold spans the calls represented by each target $T_h$. (b) Final RGB RMSE against the 20-step reference. (c) For each seed we take the largest Draft-to-control RMSE ratio across the three budgets. The curves count seeds below each threshold on a log scale. At a threshold of one, every counted seed favors Draft at all three budgets.}

\stbl{budgets}{Comparisons at equal call counts.}{Path errors use floating-point images in $[-1,1]$. The last columns give the reduction in mean RMSE and the number of seeds on which Draft improves over each row at the same budget. KID is in thousandths. The full sampler gives FID 74.40 and KID 30.83.}
\StartTab
\begin{tabular*}{\linewidth}{@{\extracolsep{\fill}}clrrrrr@{}}
\toprule
Calls & Path & RGB RMSE & FID & KID & Reduction [95\% interval] & Wins\\
\midrule
19 & Reuse & .03634 & 75.73 & 32.52 & $48.43\ [46.97,49.88]$ & 1013\\
 & Short grid & .05098 & 76.30 & 32.24 & $63.24\ [61.30,65.07]$ & 970\\
 & \hi{Draft} & .01874 & 74.75 & 31.59 & --- & ---\\
\midrule
18 & Reuse & .06427 & 80.23 & 37.99 & $48.15\ [47.01,49.29]$ & 1012\\
 & Short grid & .05598 & 77.99 & 34.70 & $40.47\ [38.09,42.73]$ & 859\\
 & \hi{Draft} & .03332 & 76.58 & 33.94 & --- & ---\\
\midrule
17 & Reuse & .08739 & 86.40 & 45.08 & $48.52\ [47.54,49.47]$ & 1015\\
 & Short grid & .06513 & 81.48 & 38.79 & $30.92\ [28.61,33.16]$ & 811\\
 & \hi{Draft} & .04499 & 80.27 & 39.41 & --- & ---\\
\bottomrule
\end{tabular*}
\EndTab
On seeds 611000--612023, Draft improves over reuse at all three budgets for 1,000 seeds, at two for 16 and at one for eight. Against the shorter grid, the corresponding counts are 721, 200 and 77, with 26 seeds favoring the shorter grid throughout. These intersections are descriptive. Intervals use 20,000 paired resamples of the 1,024 seeds (seed 21722). Here we compare mean errors. The midpoint refresh experiment in Sec.~\ref{sec:ddpm} averages relative reductions within branches.

\lead{Distributional metrics.} We use the 1,024 images from the long-chain comparison in Appendix~\ref{app:real}. The real images are the first 1,024 in the test-set permutation, disjoint from the 4,096-image study. FID and KID use quantized images. At 17 calls, the head gives lower FID and the shorter grid gives lower KID. The difference in fidelity to the paired full output is consistent across all three budgets.

\lead{Runtime.} On 16 separate timing seeds, the 20-call CPU run averages 702.9\,ms. Draft takes 674.4, 635.9 and 601.0\,ms at 19, 18 and 17 calls, respectively. Execution order rotates across seeds. Each request starts from noise and includes the head computations. Table~2 uses a separate set of timing seeds.
\study{Supplementary material / DiT}{Training the DiT heads and assigning classes}{ditfit}
We use the public \href{https://huggingface.co/facebook/DiT-XL-2-256/tree/eab87f77abd5aef071a632f08807fbaab0b704d0}{DiT-XL/2 checkpoint at 256 pixels}~\cite{dit} and its frozen VAE. We batch the class label and the null label together and apply classifier-free guidance, $\epsilon_{\rm null}+4(\epsilon_{\rm cond}-\epsilon_{\rm null})$, to all four noise channels. We discard the learned variance channels and apply stochastic DDIM~\cite{ddim} to the $4\times32\times32$ latent.

\topic{Deriving the target from the DDIM schedule}
We select 20 positions from the checkpoint's 1,000-point schedule, starting at 950 and ending at 0 in steps of 50. Let $\alpha_i$ and $\sigma_i$ denote signal and noise amplitudes, with $\alpha_i^2+\sigma_i^2=1$. We use $c_i=(x_i-\sigma_i\epsilon_i)/\alpha_i$ without clipping. In the notation of Eq.~\eqref{eq:update},
\[
 s_i=\eta\frac{\sigma_{i+1}}{\sigma_i}\sqrt{1-\frac{\alpha_i^2}{\alpha_{i+1}^2}},\qquad
 b_i=\frac{\sqrt{\sigma_{i+1}^2-s_i^2}}{\sigma_i},\qquad
 a_i=\alpha_{i+1}-b_i\alpha_i .
\]
At $\eta=.7$, the weights on $c_{13},c_{14},c_{15}$ in $T$ are .20613, .30639 and .48749 after rounding. Setting $\eta=1$ changes the coefficients throughout the trajectory, including the prefix. We keep the head weights and feature transforms fixed in that test.

\stbl{ditsplit}{Disjoint subsets of ImageNet classes.}{We permute the 1,000 labels in PyTorch with seed 121416 and number them from zero. Seeds increase by one within each range. The second branch uses the base seed plus 1,000 for the draws entering calls 14 and 15. In the grid comparison, each seed generates a complete independent stream.}
\StartTab
\begin{tabular*}{\linewidth}{@{\extracolsep{\fill}}lrrrl@{}}
\toprule
Role & Indices & Classes & Initial seed & Paths per class\\
\midrule
Training & 0--255 & 256 & 510000 & One full trajectory\\
Development & 256--287 & 32 & 511000 & One full trajectory\\
Main test, $\eta=.7$ & 288--415 & 128 & 512000 & Two branches\\
Timing, first panel & 416--435 & 20 & 514000 & One timed request per method\\
Transfer, $\eta=1$ & 436--475 & 40 & 520000 & Two branches\\
Recognition & 476--539 & 64 & 530000 & One trajectory per method\\
Grid comparison & 540--667 & 128 & 540000, 541000 & Two complete streams\\
Timing, grid panel & 668--687 & 20 & 542000 & One timed request per method\\
\bottomrule
\end{tabular*}
\EndTab

\topic{Features and fitting procedure}
For each of $c_{12},c_{12}-c_{11},x_{12},z_{13},z_{14},z_{15}$, we fold each $2\times2$ latent patch into channels. This yields 96 channels, which we scale by their training standard deviations. The masked head receives zeros in the final 32 channels. We also collect the conditional outputs of blocks 14 and 27 at call 12. For each block we standardize 1,152 channels and whiten 48 principal components using 8,192 training sites. Concatenating the features gives a $192\times16\times16$ tensor.

A patchwise ridge regression with a constant feature and penalty .001 per site predicts $(T-c_{12})/.3$. A 64-channel CNN predicts the remaining residual. Two blocks on the $16\times16$ grid surround a branch with two blocks at $8\times8$. We use group normalization and SiLU. Training uses batches of 16 for 3,000 AdamW updates, with weight decay .01, gradient clipping at 1 and a cosine learning rate schedule from .001 to .00003.

Every 100 updates we fit a scalar multiplier for the CNN in $[0,1]$ by least squares on the development targets. Both heads select step 200. With the draws, a multiplier of .338 reduces target RMSE from .26702 to .26637. Without the draws, a multiplier of .299 reduces it from .27254 to .27203. Each CNN has 309,968 parameters. Including projection and regression buffers, each head stores 534,433 scalars.

\study{Supplementary material / DiT}{Path alignment and the spread of continuations}{decomp}
\stbl{ditmeans}{Paired errors and spread across continuations.}{For each class we compute mean matched RMSE, half the energy distance $\widehat{\mathcal E}$ and distance between branches (spread). We measure latent errors before VAE decoding and RGB errors on unquantized values clamped to $[0,1]$. The full sampler's RGB spread is .08709 at $\eta=.7$ and .08991 at $\eta=1$.}
\StartTab
\begin{tabular*}{\linewidth}{@{\extracolsep{\fill}}llrrrrrr@{}}
\toprule
 & & &\multicolumn{3}{c}{Decoded RGB}&\multicolumn{2}{c}{Latent}\\
\cmidrule(lr){4-6}\cmidrule(lr){7-8}
Panel & Method & Calls & RMSE & $10^3\widehat{\mathcal E}$ & Spread & RMSE & $10^3\widehat{\mathcal E}$\\
\midrule
DiT $.7$ & \hi{Draft} & 17 & 0.06565 & 10.091 & 0.06835 & 0.20799 & 33.559\\
 & Masked & 17 & 0.06620 & 10.834 & 0.06390 & 0.20966 & 35.946\\
 & Reuse & 17 & 0.06948 & 13.064 & 0.06130 & 0.22391 & 44.772\\
 & Replay & 17 & 0.06626 & 9.696 & 0.07193 & 0.21292 & 34.683\\
 & Refresh & 18 & 0.04726 & 2.858 & 0.08075 & 0.14098 & 9.660\\
\midrule
DiT $1$ & \hi{Draft} & 17 & 0.07363 & 13.603 & 0.06316 & 0.25891 & 41.675\\
 & Masked & 17 & 0.07454 & 14.861 & 0.05875 & 0.26375 & 46.240\\
 & Reuse & 17 & 0.07930 & 18.660 & 0.05742 & 0.28316 & 59.222\\
 & Replay & 17 & 0.07742 & 15.351 & 0.06727 & 0.27613 & 48.840\\
 & Refresh & 18 & 0.05711 & 4.419 & 0.08188 & 0.19408 & 12.785\\
\bottomrule
\end{tabular*}
\EndTab
The masked control retrains both the regression and the CNN. Reuse holds $c_{12}$ through position 15. Refresh evaluates the denoiser at call 14 and uses the resulting estimate again at 15. Replay uses the provisional $c_{16}$ for the midpoint correction in Appendix~\ref{app:replay}. Each method completes the remaining calls from its own state.

\topic{Decomposing the gain on each prefix}
Let $P$ denote mean distance to the full sampler with matched draws and $Q$ the corresponding distance with draws paired across branches. Write $N$ and $S$ for the spreads of the full sampler and the method under study, respectively. Then $\widehat{\mathcal E}=Q-(N+S)/2$, and $G=Q-P$ measures the effect of matching draws. For a control $b$ and Draft $d$, the absolute error reduction is
\[
 P_b-P_d=(\widehat{\mathcal E}_b-\widehat{\mathcal E}_d)+\tfrac12(S_b-S_d)+(G_d-G_b).
\]
The spread of the full sampler cancels. The first term compares conditional distributions. The last captures how well each method pairs its outputs with the draws. The two quantities can vary independently.

\stbl{parts}{Components of the paired RGB error reduction.}{Each entry is in thousandths of the corresponding RGB units. The first three terms sum to the matched reduction before rounding. The last column gives $Q_b-Q_d$. The DDPM row uses the 1,792-prefix replication. The DiT results use 128 and 40 classes.}
\StartTab
\begin{tabular*}{\linewidth}{@{\extracolsep{\fill}}llrrrrr@{}}
\toprule
Panel & Control & Energy & Spread & Alignment & Matched & Crossed\\
\midrule
Pixel & Refresh & $+0.424$ & $-4.182$ & $+5.951$ & $+2.193$ & $-3.758$\\
\midrule
DiT $.7$ & Masked & $+0.744$ & $-2.223$ & $+2.026$ & $+0.546$ & $-1.480$\\
 & Reuse & $+2.973$ & $-3.527$ & $+4.383$ & $+3.829$ & $-0.553$\\
 & Replay & $-0.395$ & $+1.790$ & $-0.783$ & $+0.612$ & $+1.395$\\
 & Refresh & $-7.232$ & $+6.200$ & $-17.355$ & $-18.387$ & $-1.032$\\
\midrule
DiT $1$ & Masked & $+1.259$ & $-2.201$ & $+1.846$ & $+0.904$ & $-0.943$\\
 & Reuse & $+5.058$ & $-2.870$ & $+3.480$ & $+5.668$ & $+2.188$\\
 & Replay & $+1.748$ & $+2.056$ & $-0.016$ & $+3.788$ & $+3.804$\\
 & Refresh & $-9.184$ & $+9.360$ & $-16.696$ & $-16.520$ & $+0.176$\\
\bottomrule
\end{tabular*}
\EndTab

On the pixel DDPM, better alignment contributes 5.951 units relative to midpoint refresh. This offsets the effect of greater spread and leaves a net reduction of 2.193 units. Pairing each output with the other reference branch reverses the ordering. The energy comparison accounts for both cross-branch distances and spread.

For DiT at $\eta=.7$, Draft reduces the mean paired RGB RMSE by .000612 relative to replay. The relative reduction in Table~4 is $-.20\%$. The two measures weight branches differently. Normalizing each difference by its control error gives greater weight to branches with small control errors.

\study{Supplementary material / DiT}{DiT at a fixed budget on different time grids}{grid}
We start each method from the same initial latent and measure agreement with the stochastic 20-step reference. We compute cosine distance between pooled 2,048-dimensional ResNet-50 features and record whether the requested class appears in the top one or five predictions. Both tests use the torchvision ImageNet-1K V1 weights. We resize the shorter side to 256, take a 224-pixel center crop and apply the classifier's standard normalization.

\stbl{ditgrid}{A fixed predictor on 128 additional classes.}{We average the two seeds within each class, then average across classes. Distance and PSNR use the corresponding 20-call image as the reference. PSNR uses a peak value of one. Timings use 20 separate classes. Overlap denotes the Gaussian coupling described below.}
\StartTab
\begin{tabular*}{\linewidth}{@{\extracolsep{\fill}}lrrrrrr@{}}
\toprule
Method & Calls & Distance $\downarrow$ & PSNR (dB) & Top-1 (\%) & Top-5 (\%) & Time (s)\\
\midrule
Full DDIM & 20 & .00000 & --- & 98.05 & 99.61 & 6.040\\
Short DDIM & 17 & .06716 & 17.00 & 96.88 & 99.61 & 5.209\\
Short DDIM & 18 & .05388 & 18.38 & 96.09 & 100.00 & 5.431\\
Overlap DDIM & 17 & .06711 & 17.17 & 94.92 & 100.00 & ---\\
DPM-Solver++ & 17 & .13729 & 10.34 & 96.88 & 100.00 & 5.178\\
\midrule
Reuse & 17 & .03036 & 23.98 & 97.27 & 99.61 & 5.162\\
Midpoint replay & 17 & .02539 & 24.50 & 97.66 & 99.61 & 5.188\\
\hi{Draft} & 17 & .02779 & 24.49 & 98.05 & 99.61 & 5.149\\
\bottomrule
\end{tabular*}
\EndTab
\lead{Timing.} We use an Apple M1 Pro GPU with the PyTorch MPS backend. The transformer runs in half precision, the VAE and sampler in single precision. We synchronize each single-image run and include random draws, feature extraction and decoding. We exclude model loading, file I/O and classification. A CPU experiment was active when the grid runs started. We compare latency within each timing panel.

\par\smallskip{\centering\includegraphics[width=\linewidth]{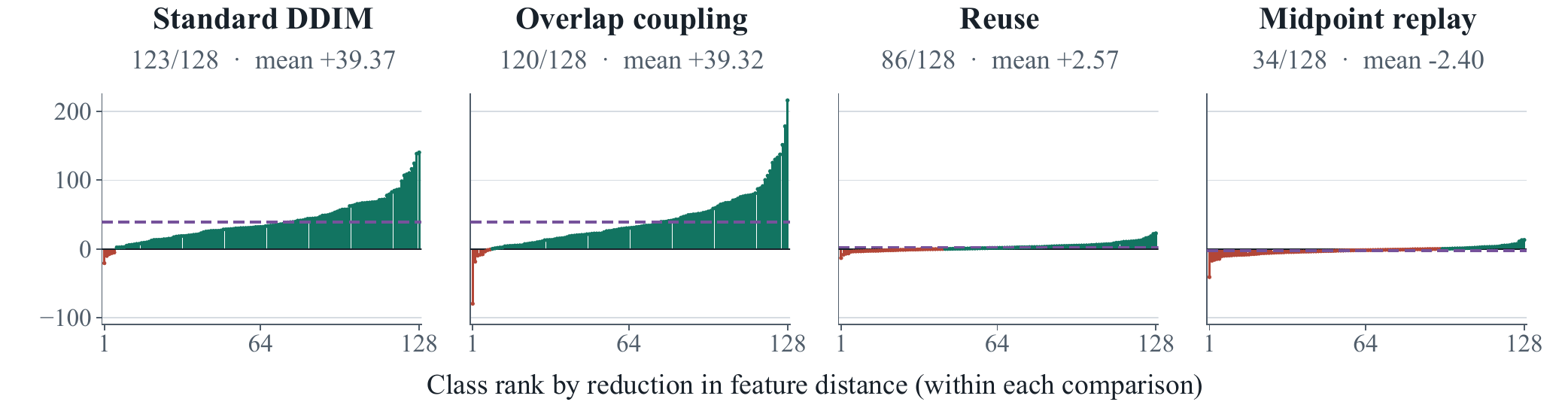}\par}\nobreak\sfig{dit-gain}{Reductions in feature distance, in thousandths.}{Each panel sorts the same 128 classes by gain relative to its control. Positive values favor Draft. Counts give the number of classes on which Draft is closer to the full image. Dashed lines show means. All four controls use 17 calls.}

\lead{Solver choice.} Short DDIM uses the scheduler's own 17- or 18-step grid and draws noise in order. The second-order multistep DPM-Solver++ baseline~\cite{dpmpp} uses its default linearly spaced grid and is deterministic given the initial latent. Feature distance measures agreement with one stochastic path. Class recognition measures whether the generated image depicts the requested class.

\lead{Noise coupling.} For intervals $I_i$ on the shorter grid and $J_j$ on the full grid, let $C$ contain the inner products of the normalized interval indicators,
\[
 C_{ij}=\frac{|I_i\cap J_j|}{\sqrt{|I_i|\,|J_j|}},\qquad
 z_{\rm short}=Cz_{\rm full}+(I-CC^\top)^{1/2}\epsilon,
\]
where $\epsilon$ is an independent standard Gaussian. The indicators within each grid are orthonormal, so $CC^\top\preceq I$ and the shorter grid's increments have identity covariance. Draft reduces feature distance by .03932 $[.03264,.04644]$ under this coupling and .03937 $[.03422,.04469]$ under the usual ordering.

\lead{Original grid.} Draft reduces distance by .00257 $[.00165,.00354]$ relative to reuse. Midpoint replay gives the smallest distance at 17 calls, .02539. Draft and replay differ by less than .01\,dB in mean PSNR. Draft's top-1 accuracy is $+1.17$ percentage points $[-1.17,3.52]$ above standard 17-step DDIM. Intervals use 20,000 paired resamples of classes.

\clearpage\header{Supplementary material / DiT}
\subsection{Corrections at the first call after the gap}\label{app:replaydev}
The denoiser output at call 16 contains information about the skipped interval. We compare two ways of using it without exceeding 17 calls. The test covers 32 development classes with one stream per class, guidance scale 4 and $\eta=.7$.

\par\smallskip{\centering\includegraphics[width=\linewidth]{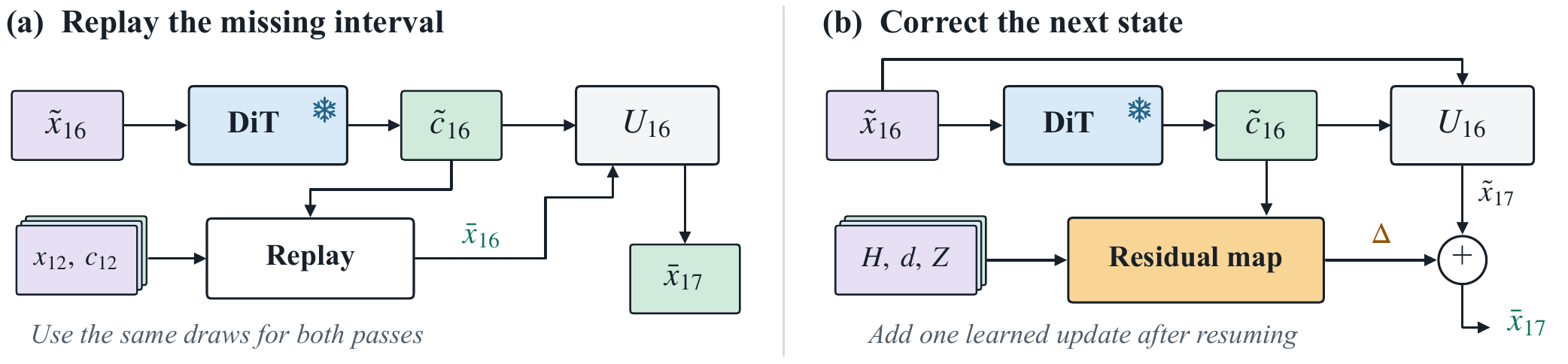}\par}\nobreak\sfig{corrections}{Two uses of the same denoiser output.}{Tildes denote quantities on the proposed path. (a) Replay changes the input to update $U_{16}$ while keeping its clean prediction fixed. (b) A second linear map corrects the output of $U_{16}$. Both methods finish with calls 17--20.}

\lead{Replaying the gap.} In clean coordinates we reach $\tilde x_{16}$ by reusing $c_{12}$ or by applying Draft. We evaluate $\tilde c_{16}$ once and replay updates 12--15 with the midpoint weights in Appendix~\ref{app:replay}. In noise coordinates, we hold $\epsilon_{12}$ fixed to reach position 16 and then interpolate between $\epsilon_{12}$ and $\tilde\epsilon_{16}$. Each replayed update recomputes $c_i=(x_i-\sigma_i\epsilon_i)/\alpha_i$ at the revised state. Thus replay in noise coordinates also changes the clean estimate. None of the 32 corrections in noise coordinates falls within the acceptance threshold of 10\% of $\|\tilde x_{16}\|_1$.

\lead{Correcting the next state.} On 256 training classes we fit a predictor for $x_{17}-\tilde x_{17}$. The scalar predictor learns one shared coefficient for each of nine features,
\[
 d,\quad \tilde c_{16}-c_{12},\quad c_{12}-c_{11},\quad c_{12},\quad x_{12},\quad z_{13},\quad z_{14},\quad z_{15},\quad z_{16}.
\]
Here $d=\widehat T-c_{12}$ for Draft and zero on the separately fitted reuse path. A local map mixes channels and adds differences from the $3\times3$ neighborhood mean. A guided variant also uses the difference between conditional and null clean predictions in the same batch. The diagonal penalties are $10^{-4}$ for the shared coefficients and $.002$ for the local fits.

\stbl{replaystudy}{Corrections on the development classes at 17 calls.}{Both errors use the same 20-call reference. Feature distance is one minus the cosine similarity of ResNet-50 features. Highlighting marks the lowest mean in each column.}
\StartTab
\begin{tabular*}{\linewidth}{@{\extracolsep{\fill}}llrr@{}}
\toprule
Proposal & Correction & RGB RMSE $\downarrow$ & Feature distance $\downarrow$\\
\midrule
Draft & No correction & .06666 & .02389\\
Reuse & Clean replay & .06612 & \hi{.02064}\\
Draft & Clean replay & .06505 & .02105\\
\midrule
Noise reuse & No correction & .13761 & .13885\\
Noise reuse & Noise replay & .13876 & .13474\\
Noise reuse & Guarded noise replay & .13761 & .13885\\
\midrule
Reuse & Nine scalars & .06515 & .02071\\
Draft & Nine scalars & .06456 & .02155\\
Reuse & Guided local map & .06441 & .02091\\
Draft & Guided local map & .06422 & .02172\\
Draft & Local map & \hi{.06420} & .02176\\
\bottomrule
\end{tabular*}
\EndTab
Adding the nine coefficients to Draft reduces mean RGB error by .00210 and feature distance by .00233. The local map minimizes RGB error, while replay in clean coordinates from the reuse path gives the closest feature match. Our selection rule required a second map to improve both measures over both clean replay and corrected reuse. We therefore evaluate the original Draft and clean replay separately on held-out classes.\space{}

\study{Supplementary material / DiT}{The first eight seeds of the grid comparison}{ditgallery}
\par\smallskip{\centering\includegraphics[width=\linewidth]{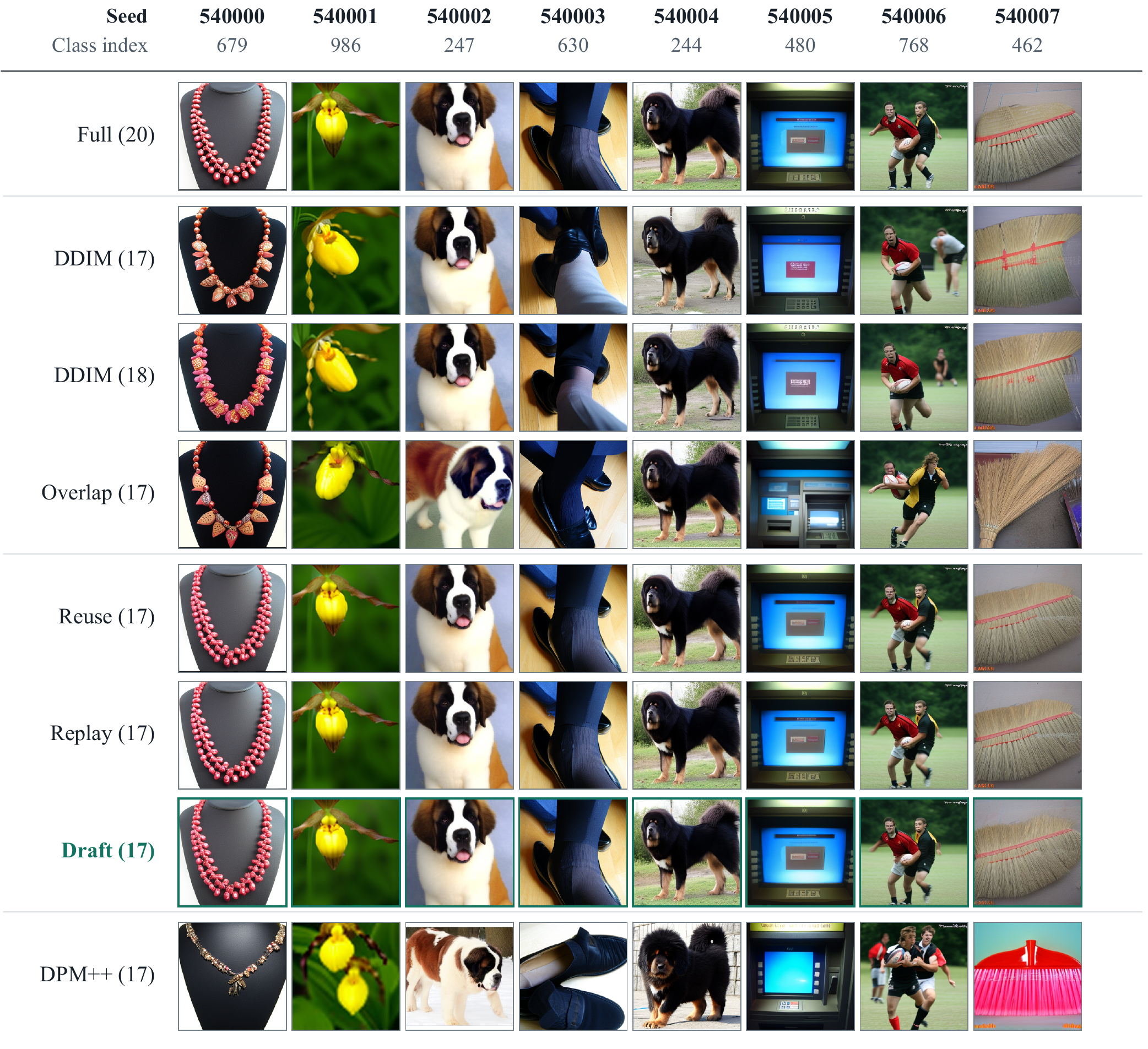}\par}\nobreak\sfig{dit-grid}{Decoded images in seed order.}{Each column holds the class and initial latent fixed. The first row shows the stochastic 20-step reference. Rows 2--4 change the grid. Rows 5--7 retain all 20 updates and replace three denoiser calls. The final row uses deterministic DPM-Solver++. We show the original 256-pixel RGB outputs.}

In the first two columns, the necklace changes shape and the flower changes orientation. A classifier may still recognize the requested class in either case. The three methods that retain the original grid give similar compositions in these examples. The quantitative comparison covers all 256 requests.

\stbl{classcheck}{Label agreement on 64 additional classes.}{Each class contributes one trajectory at $\eta=.7$ on the original grid. The first two rows count correct labels. The last gives mean cosine distance to the 20-call image. These classes are disjoint from those in the grid comparison.}
\StartTab
\begin{tabular*}{\linewidth}{@{\extracolsep{\fill}}lrrrrrr@{}}
\toprule
Measure & Full (20) & Draft (17) & Masked (17) & Reuse (17) & Replay (17) & Refresh (18)\\
\midrule
Top-1 & 61 & 59 & 59 & 62 & 61 & 60\\
Top-5 & 63 & 63 & 63 & 63 & 63 & 63\\
Distance & .00000 & .02694 & .02718 & .02746 & .02450 & .01467\\
\bottomrule
\end{tabular*}
\EndTab
\study{Supplementary material / Video}{Fitting and calibrating 2,304 coefficients}{matrix}
After call 4, H3 uses $z_5$ to form $x_5$. We can also draw $z_6$ before running the backbone again. Once we fix the random draws, the two missing calls affect the video input to call 7 through a single clean estimate, $c_6$. We train a linear map to predict that estimate.
\par\smallskip{\centering\includegraphics[width=\linewidth]{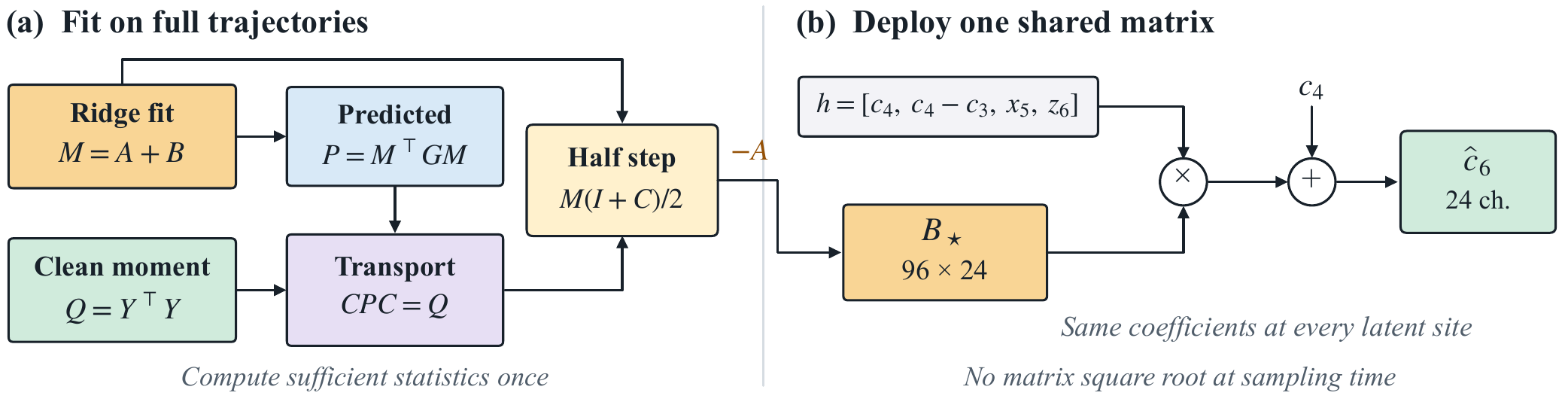}\par}\nobreak\sfig{channel-map}{Fitting the head and applying it at inference.}{We factorize the moment matrices once during training. At inference, each video site uses the same $96\times24$ matrix. A skip connection adds the last available clean estimate.}

\topic{Sufficient statistics from 32 trajectories}
Each 362-frame training video has 24 latent channels on a $107\times48\times84$ grid. We cache every fourth spatial column, exclude the first time slice and take every eighth site from the flattened $106\times48\times21$ grid. This leaves 13,356 sites per trajectory, or 427,392 rows for a single regression. We use scenes as the sampling units for evaluation.

To recover the training inputs, we regenerate Gaussian draws from each seed, alternating video and audio in sampler order. At video time $t=1/2$ the noise amplitude is $6/7$. On the cached sites, $(7x_5-c_4)/6$ agrees with the regenerated $z_5$ to within .015 RMS. The next video draw supplies $z_6$.

For each trajectory let $U=Y-XA$, where $A$ selects $c_4$ from the 96 inputs. We accumulate the $120\times120$ matrix $J=\sum [X,U]^\top[X,U]$ in double precision. The upper left block gives $G$ and the upper right block gives $\sum X^\top U$. Since $Y=XA+U$, the target moment is
\[
 Q=\begin{bmatrix} A \\ I \end{bmatrix}^{\!\top}
 J\begin{bmatrix} A \\ I\end{bmatrix}.
\]
This expression retains the cross terms between $c_4$ and its target residual. All moments are uncentered. Dividing by the sample count would leave both the regression and the calibration unchanged.

\topic{Midpoint calibration as a least-squares solution}
Let $F=XM$ denote the ridge predictions. Of all matrices with the target second moment, $L_\star=FC$ is closest to $F$ in Frobenius norm. To prove this, assume $P=F^\top F$ and $Q$ are positive definite. The symmetric map $C$ in Eq.~\eqref{eq:cal} is then invertible and satisfies $CPC=Q$, so $L_\star^\top L_\star=Q$. For any $L$ with $L^\top L=Q$,
\[
 \|L-F\|_F^2-\|L_\star-F\|_F^2
 =\|(L-L_\star)C^{-1/2}\|_F^2\ge0 .
\]
Expanding the right side and substituting $L_\star C^{-1}=F$ gives the identity. We now give equal weight to staying close to the ridge predictions and to approaching the set of predictions with the target moment,
\[
 \min_{V,L:\,L^\top L=Q}\ \|V-F\|_F^2+\|V-L\|_F^2 .
\]
For fixed $L$, the minimizer $V=(F+L)/2$ gives an objective of $\|L-F\|_F^2/2$. Taking $L=L_\star$ yields $V=XM(I+C)/2$, the midpoint we selected on the development scenes.

\lead{Numerical check.} We symmetrize the moment matrices, floor eigenvalues at $10^{-10}$ and subtract $A$ from $M(I+C)/2$ to obtain the residual map. An independent fit by singular value decomposition on the 427,392 training rows reproduces all 2,304 coefficients to within $1.1\times10^{-8}$.

\clearpage\header{Supplementary material / Video}
\subsection{How much information does the next draw supply?}\label{app:oracle}
Write $H=[c_4,\Delta c_4,x_5]$, $\Delta c_4=c_4-c_3$ and $R=c_6-c_4$. We train the shared heads on the same 32 trajectories. Two oracles also see $c_6$ on the trajectory they score. One fits a separate slope $R_j\approx\beta_j\Delta c_{4,j}$ per channel. The other minimizes $\|R-HB-\vec{1}\,b^\top\|_F^2$ over $B,b$ on that trajectory, giving the best sitewise affine fit to the 72 features in $H$.
\stbl{oracles}{Predicting the clean video estimate at call 6.}{We compute RMSE and relative moment error $\|\widehat Y^\top\widehat Y-Y^\top Y\|_F/\|Y^\top Y\|_F$ over $107\times48\times21$ cached sites per trajectory and average each error over the trajectories in each set.}
\StartTab
\begin{tabular*}{\linewidth}{@{\extracolsep{\fill}}llrrrr@{}}
\toprule
&&\multicolumn{2}{c}{Target RMSE}&\multicolumn{2}{c}{Moment error}\\
\cmidrule(lr){3-4}\cmidrule(lr){5-6}
Predictor & Inputs & 16 scenes & 48 scenes & 16 scenes & 48 scenes\\
\midrule
Reuse & $c_4$ & .21134 & .20452 & --- & ---\\
\midrule
Channel slope oracle & $c_4,\Delta c_4$ & .20876 & .20234 & --- & ---\\
Affine oracle & $H$ and intercept & .20269 & .19714 & --- & ---\\
\midrule
Ridge & $c_4,\Delta c_4$ & .20648 & .20025 & --- & ---\\
Ridge & $H$ & .20640 & .20017 & --- & ---\\
Half calibration & $H$ & .20799 & .20150 & --- & ---\\
\midrule
Ridge & $H,z_6$ & .20167 & .19545 & .0364 & .0370\\
\hi{Half calibration (Draft)} & $H,z_6$ & .20306 & .19657 & .0336 & .0325\\
Full calibration & $H,z_6$ & .20617 & .19960 & .0381 & .0354\\
\midrule
Independent draw & $H,z_6'$ & .21313 & .20674 & --- & ---\\
\bottomrule
\end{tabular*}
\EndTab

\lead{Replacing the draw at fixed weights.} Partition $B_\star=[B_H^\top,B_z^\top]^\top$. We fix the target and replace the input $z_6$ with independent Gaussian noise $Z'$. For $n$ sites, the conditional mean squared error is
\[
 \frac{\E_{Z'}\|R-HB_H-Z'B_z\|_F^2}{24n}
 =\frac{\|R-HB_H\|_F^2}{24n}+\frac{\|B_z\|_F^2}{24}.
\]
We take the square root separately for each trajectory. The 16-scene set uses seeds 712001--712016. All 48 scenes in the second set share a seed. We resample scenes within each set (20,000 draws, seed 26121526).
\par\smallskip{\centering\includegraphics[width=\linewidth]{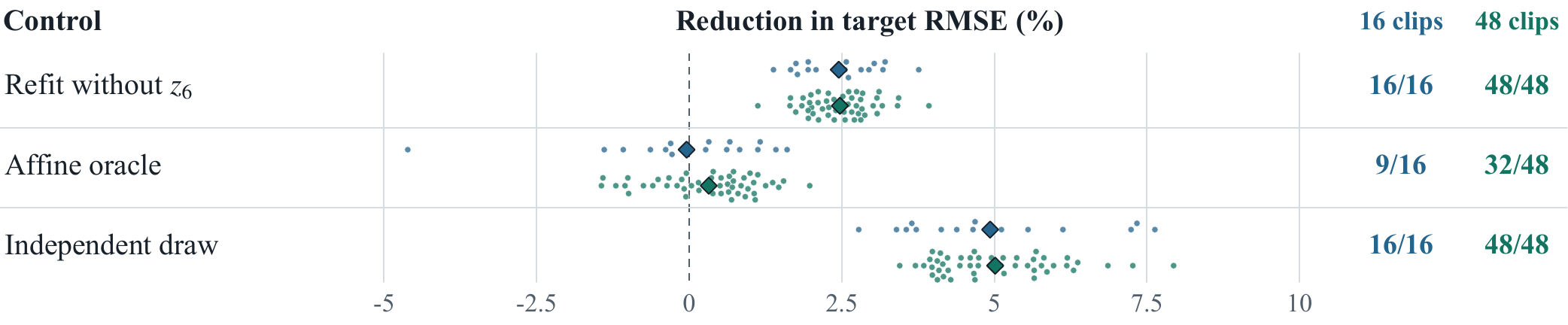}\par}\nobreak\sfig{latent-gains}{Reduction in target RMSE with access to the scheduled draw.}{Each dot shows $100(1-\mathrm{RMSE}_{\rm Draft}/\mathrm{RMSE}_{\rm control})$ for one trajectory. Diamonds mark means. Counts indicate how often Draft has lower RMSE.}

In the 16- and 48-scene sets, including $z_6$ in the refitted head with midpoint calibration reduces RMSE by .00493 $[.00448,.00538]$ and .00493 $[.00465,.00520]$, respectively. Replacing $z_6$ with independent noise at fixed weights raises RMSE by .01007 $[.00935,.01077]$ and .01017 $[.00986,.01048]$.

With $z_6$, the shared ridge fit achieves lower RMSE than the per-trajectory affine oracle on 13/16 and 43/48 scenes. Midpoint calibration reduces mean moment error from .0364 to .0336 and from .0370 to .0325, increasing RMSE by .00139 and .00113. Appendix~\ref{app:dev} measures the effect on decoded frames.

\lead{Resampling and removing a draw.} Fix $H$ at one video site. Since $\sigma_v(1/4)=2/3$, the input to call 7 is $x_7=(c_4+HB_H+z_6B_z)/3+2z_7/3$. Redrawing $z_6$ preserves this conditional law. Now let $x_7^{\,g}=g(H)/3+2z_7/3$ for any deterministic refit $g$ using only the prefix. Independence of the standard Gaussian draws $z_6$ and $z_7$ gives
\[
 \operatorname{Cov}(x_7\mid H)-\operatorname{Cov}(x_7^{\,g}\mid H)
 =\left(\tfrac49 I+\tfrac19 B_z^\top B_z\right)-\tfrac49 I
 =\tfrac19 B_z^\top B_z .
\]
If $B_z\ne0$, no such refit can match the conditional covariance under this update. Appendix~\ref{app:dev} tests the uncalibrated joint predictor on decoded frames.

\study{Supplementary material / Video}{Calibration and context on the development scenes}{dev}
We use two seeds per development scene, $915001+i$ and $915101+i$ for $i=0,\ldots,15$. We average the two paired differences within each scene, then resample the 16 scenes with replacement 20,000 times. We fix the design choices made here before testing on the 32 new scenes in Appendix~\ref{app:protocol}.

\stbl{dev}{Spatial and temporal context versus calibration.}{All four fits use the same call positions, audio rule and random draws. The last two add differences from four neighbors. Intervals compare Draft with the listed fit (bootstrap seed 26121504). PQ denotes audio production quality after RMS matching.}
\StartTab
\begin{tabular*}{\linewidth}{@{\extracolsep{\fill}}llrrrl@{}}
\toprule
Context & Calibration & Weights & MUSIQ & PQ & Draft minus row, MUSIQ\\
\midrule
Site & None & 2,304 & 66.528 & 6.974 & $+0.140\ [0.095,0.190]$\\
\hi{Site} & \hi{Half} & \hi{2,304} & \hi{66.668} & 6.968 & ---\\
Neighbors & None & 11,520 & 66.533 & 6.959 & $+0.136$\\
Neighbors & Half & 11,520 & 66.670 & 6.968 & $-0.002\ [-0.039,0.038]$\\
\bottomrule
\end{tabular*}
\EndTab
Calibration raises mean MUSIQ by .140 points with a single site and .137 with neighbors. The larger calibrated head uses five times as many coefficients for a difference of .002 points. We therefore use the single-site head. For the larger fit we append differences from adjacent rows and latent frames, replicating the endpoints. We omit horizontal differences because the cache subsamples that axis.

With both audio times fixed at $5/12$ and $5/24$, matched reuse scores 66.278. Ridge regression improves on reuse by .250 $[.157,.363]$. Calibration brings the total gain to .391 $[.275,.536]$, with a positive mean difference on all 16 scenes.

\topic{Choosing the best pair of calls to omit under reuse}
\stbl{positions}{All six pairs of omitted calls among positions 4 through 7.}{Each reuse schedule holds the most recent clean estimate in each stream and preserves the original times. Draft uses its fixed video and audio rules. Intervals cover the six comparisons simultaneously. Wins count positive scene means.}
\StartTab
\begin{tabular*}{\linewidth}{@{\extracolsep{\fill}}lrrrr@{}}
\toprule
Omitted calls & Reuse MUSIQ & Draft minus reuse & Simultaneous 95\% interval & Wins\\
\midrule
4, 5 & 66.314 & +0.355 & $[0.022,0.688]$ & 11/16\\
4, 6 & 66.125 & +0.543 & $[0.210,0.876]$ & 14/16\\
4, 7 & 66.112 & +0.557 & $[0.223,0.890]$ & 14/16\\
5, 6 & 66.280 & +0.388 & $[0.055,0.721]$ & 16/16\\
5, 7 & 66.166 & +0.502 & $[0.169,0.836]$ & 14/16\\
6, 7 & 65.875 & +0.793 & $[0.460,1.127]$ & 15/16\\
\bottomrule
\end{tabular*}
\EndTab
In each paired bootstrap draw (seed 26121424), we center the six mean differences at their observed values and take the largest absolute deviation. Its 95th percentile gives a common half-width of .333. On the 32 new scenes we evaluate both the schedule with the highest development mean, omitting $(4,5)$, and the original choice, $(5,6)$.

\topic{Isolating the effect of the draw at call 6}
For the uncalibrated joint predictor, we refit the video matrix using $[c_4,c_4-c_3,x_5]$. We hold the audio predictor, call positions and sampler draws fixed. Including $z_6$ improves luma PSNR on all 16 scenes, by .0246 dB $[.0225,.0267]$ on average. The paired MUSIQ difference is $+.009$ $[-.019,.037]$ (seed 26121420). This comparison isolates $z_6$ in the joint predictor. Table~5 compares the entire calibrated video head with matched reuse.
\clearpage\header{Supplementary material / Video}
\subsection{Separating sampler effects from changes in the test set}\label{app:history}
Draft and the joint predictor differ in both the video fit and the audio update. To compare them on identical inputs, we run Draft on the 32 conditions originally used to evaluate the joint predictor. We keep this historical comparison separate from the test on new scenes.

The first 16 historical scenes share seed 91211. The other 16 use seeds 712001--712016. For each scene we keep the first frame, text representation and random stream fixed. Draft starts from the stored outputs of calls 1--4 and completes the trajectory using the frozen video matrix and the audio times in Sec.~\ref{sec:video}. The timing runs in Appendix~\ref{app:clock} start from noise.

\lead{Fitting a predictor to a single clip.} A six-call control uses the two transitions ending at calls 3 and 4 to fit a separate regression for each channel in each modality. For transition $i\to i+1$ the target is $c_{i+1}-c_i$ and the features are $c_i$, $c_i-c_{i-1}$, $x_{i+1}$ and a constant. We use up to 8,192 sites per channel. For each diagonal entry $g$ in the four-dimensional normal equations we add $.001\max(g,1)$. The fitted predictor recursively estimates the outputs of calls 5 and 6 without a separate training set. A seven-call control omits call 5 and reuses the last clean estimates.

\stbl{historical}{Performance on the 32 historical scenes.}{The frame difference is Draft minus the listed method in MUSIQ. Wins count scenes in which Draft scores higher. We report PQ before and after RMS matching. Dashes in the matched column indicate unavailable scores.}
\StartTab
\begin{tabular*}{\linewidth}{@{\extracolsep{\fill}}lcrrrrc@{}}
\toprule
Method & Calls & MUSIQ & PQ, RMS & PQ, raw & Frame difference [95\%] & Wins\\
\midrule
Full grid & 8 & 68.600 & 6.964 & 7.041 & $-.502\ [-.728,-.291]$ & 5/32\\
Reuse, one omission & 7 & 68.230 & --- & 6.908 & $-.132\ [-.268,.005]$ & 9/32\\
\midrule
Uniform six & 6 & 67.135 & 6.891 & 6.974 & $+.963\ [.319,1.622]$ & 21/32\\
Per-clip regression & 6 & 66.884 & --- & 6.572 & $+1.215\ [.588,1.902]$ & 26/32\\
Reuse, original times & 6 & 67.800 & --- & 6.779 & $+.298\ [.199,.397]$ & 27/32\\
Joint predictor & 6 & 68.011 & 6.627 & 6.796 & $+.087\ [.027,.148]$ & 23/32\\
\midrule
\hi{Draft} & 6 & 68.098 & 6.676 & 6.804 & --- & ---\\
\bottomrule
\end{tabular*}
\EndTab

The joint predictor scores .633 and .545 MUSIQ points below eight calls in the two groups, reproducing both original estimates to within .001. The pooled difference is $-.589$. We resample 16 scenes independently within each group and give the two groups equal weight in each of 20,000 draws (seed 619210).
\par\smallskip{\centering\includegraphics[width=\linewidth]{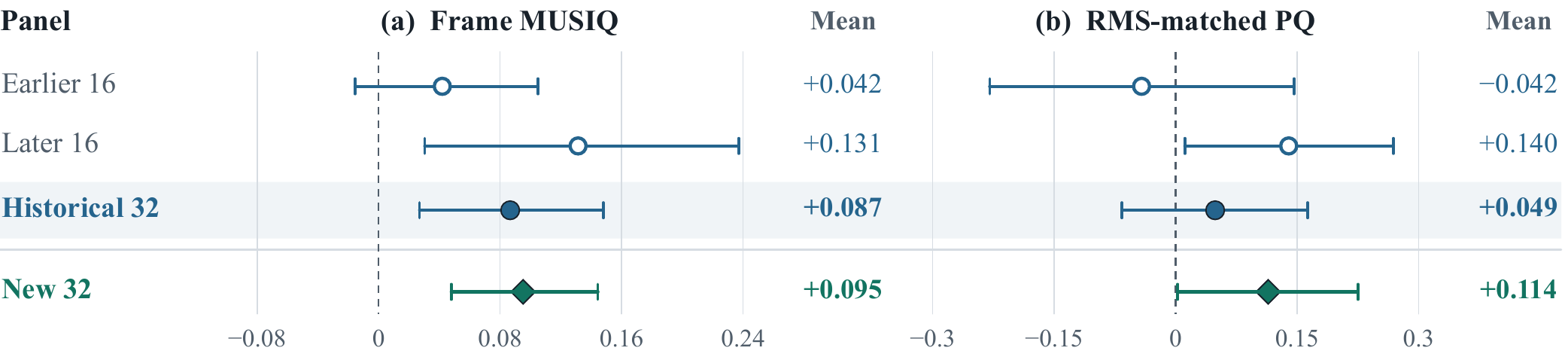}\par}\nobreak\sfig{history-by-panel}{Draft and the joint predictor on matched conditions.}{Open circles show the two historical groups separately. The filled circle gives their equally weighted mean. Diamonds give the estimates for the 32 new scenes (Table~5). Bars denote paired 95\% intervals.}
Draft improves on the joint predictor by .087 MUSIQ points on the historical scenes and .095 on the new scenes. Resampling the two sets independently gives a difference in gains of $+.008$ $[-.067,.085]$. On historical scenes the corresponding changes in PQ are $+.049$ $[-.066,.163]$ at matched RMS and $+.009$ $[-.115,.127]$ at the original level.

The gap to eight calls is more sensitive to the choice of scenes. Switching from the joint predictor to Draft on the historical inputs narrows the gap from .589 to .502. Keeping Draft fixed and switching to the new scenes and seeds narrows it by a further .285 points, to .217. The within-set comparison isolates the contribution of the sampler.
\study{Supplementary material / Video}{Scene selection and controls for the H3 test}{protocol}
Before selecting the 32 test scenes we fixed the six call positions, the $96\times24$ video matrix, the midpoint calibration and the audio update. We used the same configuration throughout the test.

\topic{Selecting 32 new scenes}
We start from conditions for 362-frame videos. We remove training and reserved examples and exclude 116 previously used conditions, including the 16 development scenes. We check source identifiers, first-frame tensors, masked prompt representations and condition identities. We order the candidates using seed 26121511 and retain the first 32 that pass all checks.

We screen for near duplicates before generation. For captions with at least ten tokens of visual description, we reject a candidate if its token 5-grams have a Jaccard similarity above .35 to those of a previous caption. We also reject first-frame latents with a cosine similarity above .95 to any previous or already selected frame, computed after flattening.

Scene $i$ receives seed $917001+i$, starting at $i=0$. The first and last 16 scenes form disjoint groups. All eight methods use the same first frame, text and seed for each scene. We share computation only for identical prefixes. Generation logs record the condition, method, seed and call count. The analysis requires all $32\times8$ outputs.
\par\smallskip{\centering\includegraphics[width=\linewidth]{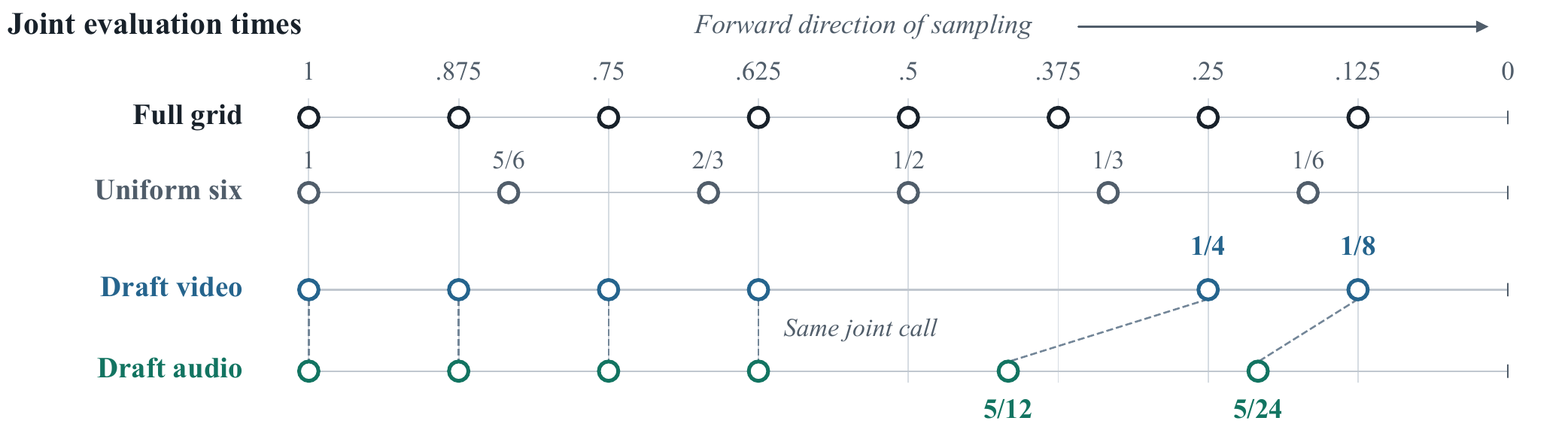}\par}\nobreak\sfig{joint-times}{Video and audio times at each backbone call.}{Circles mark evaluations on the unshifted time axis. Dashed lines connect the two times passed to the same call. Video keeps the original times. The three audio intervals from the end of the prefix to the clean endpoint at zero each span $5/24$.}

\topic{Controlling the video and audio updates}
\stbl{controls}{Eight samplers and their time grids.}{Call numbers refer to the full grid. ``Original'' uses the same times for both streams. ``Split'' uses the two later audio times shown above. Uniform six uses its own grid and consumes noise draws in sequence.}
\StartTab
\begin{tabular*}{\linewidth}{@{\extracolsep{\fill}}lllp{.29\linewidth}@{}}
\toprule
Sampler & Video calls & Video update & Audio update and times\\
\midrule
Full & 1--8 & Full network & Full network, original\\
Uniform six & Six equal intervals & Full network & Full network, uniform\\
Selected reuse & 1--3, 6--8 & Hold $c_3$ & Hold $c_3$, original\\
Original reuse & 1--4, 7, 8 & Hold $c_4$ & Hold $c_4$, original\\
Joint predictor & 1--4, 7, 8 & Ridge & Mid-channel fit, original\\
Matched reuse & 1--4, 7, 8 & Hold $c_4$ & Hold $c_4$, split\\
Ridge & 1--4, 7, 8 & Ridge & Hold $c_4$, split\\
\hi{Draft} & 1--4, 7, 8 & Calibrated ridge & Hold $c_4$, split\\
\bottomrule
\end{tabular*}
\EndTab
Matched reuse, ridge and Draft differ only in the video input to the first resumed call. Because the backbone processes both streams jointly, that input can also affect the final soundtrack. The joint predictor corrects the mid channel of the audio and preserves the side channel. Uniform six changes both the time grid and the assignment of noise draws to states.

\study{Supplementary material / Video}{Paired comparisons and sensitivity to individual scenes}{paired}
\stbl{sequence}{Ordered comparisons on the 32 new scenes.}{Each difference is Draft minus the listed control. We proceed to the next comparison if the lower bound of the two-sided interval exceeds zero. We compute percentile intervals from 20,000 bootstrap samples of 32 whole scenes drawn with replacement (NumPy default generator, seed 26121512).}
\StartTab
\begin{tabular*}{\linewidth}{@{\extracolsep{\fill}}cllrrr@{}}
\toprule
Order & Control & Outcome & Difference & 95\% interval & Wins\\
\midrule
1 & Matched reuse & MUSIQ & $+0.317$ & $[0.225,0.420]$ & 28/32\\
2 & Uniform six & MUSIQ & $+1.202$ & $[0.717,1.696]$ & 26/32\\
3 & Joint predictor & RMS-matched PQ & $+0.114$ & $[0.003,0.225]$ & 22/32\\
4 & Ridge & MUSIQ & $+0.101$ & $[0.047,0.156]$ & 23/32\\
5 & Selected reuse & MUSIQ & $+0.284$ & $[0.026,0.556]$ & 22/32\\
\bottomrule
\end{tabular*}
\EndTab
All five intervals in the ordered sequence lie above zero. The remaining comparisons are descriptive. Relative to the eight-call reference, Draft changes mean MUSIQ by $-.217$ $[-.549,.076]$ and RMS-matched PQ by $-.173$ $[-.321,-.024]$.
\par\smallskip{\centering\includegraphics[width=\linewidth]{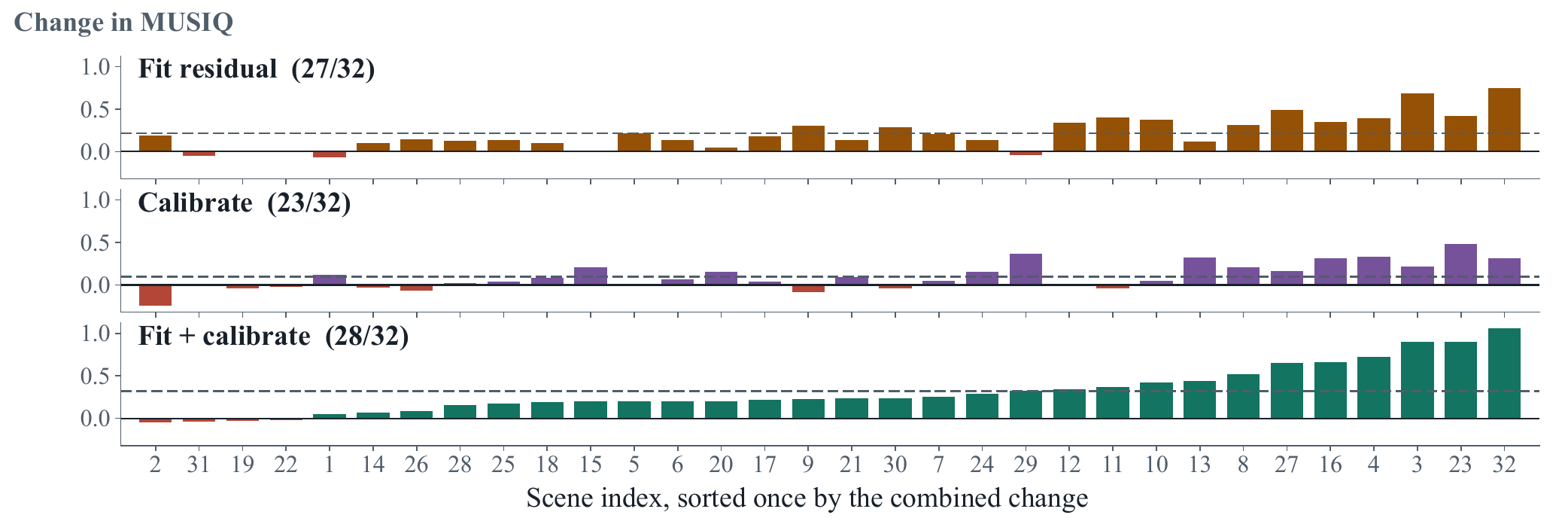}\par}\nobreak\sfig{paired-stages}{Contributions of fitting and calibration by scene.}{The first row gives ridge minus matched reuse and the second gives Draft minus ridge. Their sum is the total gain over matched reuse. Each column follows one scene, starting with seed 917001. Dashed lines mark means.}

\stbl{influence}{Sensitivity to the choice of test scenes.}{The two halves contain different scenes and seeds. The last column gives the range of the 32 means obtained by omitting one scene at a time. Differences are Draft minus the listed control. PQ uses matched RMS.}
\StartTab
\begin{tabular*}{\linewidth}{@{\extracolsep{\fill}}llrrrr@{}}
\toprule
Metric & Control & Mean & First 16 & Last 16 & Leave-one-out range\\
\midrule
MUSIQ & Matched reuse & $+0.317$ & $+0.345$ & $+0.288$ & $[+0.293,+0.329]$\\
MUSIQ & Uniform six & $+1.202$ & $+1.383$ & $+1.020$ & $[+1.101,+1.275]$\\
PQ & Joint & $+0.114$ & $+0.101$ & $+0.128$ & $[+0.087,+0.138]$\\
MUSIQ & Ridge & $+0.101$ & $+0.092$ & $+0.110$ & $[+0.088,+0.112]$\\
MUSIQ & Reuse at 4, 5 & $+0.284$ & $+0.531$ & $+0.036$ & $[+0.228,+0.335]$\\
MUSIQ & Full & $-0.217$ & $-0.378$ & $-0.055$ & $[-0.264,-0.108]$\\
MUSIQ & Reuse at 5, 6 & $+0.289$ & $+0.315$ & $+0.264$ & $[+0.267,+0.301]$\\
MUSIQ & Joint & $+0.095$ & $+0.105$ & $+0.085$ & $[+0.085,+0.103]$\\
PQ & Full & $-0.173$ & $-0.281$ & $-0.065$ & $[-0.215,-0.138]$\\
PQ & Uniform six & $-0.159$ & $-0.269$ & $-0.048$ & $[-0.176,-0.122]$\\
\bottomrule
\end{tabular*}
\EndTab

The gain over matched reuse ranges from .293 to .329 MUSIQ points when we omit one scene at a time. Against the reuse schedule selected on development data, the two halves of the test set give gains of .531 and .036. The corresponding gains over matched reuse are .345 and .288.

The ratio $(69.317663-68.115823)/(69.534196-68.115823)$ measures the fraction of the mean gap between uniform six and eight calls that Draft recovers. Paired resampling gives 84.7\% with a descriptive 95\% interval of $[63.4,106.4]\%$. We base the ordered tests on differences in the original score units.
\clearpage\header{Supplementary material / Video and audio}
\subsection{Shortfalls relative to the eight-call reference}\label{app:shortfall}
When we average signed differences, a gain on one scene can offset an equally large loss on another. To measure the size and frequency of shortfalls, we give zero credit for gains above the eight-call reference. We compute this statistic separately for frame MUSIQ and audio PQ on the 32 scenes in Table~5.

Let $s_{im}$ be the score for method $m$ on scene $i$ and $s_{i8}$ the corresponding eight-call score. Define the shortfall as $L_{im}=\max(0,s_{i8}-s_{im})$. If $N_m(u)$ counts scenes with $L_{im}>u$, then
\[
 \frac{1}{32}\sum_{i=1}^{32} L_{im}
 =\frac{1}{32}\int_0^\infty N_m(u)\,du.
\]
Thus the area under the count curve gives the total shortfall. Each reference score comes from the eight-call sample generated for that particular scene and seed.

\par\smallskip{\centering\includegraphics[width=\linewidth]{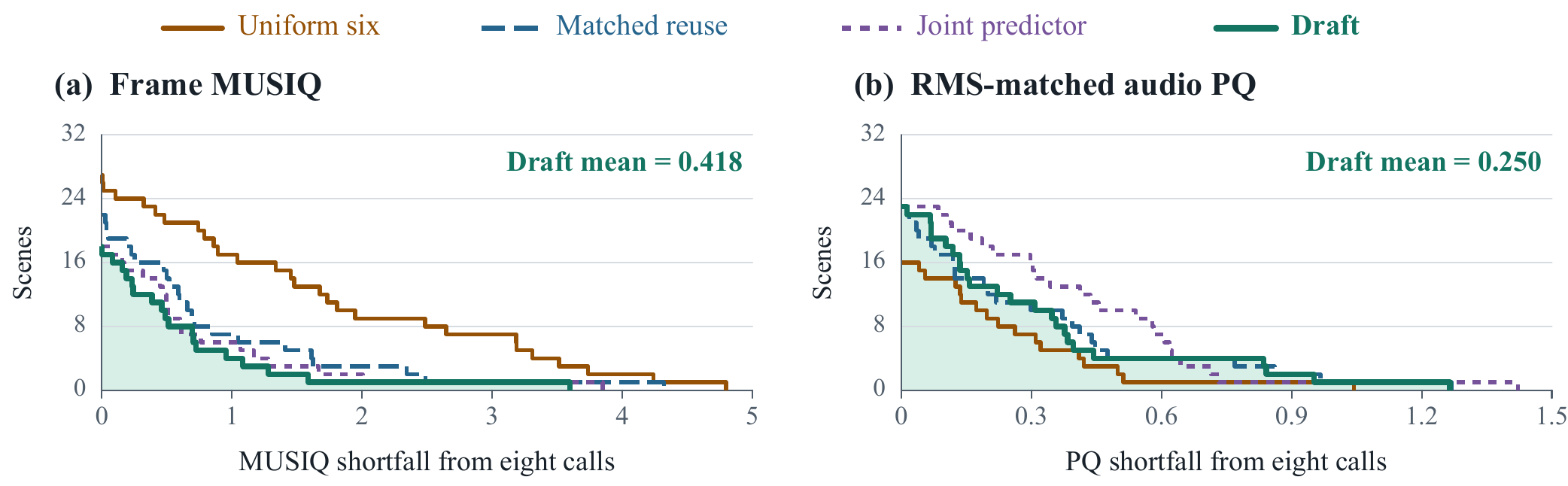}\par}\nobreak\sfig{shortfall}{Scenes with a shortfall greater than $u$ points.}{At $u=0$ the curve counts every scene scoring below its paired reference. The shaded area divided by 32 gives the mean shortfall for Draft. The two horizontal axes use different units.}

\stbl{shortfall}{Shortfalls for all seven six-call samplers.}{The count gives the number of scores below the paired reference. The mean includes zeros. The last column for each metric averages the eight lowest signed differences from the reference. We rank scenes separately for each method and metric.}
\StartTab
\begin{tabular*}{\linewidth}{@{\extracolsep{\fill}}lrrrrrr@{}}
\toprule
&\multicolumn{3}{c}{Frame MUSIQ}&\multicolumn{3}{c}{Audio PQ at matched RMS}\\
\cmidrule(lr){2-4}\cmidrule(lr){5-7}
Method & Count & Shortfall & Lowest eight & Count & Shortfall & Lowest eight\\
\midrule
Uniform six & 27 & 1.506 & $-3.577$ & 16 & .152 & $-.472$\\
Selected positions & 19 & .645 & $-2.031$ & 24 & .224 & $-.566$\\
Reuse, original times & 21 & .640 & $-1.903$ & 24 & .322 & $-.847$\\
Joint predictor & 18 & .504 & $-1.550$ & 23 & .328 & $-.743$\\
\midrule
Matched reuse & 22 & .662 & $-1.961$ & 23 & .248 & $-.705$\\
Ridge & 18 & .513 & $-1.584$ & 23 & .241 & $-.683$\\
\hi{Draft} & 18 & .418 & $-1.328$ & 23 & .250 & $-.687$\\
\bottomrule
\end{tabular*}
\EndTab

Draft reduces mean MUSIQ shortfall by 1.088 points $[.663,1.536]$ relative to uniform six and .245 $[.146,.356]$ relative to matched reuse. Calibration reduces shortfall by .095 $[.047,.149]$ relative to ridge. Intervals use 20,000 paired bootstrap samples of 32 scenes (seed 26121516).

Mean shortfall in RMS-matched audio PQ is .250 for Draft, .248 for matched reuse and .152 for uniform six. For Draft, the eight lowest-ranked scenes account for 79.5\% of total frame shortfall and 68.7\% of total audio shortfall under the respective rankings. The two groups have two scenes in common.
\study{Supplementary material / Video}{Frame quality, reference fidelity and motion}{videoeval}
\lead{Frame quality.} We average scores from the SPAQ checkpoint of MUSIQ~\cite{musiq} over 31 frames at indices $0,12,\ldots,360$. At 24 fps this samples one frame every half second, including the conditioning frame for every method. We convert each frame to RGB, resize it to $292\times512$ and scale pixel values to $[0,1]$.

\lead{Similarity to the eight-call video.} We extract DINO ViT-B/16~\cite{dino} and CLIP ViT-L/14~\cite{clip} features on a separate set of 15 frames at indices $6,30,\ldots,342$. DINO uses the full frame resized to $224\times384$. CLIP uses a $224\times224$ center crop after resizing the shorter side. For each model we average the cosine distance between normalized features at corresponding frames. To measure temporal changes, we compute the cosine similarity between successive DINO features in each clip and report the mean absolute difference from the reference similarities. A linear predictor on normalized CLIP features gives the aesthetic score.

\stbl{videoall}{Video metrics on the 32 new scenes.}{DINO distance, CLIP distance and adjacent-frame error are in thousandths. PSNR-Y compares 8-bit luma to the eight-call reference over all 362 frames, with a peak value of 255. Motion gives the mean absolute error in displacement as defined below. Higher MUSIQ, PSNR-Y and aesthetic scores are better.}
\StartTab
\begin{tabular*}{\linewidth}{@{\extracolsep{\fill}}lrrrrrrr@{}}
\toprule
Sampler & MUSIQ & DINO & CLIP & Adjacent & PSNR-Y & Motion & Aesthetic\\
\midrule
Full & 69.534 & --- & --- & --- & --- & --- & 6.054\\
Uniform six & 68.116 & 76.28 & 39.22 & 18.45 & 19.94 & .3878 & 5.920\\
Selected reuse & 69.034 & 32.91 & 21.07 & 9.77 & 24.47 & .1981 & 6.025\\
Original reuse & 69.028 & 19.39 & 15.06 & 7.57 & 27.00 & .1520 & 6.006\\
Joint predictor & 69.223 & 20.05 & 15.53 & 7.82 & 27.02 & .1513 & 5.994\\
\midrule
Matched reuse & 69.001 & 19.37 & 15.22 & 7.56 & 27.00 & .1502 & 6.008\\
Ridge & 69.217 & 20.01 & 15.56 & 7.87 & 27.02 & .1529 & 5.993\\
\hi{Draft} & \hi{69.318} & 19.86 & 15.33 & 7.85 & 27.01 & .1505 & 5.996\\
\bottomrule
\end{tabular*}
\EndTab

\topic{Measuring motion on a common set of frame pairs}
We convert every second frame to grayscale at $336\times192$, yielding 180 consecutive pairs. Starting on a 12-pixel lattice, we track $9\times9$ patches at three pyramid scales with four updates per scale. We retain tracks with a well-conditioned spatial gradient matrix, valid endpoints and a forward--backward error below one pixel. For pairs with at least eight valid tracks, we take the 90th percentile of displacement magnitude. Requiring valid estimates from all eight methods leaves 5,695 of 5,760 pairs, with at least 172 per scene.

\stbl{videoaux}{Reference fidelity and aesthetics under two controls.}{Entries give Draft minus control with paired 95\% intervals. Negative differences favor Draft for distances and errors. Motion error is in pixels at the tracking resolution.}
\StartTab
\begin{tabular*}{\linewidth}{@{\extracolsep{\fill}}lrr@{}}
\toprule
Quantity & Uniform six & Matched reuse\\
\midrule
DINO distance $\times 10^3$ & $-56.43\ [-64.85,-48.84]$ & $+0.49\ [0.30,0.68]$\\
CLIP distance $\times 10^3$ & $-23.89\ [-27.40,-20.68]$ & $+0.10\ [-0.13,0.33]$\\
Adjacent DINO error $\times 10^3$ & $-10.59\ [-15.52,-6.54]$ & $+0.30\ [-0.04,0.70]$\\
Aesthetic score & $+0.075\ [0.012,0.143]$ & $-0.013\ [-0.022,-0.003]$\\
PSNR-Y (dB) & $+7.061\ [6.725,7.402]$ & $+0.005\ [-0.015,0.024]$\\
Motion error (px) & $-0.2373\ [-0.2875,-0.1927]$ & $+0.0002\ [-0.0042,0.0046]$\\
\bottomrule
\end{tabular*}
\EndTab
On all 32 scenes, Draft tracks the eight-call video more closely than uniform six by DINO distance, CLIP distance, luma PSNR and motion error. At fixed call positions and noise alignment, the mean luma PSNR difference between Draft and matched reuse is .005 dB and the motion error difference is .0002 pixels. The clearest gain from fitting the head is in frame MUSIQ (Table~5).

\study{Supplementary material / Audio}{Audio quality at the original and matched signal levels}{sound}
We decode the first 15 seconds of stereo audio at 32 kHz. For production quality (PQ) we average the two channels to obtain a mono signal. We score it twice, once at its original level and once with the root mean square (RMS) set to .05. We resample both versions to 16 kHz. This normalization affects evaluation alone. The sampler retains the original stereo level.

Our approximation to Audiobox Aesthetics~\cite{box} processes a ten-second window followed by a padded five-second window with a validity mask. Within each WavLM layer~\cite{wavlm} we average valid hidden states. The checkpoint's learned layer weights, projection and output transform yield a PQ score per window. We weight these scores by valid duration. For WavLM distance we average each layer's representation by duration, normalize it and average the layerwise cosine distances to the RMS-matched eight-call reference.

\stbl{audioall}{Audio metrics on the 32 new scenes.}{Higher values indicate better production quality for both PQ columns and closer agreement for envelope correlation. Width, power in quiet high-frequency regions, mean band power and dynamic range are absolute deviations from the eight-call output in dB. WavLM denotes embedding distance.}
\StartTab
\begin{tabular*}{\linewidth}{@{\extracolsep{\fill}}lrrrrrrrr@{}}
\toprule
Sampler & PQ, RMS & PQ, raw & Width & Quiet & Bands & Range & WavLM & Envelope\\
\midrule
Full & 6.975 & 7.079 & --- & --- & --- & --- & --- & ---\\
Uniform six & 6.960 & 7.108 & 1.66 & 3.44 & 1.83 & 2.90 & .0663 & .699\\
Selected reuse & 6.817 & 6.958 & 1.98 & 3.14 & 2.23 & 3.03 & .0723 & .808\\
Original reuse & 6.726 & 6.849 & 2.59 & 2.77 & 2.55 & 3.60 & .0862 & .881\\
Joint predictor & 6.687 & 6.889 & 4.99 & 3.67 & 2.48 & 3.50 & .0947 & .882\\
\midrule
Matched reuse & 6.806 & 6.958 & 2.07 & 2.74 & 1.70 & 2.31 & .0680 & .886\\
Ridge & 6.810 & 6.963 & 1.98 & 2.58 & 1.67 & 2.48 & .0674 & .885\\
\hi{Draft} & 6.802 & 6.956 & 2.00 & 2.57 & 1.66 & 2.43 & .0671 & .885\\
\bottomrule
\end{tabular*}
\EndTab
\topic{Stereo comparisons with the eight-call reference}
\lead{Width and envelope.} For mid and side signals $m=(L+R)/2$ and $s=(L-R)/2$, stereo width is $10\log_{10}(\|s\|^2/\|m\|^2)$. We apply a numerical floor to both mean powers and compare widths in dB. We measure envelope agreement by the Pearson correlation between sequences of stereo RMS values in 20 ms windows at the original level.

\lead{Frequency bands and dynamic range.} We normalize each stereo clip by its global RMS and compute spectra with a 1,024-sample Hann window and a hop of 512 samples, without centering. We omit the DC bin. The six bands end at .25, 1, 2, 4, 8 and 12 kHz. We average the absolute differences in mean log power across bands. Dynamic range is the difference between the 95th and fifth percentiles of broadband frame power in dB. To measure high-frequency power during quiet passages, we select the lowest quartile of reference broadband power and compare median 4--12 kHz power at those same times.

\stbl{audiochange}{Paired differences in production quality.}{Entries give Draft minus control with scene-level intervals at each signal level. Both PQ scores use the mono mix. The stereo measurements above use both channels.}
\StartTab
\begin{tabular*}{\linewidth}{@{\extracolsep{\fill}}lrr@{}}
\toprule
Control & Matched RMS & Original level\\
\midrule
Full & $-0.173\ [-0.321,-0.024]$ & $-0.123\ [-0.266,0.025]$\\
Uniform six & $-0.159\ [-0.287,-0.039]$ & $-0.152\ [-0.265,-0.045]$\\
Joint predictor & $+0.114\ [0.003,0.225]$ & $+0.067\ [-0.033,0.170]$\\
Matched reuse & $-0.004\ [-0.022,0.013]$ & $-0.002\ [-0.021,0.017]$\\
Ridge & $-0.009\ [-0.017,-0.001]$ & $-0.007\ [-0.017,0.002]$\\
Original reuse & $+0.076\ [-0.029,0.178]$ & $+0.107\ [0.010,0.203]$\\
Selected reuse & $-0.015\ [-0.139,0.113]$ & $-0.002\ [-0.118,0.120]$\\
\bottomrule
\end{tabular*}
\EndTab

\study{Supplementary material / Audio}{Audio updates and video calibration at six calls}{audiopath}
On 16 development scenes with two seeds each, we vary the audio update while holding the video ridge fit fixed. We first replace the learned mid-channel correction with the clean audio estimate from call 4 at the original times. We then space the remaining audio updates evenly between the end of the prefix and time zero. The final comparison holds this audio rule fixed and applies midpoint calibration to video.

\stbl{apath}{Effects of the audio and video updates on development scenes.}{All variants use video calls 1--4, 7 and 8. The first three share the uncalibrated video fit. Width and quiet high-frequency errors use the eight-call clip as the reference.}
\StartTab
\begin{tabular*}{\linewidth}{@{\extracolsep{\fill}}llrrrrr@{}}
\toprule
Video & Audio & MUSIQ & PQ, RMS & PQ, raw & Width & Quiet\\
\midrule
Ridge & Joint, original & 66.541 & 6.847 & 7.004 & 3.63 & 3.71\\
Ridge & Hold, original & 66.532 & 6.920 & 7.006 & 2.14 & 3.04\\
Ridge & Hold, split & 66.528 & 6.974 & 7.084 & 1.55 & 2.20\\
Calibrated & Hold, split & 66.668 & 6.968 & 7.077 & 1.62 & 2.14\\
\bottomrule
\end{tabular*}
\EndTab
Together the two audio changes raise RMS-matched PQ by .127 $[.043,.210]$ and raw PQ by .080 $[.009,.149]$ (scene bootstrap seed 26121501). The corresponding MUSIQ difference is $-.013$ $[-.034,.006]$. Calibrating the video head raises MUSIQ by .140 and changes RMS-matched PQ by $-.006$ $[-.019,.005]$.
\topic{Paired outcomes on the 32 new scenes}
\par\smallskip{\centering\includegraphics[width=\linewidth]{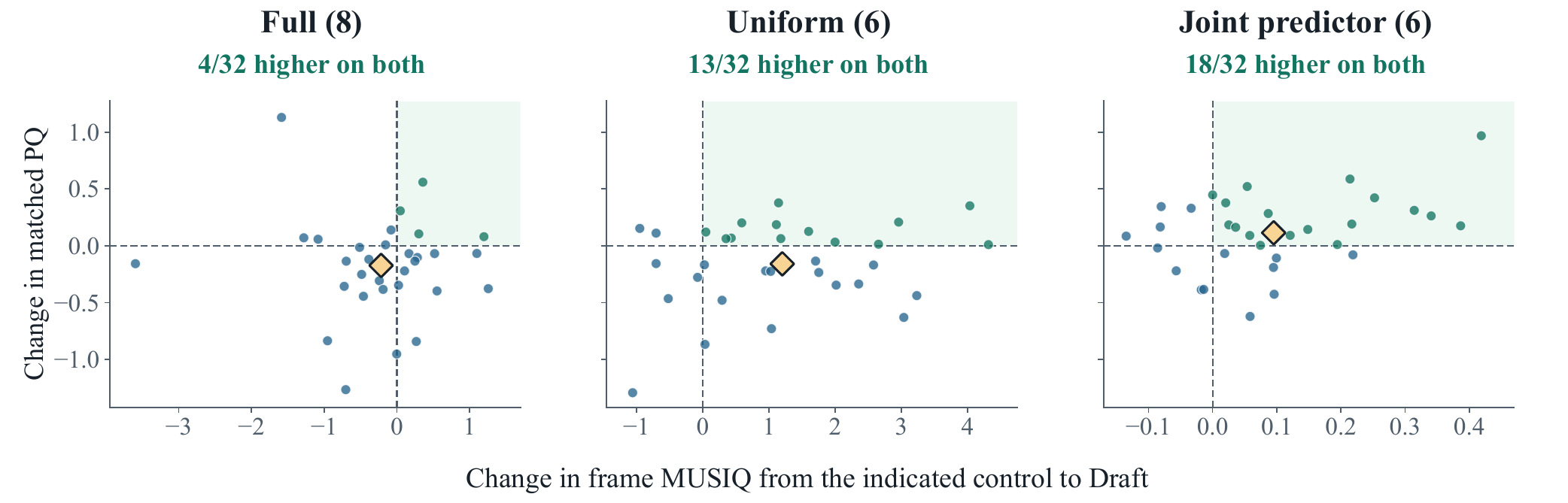}\par}\nobreak\sfig{audio-scenes}{Frame and audio scores for each scene.}{Each panel shows Draft minus the indicated control. The horizontal scale varies with the range of MUSIQ differences. All panels share the same audio scale. Diamonds mark means. Scenes in the shaded quadrant improve in both frame MUSIQ and RMS-matched PQ.}

\stbl{jointchanges}{Audio errors relative to the eight-call soundtrack.}{Each entry gives Draft minus control with a paired interval. Negative differences indicate closer agreement with the reference.}
\StartTab
\begin{tabular*}{\linewidth}{@{\extracolsep{\fill}}lrr@{}}
\toprule
Reference measure & Joint predictor & Matched reuse\\
\midrule
Width error (dB) & $-2.99\ [-4.97,-1.21]$ & $-0.07\ [-0.22,0.08]$\\
Quiet high-frequency error (dB) & $-1.10\ [-2.06,-0.21]$ & $-0.17\ [-0.37,0.01]$\\
WavLM distance $\times 10^3$ & $-27.61\ [-41.98,-15.61]$ & $-0.96\ [-2.46,0.22]$\\
\bottomrule
\end{tabular*}
\EndTab
Draft improves both automated scores over the joint predictor on 18 of 32 scenes. Against uniform six, Draft improves frame MUSIQ on 26 scenes. Of these, 13 have higher PQ and 13 have lower PQ. Appendix~\ref{app:viewing} reports listener preferences separately.
\clearpage\header{Supplementary material / Audio}
\subsection{Varying the audio schedule within the prefix}\label{app:early}
We keep video calls at positions $1,2,3,4,7,8$ and vary the audio times from call 2 onward. These 16 scenes are the second historical group in Appendix~\ref{app:history}, with one seed per scene (712001--712016).

Draft uses audio times $\tau_D=(1,7/8,3/4,5/8,5/12,5/24)$. We compare this schedule with evenly spaced times $\tau_E=(1,5/6,2/3,1/2,1/3,1/6)$ and their midpoint $(\tau_D+\tau_E)/2$. The time at each call determines the noise amplitude, the time conditioning and the conversion to a clean estimate. All three schedules reuse the fourth clean audio estimate across the gap. A fourth variant uses $\tau_E$ and replaces the fitted video head with reuse.

Draft shares the first four calls with the eight-call reference. The other variants share the first call and recompute the remaining joint predictions. An earlier change in audio time can therefore alter the video prefix even at fixed video times, weights and draws. Uniform six also changes the video grid and the assignment of draws to states.

\stbl{audiogrid}{Audio schedules on 16 historical scenes.}{Width, quiet high-frequency energy, band level and dynamic range are absolute deviations from the eight-call reference in dB. The final three columns give WavLM distance, envelope correlation and luma PSNR (dB).}
\StartTab
\setlength{\tabcolsep}{2pt}
\begin{tabular*}{\linewidth}{@{\extracolsep{\fill}}lrrrrrrrrrr@{}}
\toprule
Method & MUSIQ & PQ, RMS & Raw & Width & Quiet & Bands & Range & WavLM & Env. & PSNR\\
\midrule
Full grid & 67.466 & 7.057 & 7.113 & 0.00 & 0.00 & 0.00 & 0.00 & 0.0000 & 1.000 & ---\\
Joint predictor & 66.922 & 6.651 & 6.810 & 4.66 & 3.03 & 2.64 & 3.63 & 0.0952 & 0.862 & 27.55\\
Uniform six & 65.876 & 7.100 & 7.167 & 2.04 & 5.67 & 2.41 & 3.75 & 0.0874 & 0.594 & 20.18\\
\midrule
Draft & 67.053 & 6.790 & 6.915 & 1.38 & 2.65 & 1.84 & 2.30 & 0.0653 & 0.860 & 27.54\\
Blended audio & 67.114 & 6.956 & 7.066 & 1.61 & 2.20 & 1.56 & 2.33 & 0.0649 & 0.801 & 25.29\\
Even audio & 67.297 & 6.987 & 7.085 & 1.77 & 2.88 & 1.85 & 2.57 & 0.0729 & 0.705 & 25.11\\
Even with reuse & 66.976 & 6.993 & 7.088 & 1.72 & 2.94 & 1.84 & 2.66 & 0.0728 & 0.707 & 25.10\\
\bottomrule
\end{tabular*}
\EndTab

\stbl{earlypairs}{Paired differences at fixed video times.}{The first three comparisons hold the video head fixed. The last measures its contribution at evenly spaced audio times. Intervals use 20,000 paired bootstrap samples of scenes (seed 26121515). Counts give the number of positive differences.}
\StartTab
\begin{tabular*}{\linewidth}{@{\extracolsep{\fill}}lrrrr@{}}
\toprule
Contrast & Matched PQ [95\%] & Count & MUSIQ [95\%] & Count\\
\midrule
Even $-$ Draft & $+.197\ [.037,.353]$ & 10 & $+.244\ [-.082,.569]$ & 11\\
Blend $-$ Draft & $+.165\ [.033,.301]$ & 10 & $+.061\ [-.246,.366]$ & 10\\
Even $-$ Blend & $+.032\ [-.089,.137]$ & 10 & $+.183\ [-.351,.707]$ & 9\\
Even $-$ Even with reuse & $-.006\ [-.023,.012]$ & 8 & $+.322\ [.147,.540]$ & 12\\
\bottomrule
\end{tabular*}
\EndTab
\par\smallskip{\centering\includegraphics[width=\linewidth]{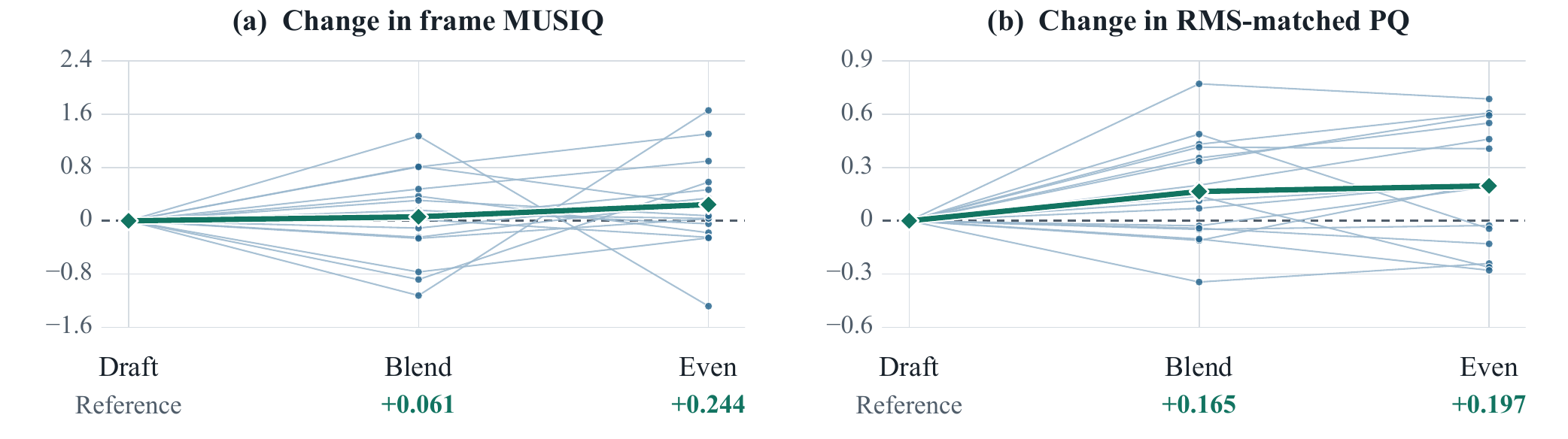}\par}\nobreak\sfig{audio-timing}{From the Draft schedule to evenly spaced audio times.}{Each thin line follows one scene at fixed video times. Values are differences from the Draft schedule, so each line starts at zero. Diamonds mark means.}
Even spacing raises RMS-matched PQ by .197 relative to the Draft schedule. The interval for the corresponding MUSIQ difference includes zero. At evenly spaced audio times, fitting the video head raises MUSIQ by .322 and changes RMS-matched PQ by $-.006$. These comparisons are exploratory. The independent test uses the original Draft schedule.
\clearpage\header{Supplementary material / Audio}
\subsection{Timing and distribution of high-frequency energy}\label{app:bands}
Two soundtracks can reach the same high-frequency levels at different times. We compare each soundtrack with the eight-call reference by matching short blocks in two ways, first by time and then by rank within each track.

We normalize both channels by the stereo RMS of each clip and divide the 15 seconds into 150 nonoverlapping blocks of 100 ms. Within each block we average power over both channels and five Hann-windowed spectra of 640 samples at 32 kHz. The low band spans 50 Hz to 4 kHz and the high band spans 4 to 12 kHz, with each upper endpoint excluded. We sum power within each band and convert to dB after applying a floor of $10^{-12}$.

Let $a_i$ and $r_i$ be the levels in block $i$ of each track and let $a_{(i)}$ and $r_{(i)}$ denote their order statistics. For each band we compute two distances over $n=150$ blocks,
\[
 D_{\rm time}=\frac1n\sum_i |a_i-r_i|,\qquad D_{\rm rank}=\frac1n\sum_i|a_{(i)}-r_{(i)}| .
\]
Matching blocks by rank minimizes the sum of absolute differences over all permutations. The excess $D_{\rm time}-D_{\rm rank}\ge0$ measures the additional discrepancy when blocks must coincide in time.

\stbl{bandconfirm}{Band levels on the 32 new scenes, in dB.}{Time and rank denote the distances above. Extra is their difference in the high band. The last columns report signed differences in high-band level at the tenth percentile and during quiet blocks.}
\StartTab
\begin{tabular*}{\linewidth}{@{\extracolsep{\fill}}lrrrrrrr@{}}
\toprule
Method & Low time & Low rank & High time & High rank & Extra & P10 & Quiet\\
\midrule
Uniform six & $4.46$ & $1.99$ & $5.44$ & $2.74$ & $2.70$ & $+.89$ & $+1.20$\\
Selected reuse & $3.88$ & $2.36$ & $4.08$ & $2.44$ & $1.64$ & $+.20$ & $+.10$\\
Original reuse & $3.73$ & $2.62$ & $4.13$ & $2.94$ & $1.20$ & $-.87$ & $-.32$\\
Joint predictor & $3.41$ & $2.43$ & $4.10$ & $2.98$ & $1.12$ & $+2.68$ & $+1.99$\\
Matched reuse & $3.15$ & $1.88$ & $3.59$ & $2.32$ & $1.27$ & $+1.00$ & $+1.32$\\
Ridge & $3.18$ & $1.91$ & $3.52$ & $2.19$ & $1.33$ & $+.95$ & $+1.21$\\
Draft & $3.18$ & $1.92$ & $3.51$ & $2.18$ & $1.33$ & $+.97$ & $+1.26$\\
\bottomrule
\end{tabular*}
\EndTab

\stbl{bandhistory}{Band levels on the 16 historical scenes, in dB.}{We compare the audio schedules in Appendix~\ref{app:early} using the same normalization, blocks and bands as above.}
\StartTab
\begin{tabular*}{\linewidth}{@{\extracolsep{\fill}}lrrrrrrr@{}}
\toprule
Method & Low time & Low rank & High time & High rank & Extra & P10 & Quiet\\
\midrule
Joint predictor & $3.10$ & $2.11$ & $4.15$ & $2.95$ & $1.20$ & $+2.21$ & $+1.41$\\
Uniform six & $5.08$ & $2.27$ & $6.43$ & $3.31$ & $3.12$ & $+1.37$ & $+1.57$\\
Draft & $2.96$ & $1.62$ & $3.81$ & $2.55$ & $1.27$ & $+.49$ & $+.52$\\
Blended audio & $3.39$ & $1.53$ & $4.35$ & $2.41$ & $1.94$ & $+.48$ & $-.12$\\
Even audio & $3.97$ & $1.68$ & $4.86$ & $2.35$ & $2.51$ & $+.72$ & $+.21$\\
Even with reuse & $3.95$ & $1.67$ & $4.84$ & $2.35$ & $2.49$ & $+.76$ & $+.17$\\
\bottomrule
\end{tabular*}
\EndTab
For the quiet-block comparison we take the median high-band level over each track's own 38 lowest-power blocks. The quiet-passage metric in Appendix~\ref{app:sound} uses a common mask at a finer time resolution.
\par\smallskip{\centering\includegraphics[width=\linewidth]{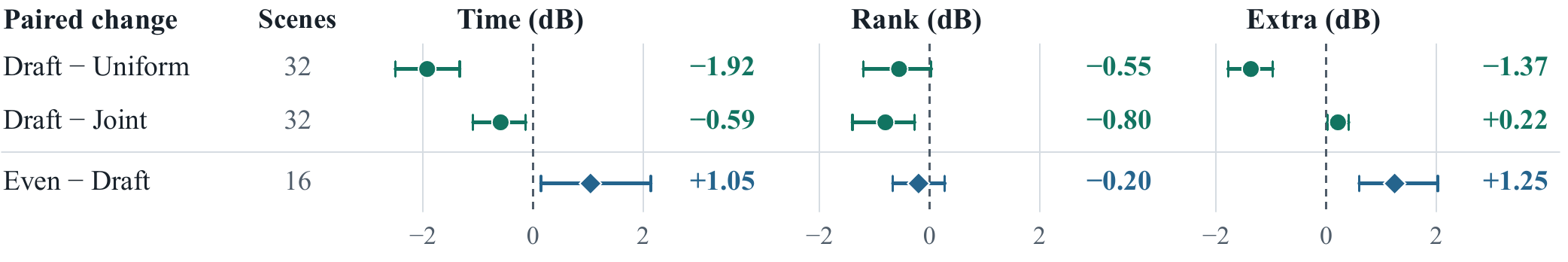}\par}\nobreak\sfig{band-timing}{Paired differences in high-band error.}{Before rounding, time equals rank plus extra. Bars give 95\% intervals from 20,000 paired bootstrap samples (seed 26121517). Diamonds mark the historical scenes.}
\par Draft tracks the timing of high-band levels more closely than uniform six on 28 of 32 scenes. Of the 1.92 dB reduction in time-aligned error, 1.37 dB comes from the reduction in excess error. Against the joint predictor, the gain comes from closer agreement in the distribution of levels. On the historical scenes, evenly spaced audio times raise matched PQ and increase time-aligned error by 1.05 dB. A soundtrack can score higher in production quality while differing more from a specific reference.
\study{Supplementary material / Runtime}{Measuring generation time}{clock}
We count one call per execution of the frozen backbone. We time a complete request with the model in memory and no cached prefix. The measured time includes feature extraction and prediction whenever a head uses internal features. We compare methods on the same hardware and inputs within each benchmark.

\stbl{imagecost}{Image generation at batch size one.}{Means and medians are in milliseconds. The last column averages the percentage of time saved by Draft relative to the listed method on each seed. Intervals use paired percentile bootstrap samples of seeds. The two benchmarks use different hardware and decoders.}
\StartTab
\begin{tabular*}{\linewidth}{@{\extracolsep{\fill}}llrrrl@{}}
\toprule
Model & Method & Calls & Mean & Median & Time saved by Draft (\%)\\
\midrule
Pixel DDPM & Full & 20 & 730.2 & 719.3 & $14.92\ [13.50,16.23]$\\
 & Refresh & 18 & 648.9 & 646.9 & $4.33\ [2.95,5.57]$\\
 & Multiscale CNN & 17 & 622.7 & 614.6 & $0.18\ [-1.51,1.93]$\\
 & \hi{Draft} & 17 & 620.5 & 615.8 & ---\\
\midrule
DiT-XL/2 & Full & 20 & 5709.2 & 5694.0 & $14.38\ [13.45,15.04]$\\
 & Refresh & 18 & 5162.5 & 5137.6 & $5.30\ [4.30,6.27]$\\
 & Masked & 17 & 4868.0 & 4873.0 & $-0.41\ [-1.56,0.48]$\\
 & Reuse & 17 & 4872.7 & 4873.9 & $-0.31\ [-1.25,0.42]$\\
 & \hi{Draft} & 17 & 4887.6 & 4866.5 & ---\\
\bottomrule
\end{tabular*}
\EndTab
\lead{Pixel DDPM.} We use 32 separate timing seeds and four CPU threads, rotating the order of the methods. Timing starts with noise generation and ends with the unquantized RGB output. The head reads both internal feature maps at call 12 during each timed request.

\lead{DiT.} We time 20 classes on an Apple M1 Pro using MPS. Transformer weights use half precision. The state updates, prediction heads and VAE use single precision. We warm up each method once, rotate the order and synchronize before and after every request. We include label setup, noise generation, guidance, all backbone calls and decoding. We exclude weight loading and file output. A separate 20-class benchmark for the grid comparison runs alongside other CPU work. In that setting the ratio of mean generation times for the full sampler and Draft is $1.173\times$ $[1.157,1.190]$ (Appendix~\ref{app:grid}).

\topic{Timing MiniMax-H3 from prepared inputs to MP4}
We time four historical conditions, two per node, on two nodes with eight Ascend 910B2 devices each. All four use seed 91211 and the same $1344\times768$ resolution and 362 frames as the quality study. After one warm-up per resident model, we rotate the four methods so that each runs once in each position. Across the 16 timed generations a forward hook records eight calls for the full grid and six for uniform six, matched reuse and Draft.

We synchronize before starting the timer with the conditions prepared. Timing includes input transfer, denoising, video and audio decoding and writing the MP4 file. It excludes model loading, prompt encoding and queueing. Every timed run starts from noise, independent of the cached prefixes used in the quality comparisons.
\stbl{h3cost}{Generation times in seconds for four uncached requests per method.}{A and B identify the two nodes. Each of the first four time columns holds the condition fixed across methods. The next two columns give mean total time and mean time for denoising plus transfer to the host. Speedup divides the mean eight-call time by the mean time for each method.}
\StartTab
\begin{tabular*}{\linewidth}{@{\extracolsep{\fill}}lcrrrrrrr@{}}
\toprule
Method & Calls & A1 & B1 & A2 & B2 & Mean & Denoise & Speedup\\
\midrule
Full grid & 8 & 1614.4 & 1670.9 & 1584.4 & 1694.4 & 1641.0 & 1484.9 & 1.000\\
Uniform six & 6 & 1248.2 & 1292.6 & 1227.1 & 1310.5 & 1269.6 & 1113.7 & 1.293\\
Matched reuse & 6 & 1250.7 & 1290.6 & 1227.8 & 1308.5 & 1269.4 & 1113.1 & 1.293\\
\hi{Draft} & 6 & 1250.3 & 1287.2 & 1225.7 & 1308.7 & 1268.0 & 1112.3 & 1.294\\
\bottomrule
\end{tabular*}
\EndTab
Across the four conditions, the ratio of eight-call time to Draft time ranges from $1.291\times$ to $1.298\times$. At fixed positions, Draft minus reuse averages $-1.44$ seconds and ranges from $-3.41$ to $+0.19$ seconds. Each node handles two of the four conditions.
\study{Supplementary material / Video and audio}{Three panels viewing the same 25 video pairs}{viewing}
Three four-person panels submitted one joint visual choice per pair. The first panel reported no preference on \hi{22 of 24 judged pairs} (91.7\%). The two follow-up panels reported \hi{38 ties in 42 judgments} (90.5\%). All three panels saw the same clips. Of 75 responses, 60 were ties, six favored eight calls, none favored Draft and nine were abstentions. Ties account for 90.9\% of the 66 judged comparisons and 80.0\% of all 75 responses.

\topic{Participants and procedure}
\lead{Three separate groups.} The original plan called for one observer. Four people took part in the first viewing or discussion and submitted one ballot (A). One of the four was a project member and knew a sampler skipped calls. The other three did not. Eight new participants with no project involvement formed two further panels (B and C) of four. They did not know which method was on either side. The player hid method labels for every panel.

\lead{Paired stimuli.} We randomly assigned 25 distinct conditions from the 32-scene test set to three durations without using method scores. Each pair shared its first frame, prompt, seed and generation length. The 5, 10 and 15\,s clips contain 124, 243 and 362 frames at 24 fps. Actual durations were 5.167, 10.125 and 15.083 seconds. The shorter clips were generated at those lengths. All viewing copies retained every frame at $1344\times768$ with identical HEVC settings (CRF 23) and the original stereo AAC packets.

\lead{Preference task.} The player randomized sides, balanced to within one pair per length. Each panel watched synchronized, muted clips at normal speed and discussed \textquotedblleft Which side do you prefer for the picture alone?\textquotedblright{} Instructions highlighted faces, hands, natural motion and stability. Replays were allowed. Each panel could prefer either side, report a tie or abstain. A tie records no preference. We did not ask viewers to identify the sampler.

\stbl{viewing}{Joint visual choices by duration and panel.}{Each block lists ties (T), preferences for eight calls (Full) and abstentions (NA). No panel preferred Draft on any pair. The last column divides ties by judged pairs within each row. The last row counts repeated judgments of the same 25 pairs.}
\StartTab
\begin{tabular*}{\linewidth}{@{\extracolsep{\fill}}lrrr@{\hskip 17pt}rrr@{\hskip 17pt}rrr@{\hskip 17pt}rrr@{\hskip 17pt}rr@{}}
\toprule
 & \multicolumn{3}{c}{5\,s (8)} & \multicolumn{3}{c}{10\,s (8)} & \multicolumn{3}{c}{15\,s (9)} & \multicolumn{3}{c}{All lengths} & & \\
\cmidrule(lr){2-4}\cmidrule(lr){5-7}\cmidrule(lr){8-10}\cmidrule(lr){11-13}
Panel & T & Full & NA & T & Full & NA & T & Full & NA & T & Full & NA & Judged & Tie rate\\
\midrule
A & 6 & 1 & 1 & 8 & 0 & 0 & 8 & 1 & 0 & 22 & 2 & 1 & 24 & 91.7\%\\
B & 5 & 1 & 2 & 7 & 0 & 1 & 8 & 1 & 0 & 20 & 2 & 3 & 22 & 90.9\%\\
C & 5 & 0 & 3 & 6 & 1 & 1 & 7 & 1 & 1 & 18 & 2 & 5 & 20 & 90.0\%\\
\midrule
All & 16 & 2 & 6 & 21 & 1 & 2 & 23 & 3 & 1 & 60 & 6 & 9 & 66 & 90.9\%\\
\bottomrule
\end{tabular*}
\EndTab
\lead{Sound alone.} Following work on distilled generators~\cite{dmdtwo,pdmd}, we separated picture and sound. Panel A confirmed each visual choice before hearing the two soundtracks in balanced order with pictures hidden. We asked \textquotedblleft Which side do you prefer for the sound alone?\textquotedblright{} It judged clarity, naturalness and distortion. Of 22 visual ties, nine favored eight calls on sound, four favored Draft and nine remained tied. The two follow-up records contain visual counts by duration.

\par\smallskip{\centering\includegraphics[width=\linewidth]{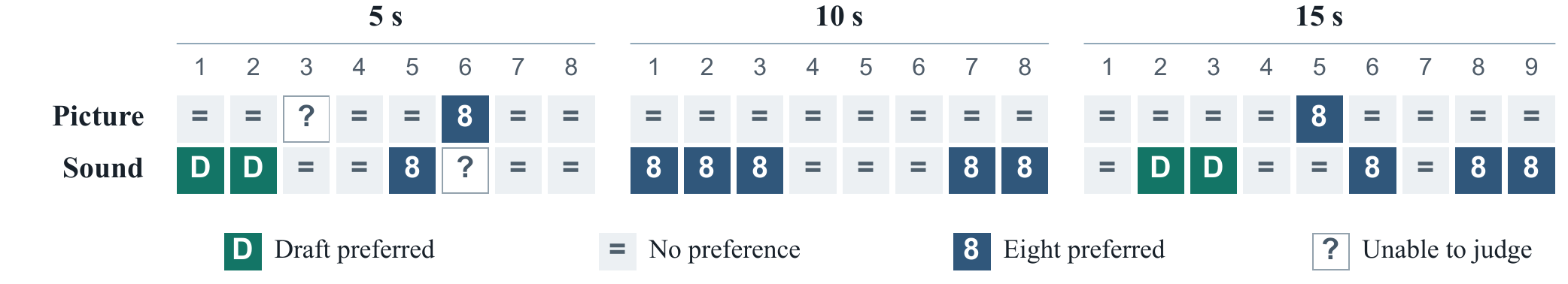}\par}\nobreak\sfig{viewing-responses}{Panel A's two choices for each clip pair.}{Columns follow ballot order within each duration. Across 25 pairs, sound alone yielded four preferences for Draft, nine for eight calls, 11 ties and one abstention.}

\lead{Unit of analysis.} The counts describe panel decisions. We have pair-level records for A and duration totals for B and C. The planned visual randomization test therefore applies to A alone. Preserving the number of left assignments by length, half of 617,400 allocations produce an absolute win difference of at least two ($p=0.50$). On A's decisive choices, Draft received 0/2 for picture and 4/13 for sound (descriptive 95\% Wilson intervals $[0,65.8]\%$ and $[12.7,57.6]\%$). We give descriptive totals across panels because the same clips recur and the follow-up counts omit pair identities.

\study{Supplementary material / Video}{Matched frames at three generation lengths}{examples}
For each length we show the first visual tie on panel A's ballot. We chose this rule after viewing. Each pair shows the eight-call sampler above the six-call Draft. During the pilot, the clips appeared side by side in randomized positions.
\par\smallskip{\centering\includegraphics[width=\linewidth]{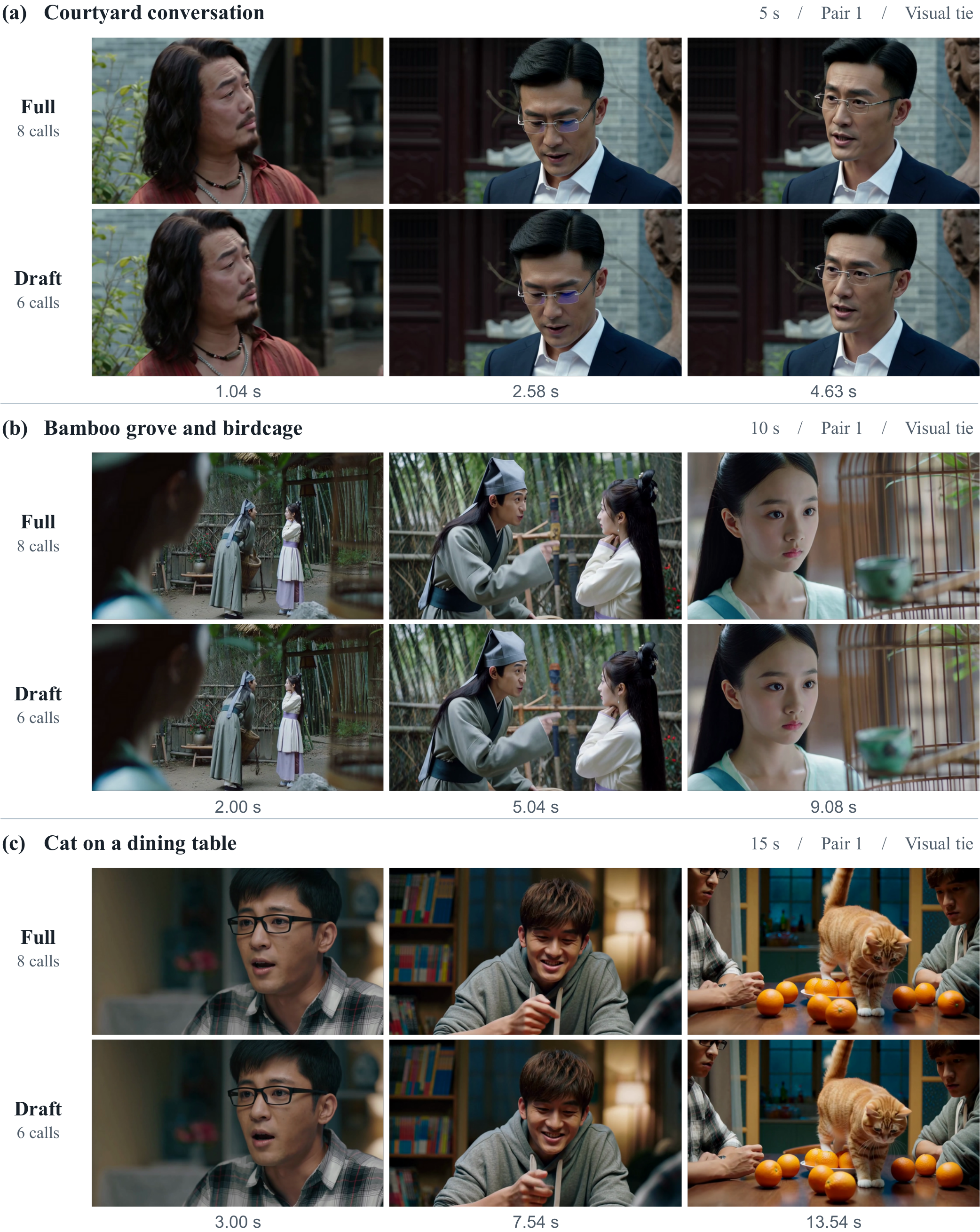}\par}\nobreak\sfig{viewing-ties}{Three pairs with no visual preference.}{Columns show frames at 20\%, 50\% and 90\% of each clip's frame-index range. We round to the nearest frame, with half steps rounded up, and measure time from frame zero. In (b) both sequences move from a wide view of the grove to a close-up by the cage. In (c) the man's hand position differs at 7.54\,s. Panel A judged the complete clips.}

\clearpage\header{Supplementary material / Video}
\subsection{Panel A and the three pairs without a visual tie}\label{app:remaining}
These are the three pairs on which panel A did not report a visual tie. We use the same frame selection and display scale as in Fig.~\ref{fig:viewing-ties}. Each column aligns the two clips by frame index, with the eight-call sample on top.
\par\smallskip{\centering\includegraphics[width=\linewidth]{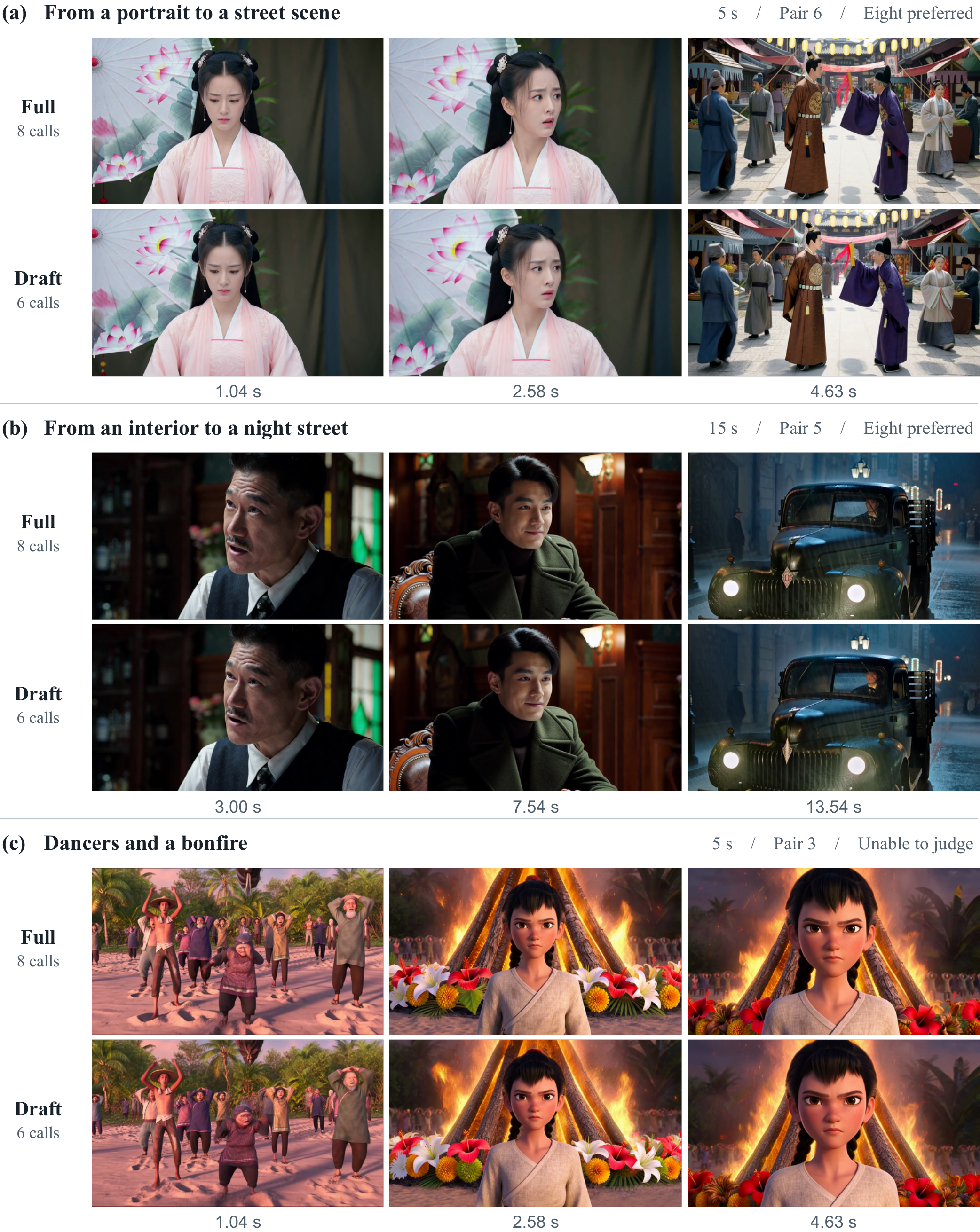}\par}\nobreak\sfig{viewing-other}{The remaining visual responses.}{Panel A preferred the eight-call video in (a), the 5\,s street scene, and in (b), the 15\,s night scene. At 13.54\,s in (b) the truck occupies a different position in the two frames. The ballot records a preference for the complete clip without asking for a reason. In (c), the 5\,s bonfire scene, panel A selected ``unable to judge.'' We count this response as an abstention.}
\end{document}